\documentclass[10pt]{article} 
\usepackage[preprint]{tmlr}

\usepackage{amsmath,amsfonts,bm}

\def\eqref#1{~(\ref{#1})}

\def\1{\bm{1}}

\DeclareMathAlphabet{\mathsfit}{\encodingdefault}{\sfdefault}{m}{sl}
\SetMathAlphabet{\mathsfit}{bold}{\encodingdefault}{\sfdefault}{bx}{n}

\DeclareMathOperator*{\argmin}{arg\,min}

\usepackage{amsmath}
\usepackage{url}
\usepackage{booktabs}
\usepackage{multirow}
\usepackage{amssymb}
\usepackage{amsthm}
\usepackage{mathtools}
\usepackage{graphicx}
\usepackage{xcolor}
\usepackage{hyperref}
\usepackage{subcaption}
\usepackage{float}
\usepackage{algorithm}
\usepackage{algorithmic}
\usepackage{wrapfig}
\usepackage{enumitem}

\input{mysymbol.sty}

\newcommand{\epsc}{\bm{\epsilon}_c}
\newcommand{\epsu}{\bm{\epsilon}_u}
\newcommand{\deps}{\Delta\bm{\epsilon}}

\newcommand{\cmark}{\checkmark}
\newcommand{\xmark}{$-$} 
\definecolor{colorE1}{RGB}{180, 83, 9}    
\definecolor{colorE2}{RGB}{37, 99, 235}   
\definecolor{colorD2}{RGB}{5, 150, 105}   

\title{A Geometric Analysis of Density and Amplitude Coupling\\in Classifier-Free Guidance}

\author{\name Nicolas Zilberstein\textsuperscript{1,$*$,$\dagger$},
      Kuldeep Purohit\textsuperscript{2}, Mojtaba Sahraee-Ardakan\textsuperscript{2}, Yuyang Hu\textsuperscript{2}, \\
      \name Hossein Talebi\textsuperscript{2}, Peyman Milanfar\textsuperscript{2}, Mauricio Delbracio\textsuperscript{2} \\
      \addr \textsuperscript{1}Rice University \quad \textsuperscript{2}Google}

\def\month{MM}  
\def\year{YYYY} 
\def\openreview{\url{https://openreview.net/forum?id=XXXX}} 

\begin{document}
\addtocontents{toc}{\protect\setcounter{tocdepth}{-1}}

\maketitle
\let\AND\relax

\begin{abstract}
Classifier-Free Guidance (CFG) is an essential tool for conditional generation with diffusion and flow-matching models, but at the high guidance scales where prompt alignment is strongest, it has two side effects. First, it changes the density of the samples, i.e., their likelihood under the model, and with it their level of detail, so that density controls can no longer set the detail independently of guidance. Second, it oversaturates the image.
We show that guidance directly changes the density only through its component along the conditional score and, as previously observed, oversaturates the image through its component along the clean-image estimate, which increases the amplitude of that estimate.
Existing methods correct at most one of these components, and since the two directions are not orthogonal, correcting one after the other partly undoes the first. We therefore project the update orthogonally to both at once, which yields \emph{Density-Decoupled CFG} ($\text{D}^2$-CFG), in which the guidance scale controls prompt alignment without directly changing the density, and a separate quantile parameter controls the sample density.
We prove that the decoupling is exact for Gaussian data and verify it with exact likelihoods in linear diffusion models of ImageNet.
At high guidance scales on SDXL and SD3.5, $\text{D}^2$-CFG reduces oversaturation while matching or slightly improving prompt alignment, and improves FID at the highest scales, with no additional network evaluations. On SD3.5, the projection must be paired with a spherical retraction that controls norm growth; the retraction accounts for most of the improvement, and the projection adds a smaller gain on top.
\end{abstract}

{\renewcommand{\thefootnote}{$*$}\begin{NoHyper}\footnotetext{Work done during an internship at Google. Email: nzilberstein@rice.edu}\end{NoHyper}}
{\renewcommand{\thefootnote}{$\dagger$}\begin{NoHyper}\footnotetext{Corresponding author.}\end{NoHyper}}
{\renewcommand{\thefootnote}{}\begin{NoHyper}\footnotetext{\textbf{Use of large language models.} Large language models were used to edit and draft text, create and modify schematic figures, check the consistency of reported numbers, suggest experiments and baselines, and check proofs. All theoretical results, proofs, experiments, and reported numbers were designed and verified by the authors, who take full responsibility for the content.}\end{NoHyper}}

\section{Introduction}

Diffusion models~\citep{sohl2015deep, ho2020denoising, song2020score} have established themselves as the state of the art in generative modeling, with remarkable success across visual applications. 
Beyond unconditional synthesis, an important application is conditional generation (e.g., class-conditional or text-to-image), where samples must follow an input condition.

\begin{figure}[t]
    \centering
    \includegraphics[width=0.92\linewidth]{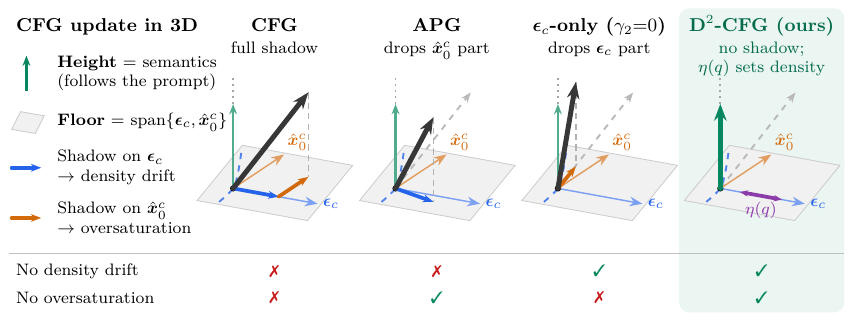}
    \caption{{{\textbf{Geometry of the guidance update.} The CFG update $w\deps$ has a component orthogonal to the plane $\mathcal{V}_2 = \operatorname{span}\{\epsc, \hat{\bm{x}}_0^c\}$ (height: semantic steering) and a component inside it (shadow). The shadow along $\hat{\bm{x}}_0^c$ increases the amplitude of the clean estimate (oversaturation), while the shadow along $\epsc$ pushes the sample across iso-density contours (dashed; density drift). Each single-axis projection fixes only one distortion, and since the two directions are not orthogonal, applying them one after the other partly undoes the first. $\text{D}^2$-CFG removes the whole shadow and reassigns the density direction to an explicit dial $\eta(q)$.
}}}
    \label{fig:teaser}
\end{figure}

To this end, Classifier-Free Guidance (CFG; \citealp{ho2021classifier}) has become the standard in modern diffusion and flow-matching models~\citep{rombach2021high, saharia2022photorealistic, peebles2023scalable}: by extrapolating linearly between the conditional and unconditional predictions, CFG improves prompt alignment and visual quality. 
Despite its universal adoption, CFG has two side effects at moderate to high guidance scales, where prompt alignment is highest~\citep{li2026towards}, in addition to the known loss of diversity~\citep{sadat2024cads, kynkaanniemi2024applying}: $(i)$~it shifts the density of the samples, and $(ii)$~it oversaturates them and reduces their contrast. The first matters because density is tied to the level of detail: high-density samples are smooth and low-density ones are textured~\citep{karczewski2025diffusion, guth2025learning}, and density controls use this to let the user choose the level of detail.
So far, these two effects have been addressed separately, by density controls~\citep{karczewski2025dgs, xu2025temporal} and by oversaturation corrections~\citep{sadat2024apg, chung2025cfg++}.

This raises the question of whether guidance can improve prompt alignment without changing the density of the samples.
Our key observation is that, along the probability-flow ODE~\citep{song2020score, karczewski2025dgs}, only the component of the guidance update parallel to the score directly affects the sample density~\citep{esmati2026probability}, and this effect grows with the guidance weight, explaining $(i)$. Therefore, the guidance weight entangles prompt alignment with sample density, so that guidance also interferes with existing density controls: the realized density drifts away from the one the control sets. Oversaturation~$(ii)$, in contrast, comes from a second direction: guidance amplifies the clean-image estimate~\citep{sadat2024apg}.

Adaptive Projected Guidance (APG; \citealp{sadat2024apg}) removes only the clean-estimate component, so the score component, and with it the density shift, survives, even when APG is composed with a density control. Nor can the two components be removed one after the other: since the directions are not orthogonal, the second removal partly undoes the first. We therefore remove both at once, by projecting the guidance update orthogonally to the plane spanned by the score and the clean-image estimate, the smallest change to the update that does so.
With the joint projection, the guidance weight $w$ steers prompt alignment without direct density forcing and with limited amplification of the clean estimate, while a target quantile $q$ acts as a separate dial for density (Fig.~\ref{fig:teaser}).
We refer to the resulting update as Density-Decoupled Classifier-Free Guidance ($\text{D}^2$-CFG). $\text{D}^2$-CFG builds on APG's projection onto the clean estimate and on the density factor of Density-Guided Sampling (DGS; \citealp{karczewski2025dgs}); it assigns the freed score direction to an explicit density dial and comes with an exact analysis of the resulting decoupling (related projections are discussed in Section~\ref{sec:related_work}). For flow matching, we pair the projection with a norm-preserving spherical retraction.

We first prove that the decoupling is exact in linear diffusion models~\citep{li2026towards}, i.e., for Gaussian data: the final log-density of a sample does not depend on the guidance weight. On linear diffusion models of ImageNet, we empirically show that $\text{D}^2$-CFG keeps the density close to the target set by the dial while guidance still increases class specificity, whereas density controls composed with CFG or APG drift orders of magnitude further (Section~\ref{sec:gaussian}). We then test what carries over to text-to-image models, on a diffusion model (SDXL) and a flow-matching model (SD3.5). As a training-free, drop-in replacement for CFG with no additional network evaluations, it keeps the density dial responsive and reduces oversaturation at high guidance scales while maintaining prompt alignment. On SD3.5, as the analysis predicts, the projection does not control norm growth, and the gain relies mostly on the spherical retraction, with a smaller gain from the projection (Table~\ref{tab:sd35_ret_main}).

Our contributions are as follows:
\begin{itemize}[leftmargin=1.2em, itemsep=1pt, topsep=2pt, parsep=0pt]
\item We show that the score-parallel component of the CFG update, the only direct forcing on the conditional log-density, grows with the guidance weight, depends on the prompt, and overrides explicit density controls such as DGS (Section~\ref{sec:conflation}).
\item We show that removing only the clean-estimate component (APG) leaves a density forcing and that the two cannot be removed in sequence; the smallest change removing both, a projection orthogonal to both (Proposition~\ref{prop:minnorm}), defines \textbf{Density-Decoupled CFG ($\text{D}^2$-CFG)} and leaves density to a quantile dial $q$.
\item We prove that the decoupling is exact for Gaussian data and characterize the remaining drift for general data (Propositions~\ref{prop:gaussian_exact} and~\ref{prop:general_drift}), and that the dial shifts every sample by the same amount (Proposition~\ref{prop:dial_law}); we verify all three with exact likelihoods.
\item For flow matching, we pair the projection with a spherical retraction that controls norm growth at no extra network cost, and characterize the density forcing it reintroduces (Section~\ref{sec:retraction}).
\end{itemize}

\section{Background and Related Work}
\label{sec:background}

\subsection{Diffusion Models}
\label{sec:diffusion}

Conditional diffusion models~\citep{sohl2015deep,ho2020denoising,song2020score} aim to sample from a target conditional distribution $p(\bm{x}_0 \mid c)$ on $\mathbb{R}^D$, where $c \sim p(c)$ is a conditioning signal (e.g., a text prompt). 
For $t \in [0, 1]$, the data $\bm{x}_0 \sim p_{\text{data}}$ is corrupted by a continuous noising process
\begin{equation}
p_{t |0}(\bm{x}_t |\bm{x}_0) \;=\; \mathcal{N}\big(\bm{x}_t; \alpha_t \bm{x}_0,\sigma_t^2\mathbf{I}\big),
\label{eq:forward_marginal}
\end{equation}
where $\alpha_t, \sigma_t > 0$ define the noise schedule, with boundary conditions $\alpha_0 = 1, \sigma_0 = 0$ and $\alpha_1 = 0, \sigma_1 = 1$.

\paragraph{Training and sampling.}
Sampling reverses the noising process in~\eqref{eq:forward_marginal} by estimating the posterior mean of the clean data, $\hat{\bm{x}}_0 \approx \mathbb{E}[\bm{x}_0 \mid \bm{x}_t, c]$. A single denoiser $\hat{\bm{x}}_\theta(\bm{x}_t, t, c')$, $c' \in \{c, \varnothing\}$, is trained for both by weighted regression onto $\bm{x}_0$~\citep{vincent2011connection,kingma2021variational}, with the condition dropped ($c \to \varnothing$) with probability $p_{\text{uncond}}$~\citep{ho2021classifier}.
By Tweedie's formula~\citep{raphan2011least, robbins1992empirical}, the denoiser $\hat{\bm{x}}_\theta$ and the noise prediction $\bm{\epsilon}_\theta$ are related through the affine correspondence
\begin{equation}
\hat{\bm{x}}_0^c \;\coloneqq\; \hat{\bm{x}}_\theta(\bm{x}_t, t, c) \;=\; \frac{\bm{x}_t - \sigma_t\,\epsc}{\alpha_t},
\qquad \text{where } \epsc \;\approx\; -\sigma_t \nabla_{\bm{x}_t}\log p_t(\bm{x}_t | c) .
\label{eq:tweedie}
\end{equation}
Similarly, we denote the unconditional denoiser estimate by $\hat{\bm{x}}_0^\varnothing \coloneqq \hat{\bm{x}}_\theta(\bm{x}_t, t, \varnothing) = (\bm{x}_t - \sigma_t\epsu)/\alpha_t$.
Once trained, the model generates samples from $\bm{x}_1 \sim \mathcal{N}(\mathbf{0}, \mathbf{I})$ by integrating either the reverse SDE or, as we do throughout this work, the deterministic probability-flow ODE~\citep{song2020score} backward from $t = 1$ to $0$:
\begin{equation}
d\bm{x}_t \;=\; \bm{u}_t(\bm{x}_t)\,dt, \qquad \bm{u}_t(\bm{x}_t) \;:=\; -\frac{1}{2}\beta(t)\left(\bm{x}_t - \frac{1}{\sigma_t}\bm{\epsilon}_c\right) ,
\label{eq:pf_ode}
\end{equation}
where $\beta(t) \coloneqq -2\frac{d}{dt}\log \alpha_t$ (VP schedule, $\alpha_t^2 + \sigma_t^2 = 1$). In practice, \eqref{eq:pf_ode} is discretized with solvers such as Euler, DDIM~\citep{song2020denoising}, or Heun~\citep{karras2022elucidating}, and text-to-image models~\citep{rombach2021high} run both processes in the latent space of a pretrained autoencoder.

\subsection{Classifier-Free Guidance and Related Work}
\label{sec:cfg}
\label{sec:related_work}

To avoid the external classifiers of classifier guidance~\citep{dhariwal2021diffusion}, \citet{ho2021classifier} introduced Classifier-Free Guidance (CFG), which aims to sample (at $t = 0$) from the tilted distribution $p_{\tilde{w}}(\bm{x}_0 \mid c) \propto p(\bm{x}_0)^{1-\tilde{w}} p(\bm{x}_0 \mid c)^{\tilde{w}} \propto p(\bm{x}_0)p(c \mid \bm{x}_0)^{\tilde{w}}$, where $\tilde{w} \ge 1$ acts as an inverse temperature on the classifier likelihood~\citep{bradley2024classifier}. 
Without an auxiliary classifier, CFG extrapolates linearly between the conditional and unconditional models at inference, with\footnote{Here $w = \tilde{w} - 1$, where $\tilde{w} \ge 1$ denotes the standard guidance scale. Throughout this paper, all guidance values (e.g., $w = 7.5$ or $w = 15$) follow this convention, i.e., they correspond to a standard scale of $\tilde{w} = w + 1$.} $w > 0$:
\begin{equation}
\bm{\epsilon}_{\mathrm{cfg}} \;=\; \epsc + w\,\Delta\bm{\epsilon},
\qquad 
\hat{\bm{x}}_0^{\mathrm{cfg}} \;=\; \hat{\bm{x}}_0^c + w\,\big(\hat{\bm{x}}_0^c - \hat{\bm{x}}_0^\varnothing\big),
\qquad \text{where } \Delta\bm{\epsilon} \coloneqq \epsc - \epsu .
\label{eq:cfg}
\end{equation}
However, diffusing this tilted distribution differs from taking the product of the diffused marginals for $t > 0$~\citep{du2023reduce,bradley2024classifier}: as we show in Section~\ref{sec:d2cfg}, $w > 0$ in~\eqref{eq:cfg} couples prompt steering with $(i)$ uncalibrated density forcing along $\epsc$ and $(ii)$ amplitude growth of $\hat{\bm{x}}_0^{\mathrm{cfg}}$ (oversaturation).

\paragraph{CFG Variants.}
Many works change how much guidance is applied, through dynamic schedules or intervals~\citep{sadat2024cads, zheng2023characteristic, kynkaanniemi2024applying, malarz2025classifier, wang2026cfg}, learned weights~\citep{galashov2025learn, pokle2026adversarial}, a closed-form scale that matches the variance of the guided prediction to that of the data (concurrent work;~\citealp{backour2026guidance}), or alternative signals in place of the unconditional prediction, such as a weaker version of the model itself~\citep{karras2024autoguidance, koulischer2025dynamic, sadat2025no}. $\text{D}^2$-CFG instead changes which component of the update is applied, and could be combined with them.

\paragraph{Geometric Projections.}
APG~\citep{sadat2024apg} removes the component of the update along $\hat{\bm{x}}_0^c$; TCFG~\citep{kwon2025tcfg} damps its tangential components, TAG~\citep{cho2026tag} amplifies the tangential part of the sampler step, FDG~\citep{sadat2025guidance} scales its frequency bands separately, and CFG++~\citep{chung2025cfg++} constrains it to the data manifold. MOG~\citep{jia2026manifold} instead casts guidance as local optimal control. Closest to our work, AdaMaG~\citep{esmati2026probability} attenuates the score-parallel component of the update, together with a decaying guidance schedule, and DPAC~\citep{lee2025dpac} projects adversarial guidance orthogonally to the score. With a constant schedule and without extrapolating the score-parallel component, AdaMaG coincides with our score projection (Appendix~\ref{app:adamag_compare}); its default attenuates this component further, which shifts the density at every guidance scale. Since text-to-image metrics cannot isolate this forcing, we compare the two only in our linear diffusion model (Fig.~\ref{fig:e1_drift}; Appendix~\ref{app:adamag_linear}). $\text{D}^2$-CFG also removes the clean-estimate component, jointly with the score component, and assigns the freed direction to an explicit density dial.

\paragraph{Norm Control.}
CFG-Rescale~\citep{lin2024common} matches the standard deviation of the guided prediction to that of the conditional one, ADG~\citep{jin2025angle} rotates the clean estimate by a capped angle, and EP-CFG~\citep{zhang2024epcfg} rescales the guided prediction to the norm of the conditional one. Our spherical retraction (Section~\ref{sec:retraction}) applies the norm-preserving idea of EP-CFG after the projection, to both the clean and the noise estimates, with the noise target set by the density factor $\eta_t(q)$.

\paragraph{Density Control.}
Where samples land in the likelihood landscape shapes their appearance~\citep{karczewski2025diffusion, guth2025learning, zilberstein2026learning}. DGS~\citep{karczewski2025dgs} enforces target density rates along the probability-flow ODE of unguided models, and temporal score rescaling (TSR; \citealp{xu2025temporal}) rescales the score to traverse the density landscape. Applied to CFG, the guidance term adds its own density forcing, which shifts the realized density away from the target (Section~\ref{sec:conflation}). Appendix~\ref{app:related_work} discusses these works in more detail.

\section{Geometry of the Guidance Update}
\label{sec:d2cfg}

In this section, we first show, via the probability-flow ODE, that the component of the guidance update parallel to the score injects a density forcing that grows with $w$ and interferes with density controls (Section~\ref{sec:conflation}). We then show that this component cannot be removed independently of the clean-estimate component that drives oversaturation~\citep{sadat2024apg}, and derive the smallest change that removes both, a single projection that defines \textbf{$\text{D}^2$-CFG} (Section~\ref{sec:method}, Fig.~\ref{fig:teaser}). Finally, we characterize the norm growth that the projection leaves, and control it with a spherical retraction (Section~\ref{sec:retraction}).

\subsection{Guidance Interferes with Density Control}
\label{sec:conflation}

Let $\bm{u}_t$ denote the velocity of the conditional probability-flow ODE~\eqref{eq:pf_ode}, and $\tilde{\bm{u}}_t$ the guided velocity obtained by replacing $\epsc$ with a guided prediction. By the instantaneous change of variables~\citep{chen2018neural}, the log-density of a sample evolves along a guided trajectory as~\citep{karczewski2025dgs}
\begin{equation}
\frac{d}{dt}\log p_t(\bm{x}_t \mid \bm{c})
\;=\; \underbrace{-\operatorname{div}\bm{u}_t(\bm{x}_t)}_{\text{unperturbed rate}}
      \;+\; \underbrace{\big\langle \nabla_{\bm{x}_t}\log p_t(\bm{x}_t \mid \bm{c}),\; \tilde{\bm{u}}_t(\bm{x}_t) - \bm{u}_t(\bm{x}_t)\big\rangle}_{\text{guidance-induced density forcing } R}.
\label{eq:density-continuity}
\end{equation}
Since the forcing $R$ is an inner product with the score $-\epsc/\sigma_t$ (see~\eqref{eq:tweedie}), only the component of the perturbation along the score changes the log-density. In particular, standard CFG perturbs the velocity by $\tilde{\bm{u}}_t - \bm{u}_t = \frac{\beta(t)}{2\sigma_t}w\deps$ (Appendix~\ref{sec:likelihood_tracking}), which gives the density forcing
\begin{equation}
R(\bm{x}_t, t; w) \;=\; -\frac{\beta(t)w}{2\sigma_t^2}\,\langle \bm{\epsilon}_c, \Delta\bm{\epsilon}\rangle.
\label{eq:R-derivation}
\end{equation}
Intuitively, the direction $\deps$ is chosen for prompt alignment alone, yet its component along $\epsc$ changes the log-density at a rate proportional to $w$. Since sampling integrates~\eqref{eq:density-continuity} backward in time, $\langle \epsc, \deps\rangle > 0$ increases the log-density along the trajectory, while a negative value decreases it. In the linear diffusion models of Section~\ref{sec:gaussian}, the expected sign changes with the class and the noise level (Proposition~\ref{prop:linear_dual_bias}, Appendix~\ref{sec:linear_model}).

\paragraph{Geometric Score Decomposition.}
Let $\hat{\bm{e}}_c \coloneqq \bm{\epsilon}_c / \|\bm{\epsilon}_c\|$ denote the unit vector along the conditional score, and decompose $\Delta\bm{\epsilon} = \Delta\bm{\epsilon}_\parallel + \Delta\bm{\epsilon}_\perp$, where $\Delta\bm{\epsilon}_\parallel \coloneqq \langle \Delta\bm{\epsilon}, \hat{\bm{e}}_c\rangle\hat{\bm{e}}_c$ and $\langle \Delta\bm{\epsilon}_\perp, \bm{\epsilon}_c \rangle = 0$.
Since $-\bm{\epsilon}_c$ points in the direction of steepest increase of the log-density, the parallel component $\Delta\bm{\epsilon}_\parallel$ moves the sample across level sets of $p_t(\cdot \mid c)$, whereas the orthogonal component $\Delta\bm{\epsilon}_\perp$ lies in the tangent plane of the iso-density contour through $\bm{x}_t$ and exerts no instantaneous forcing on the log-density (its contribution to the rate~\eqref{eq:density-continuity} vanishes; Fig.~\ref{fig:teaser}). Throughout, \emph{density} refers to $\log p_t(\bm{x}_t \mid c)$, the conditional marginal of the unguided model evaluated at the guided state.

\paragraph{Consequence for the Density Dial.}
DGS~\citep{karczewski2025dgs} and TSR~\citep{xu2025temporal} control density by rescaling the score by a factor $\eta_t > 0$ (Appendix~\ref{sec:likelihood_tracking}). Specifically, in DGS, $\eta_t$ is set so that the normalized log-density rate of the sample matches a target quantile $q$; the forcing it injects, $R_{\mathrm{target}}(\eta_t) \coloneqq -\frac{\beta(t)(\eta_t - 1)}{2\sigma_t^2}\|\bm{\epsilon}_c\|^2$, is the density change selected by the user through $q$. Applying the same rescaling to the guided prediction, $\tilde{\bm{\epsilon}}_t = \eta_t (\bm{\epsilon}_c + w\Delta\bm{\epsilon})$, splits the density rate into
\begin{equation}
\frac{d}{d  t}\log p_t(\bm{x}_t \mid \bm{c})
\;=\; -\operatorname{div}\bm{u}_t(\bm{x}_t)
      \;+\; \underbrace{R_{\mathrm{target}}(\eta_t)}_{\text{intended density dial}}
      \;+\; \underbrace{\eta_t\,R(\bm{x}_t, t; w)}_{\text{CFG interference}}.
\label{eq:interference-div}
\end{equation}
The CFG interference term is not controlled by $q$: it depends on $\langle \epsc, \deps\rangle$, which varies across prompts and sampling steps, and it grows with $w$. Consequently, unless $\langle \epsc, \deps\rangle = 0$, increasing guidance shifts the realized density away from the target; this is the coupling of challenge~$(i)$.

\subsection{The Joint Projection}
\label{sec:method}
\label{sec:denoiser}

Section~\ref{sec:conflation} identifies the component of $\deps$ that must be removed for density control, namely the one along $\epsc$. A second component, along the clean estimate (the denoised prediction of APG), drives oversaturation~$(ii)$. As shown by~\citet{sadat2024apg}, writing the update of the clean estimate in~\eqref{eq:cfg} as $w\Delta\hat{\bm{x}}_0$, with $\Delta\hat{\bm{x}}_0 \coloneqq \hat{\bm{x}}_0^c - \hat{\bm{x}}_0^\varnothing$, and splitting it along $\hat{\bm{x}}_0^c$ gives
\begin{equation}
\hat{\bm{x}}_0^{\mathrm{cfg}}
\;=\; \big(1 + w\,\rho_t\big)\hat{\bm{x}}_0^c \;+\; w\,\Delta\hat{\bm{x}}_{0,\perp},
\qquad
\rho_t \coloneqq \frac{\langle \Delta\hat{\bm{x}}_0,\, \hat{\bm{x}}_0^c \rangle}{\|\hat{\bm{x}}_0^c\|^2},
\label{eq:cfgx0}
\end{equation}
where $\Delta\hat{\bm{x}}_{0,\perp} \perp \hat{\bm{x}}_0^c$. Since the unconditional estimate is typically less committed than the conditional one, $\rho_t > 0$ (Appendix~\ref{app:denoiser}), and the gain $1 + w\rho_t$ increases the norm of the clean estimate, its \emph{amplitude}, which causes the saturation artifacts of high CFG; APG down-weights this component.

However, removing one component does not remove the other, since $\epsc$ and $\hat{\bm{x}}_0^c$ are not parallel, and the two cannot be removed one after the other either, since they are not orthogonal (Appendix~\ref{app:collinearity_sweep}). In particular, projecting out the component along $\bbe_{\text{clean}} \coloneqq \hat{\bm{x}}_0^c / \|\hat{\bm{x}}_0^c\|$, as APG does, leaves the update $\bm{g}_{\text{APG}} \coloneqq \deps - \langle \deps, \bbe_{\text{clean}}\rangle \bbe_{\text{clean}}$ with a component along the score,
\begin{equation}
\langle \bm{g}_{\text{APG}}, \epsc \rangle \;=\; \langle \deps, \epsc \rangle - \langle \deps, \bbe_{\text{clean}} \rangle \langle \bbe_{\text{clean}}, \epsc \rangle,
\label{eq:apg_leak}
\end{equation}
which is nonzero in general. By~\eqref{eq:R-derivation}, it injects a density forcing proportional to $w$ that depends on the prompt and the step; hence, composing APG with a density control (DGSAPG) does not decouple density, and no fixed $q$ compensates for it. Section~\ref{sec:gaussian} confirms this with exact likelihoods.

To circumvent this, we remove both components at once, and seek the smallest change to the guidance update with no component along either direction:
\begin{equation}
\bm{g}^\star \;=\; \argmin_{\bm{g}} \tfrac{1}{2}\|\bm{g} - \deps\|^2
\quad \text{s.t.} \quad \langle \bm{g}, \epsc\rangle = 0, \quad \langle \bm{g}, \hat{\bm{x}}_0^c\rangle = 0 .
\label{eq:two_constraints}
\end{equation}
Its solution is the orthogonal projection of $\deps$ onto $\mathcal{V}_2^\perp$, where $\mathcal{V}_2 \coloneqq \operatorname{span}\{\epsc, \hat{\bm{x}}_0^c\}$ (Proposition~\ref{prop:minnorm}). To compute it, we build an orthonormal basis $\{\hat{\bm{e}}_1, \hat{\bm{e}}_2\}$ of $\mathcal{V}_2$ via Gram--Schmidt, with the score direction first,
\begin{equation}
\hat{\bm{e}}_1 \;\coloneqq\; \frac{\epsc}{\|\epsc\|},
\qquad
\hat{\bm{e}}_2 \;\coloneqq\; \frac{\hat{\bm{x}}_0^c - \langle \hat{\bm{x}}_0^c, \hat{\bm{e}}_1 \rangle\,\hat{\bm{e}}_1}{\|\hat{\bm{x}}_0^c - \langle \hat{\bm{x}}_0^c, \hat{\bm{e}}_1 \rangle\,\hat{\bm{e}}_1\|} ,
\label{eq:gram_schmidt}
\end{equation}
so that $\bm{g}^\star = \deps - \langle \deps, \hat{\bm{e}}_1\rangle\hat{\bm{e}}_1 - \langle \deps, \hat{\bm{e}}_2\rangle\hat{\bm{e}}_2$. In practice, however, removing the amplitude component entirely also removes contrast, since the norm of $\hat{\bm{x}}_0^c$ sets both. We therefore keep the score constraint exact and relax only the second constraint, removing a fraction $\gamma_2 \in [0, 1]$ of the component along the second basis vector $\hat{\bm{e}}_2$:
\begin{equation}
\Delta\bm{\epsilon}_\perp^{\text{joint}} \;\coloneqq\; \Delta\bm{\epsilon} \;-\; \langle \Delta\bm{\epsilon}, \hat{\bm{e}}_1 \rangle\,\hat{\bm{e}}_1 \;-\; \gamma_2\,\langle \Delta\bm{\epsilon}, \hat{\bm{e}}_2 \rangle\,\hat{\bm{e}}_2 ,
\label{eq:joint_proj}
\end{equation}
where $\gamma_2 = 1$ recovers $\bm{g}^\star$ ($\hat{\bm{e}}_1$ weight ablated in Appendix~\ref{app:ablation}). Because $\hat{\bm{e}}_2 \perp \epsc$, the second term reduces the amplitude component without reintroducing any score component: $\langle \Delta\bm{\epsilon}_\perp^{\text{joint}}, \epsc\rangle = 0$ for every $\gamma_2$, which is why we orthogonalize the score first (Section~\ref{sec:gaussian} confirms this for $\gamma_2 \in \{0.4, 1\}$). Moreover, \eqref{eq:joint_proj} is still the smallest change to $\deps$ under a relaxed version of~\eqref{eq:two_constraints}, in which the component of the update along $\hat{\bm{x}}_0^c$ is set to $(1 - \gamma_2)$ times its value at $\gamma_2 = 0$ instead of to zero (Proposition~\ref{prop:minnorm}). Hence, $\gamma_2$ trades contrast against saturation; empirically, $\gamma_2 \in [0.4, 0.7]$ balances the two on both SDXL and SD3.5 (Appendix~\ref{app:ablation}).

\paragraph{The $\text{D}^2$-CFG Guidance Vector.}
With the score-parallel forcing removed, we apply a density factor $\eta_t(q)$~\citep{karczewski2025dgs} directly to $\epsc$ for explicit density control, which yields the $\text{D}^2$-CFG noise prediction
\begin{equation}
\bm{\epsilon}_{\mathrm{D}^2}(\bm{x}_t, t, c) \;=\; \eta_t(q)\,\epsc(\bm{x}_t, t, c) \;+\; w\,\Delta\bm{\epsilon}_\perp^{\text{joint}}(\bm{x}_t, t, c),
\label{eq:d2_rule}
\end{equation}
or, equivalently, in terms of the clean estimate, $\hat{\bm{x}}_0^{\mathrm{D}^2} = \frac{\bm{x}_t}{\alpha_t} + \eta_t(q)\big(\hat{\bm{x}}_0^c - \frac{\bm{x}_t}{\alpha_t}\big) + w\Delta_\perp$, with $\Delta_\perp \coloneqq -(\sigma_t/\alpha_t)\Delta\bm{\epsilon}_\perp^{\text{joint}}$. Here, $w \ge 0$ controls prompt alignment and $q \in (0, 1)$ is a target density quantile. Specifically, we use the DGS factor with an effective dimension $\tilde{D}$ in place of $D$, $\eta_t(q) = 1 + D\sqrt{2/\tilde{D}}\,\Phi^{-1}(q)/\|\epsc\|^2$, where $\Phi$ is the CDF of $\mathcal{N}(0, 1)$, the asymptotic law of the normalized log-density rate in high dimension (Appendix~\ref{sec:likelihood_tracking}); $q$ is thus the target quantile of that rate when $\tilde{D} = D$. We apply $\eta_t(q)$ only during the coarse noise levels, $\log(\alpha_t^2/\sigma_t^2) \le 1$, and set $\eta_t = 1$ otherwise. The dial's forcing adds the same amount to every sample's log-density, known in closed form, and a fixed $\tilde{D}$ keeps the relative change of the sample's norm the same for any $D$ (Proposition~\ref{prop:dial_law}, Appendix~\ref{sec:density_calibration}).

\paragraph{The Update at a Glance.}
At each step, we build the orthonormal basis of $\mathcal{V}_2$~\eqref{eq:gram_schmidt}, starting from the score so that partly removing the amplitude component never reintroduces a score component, remove the score component of $\deps$ and a fraction $\gamma_2$ of its amplitude component~\eqref{eq:joint_proj}, and form~\eqref{eq:d2_rule}, at the cost of two inner products. Alg.~\ref{alg:d2cfg} gives the pseudocode, Section~\ref{sec:retraction} the retraction for flow matching, and Appendix~\ref{app:d2-cfgpp} an extension to CFG++~\citep{chung2025cfg++}. As in CFG, CFG-Rescale, CFG++, and APG without momentum, the update combines $\epsc$, $\epsu$, and $\bm{x}_t$ linearly, with coefficients that depend on the sample only through inner products.

\paragraph{Why the Plane $\mathcal{V}_2$.}
The plane $\mathcal{V}_2$ is not an arbitrary choice: it is the plane in which the unguided sampler already moves. By~\eqref{eq:tweedie}, $\mathcal{V}_2$ is also spanned by $\epsc$ and $\bm{x}_t$, the two vectors every sampler step combines (Proposition~\ref{prop:sampler_span}). Hence, the component of $w\deps$ inside $\mathcal{V}_2$ adds no new direction to the step; it only changes the weights of $\epsc$ and $\bm{x}_t$, and with them the sample's amplitude and density. In contrast, the component outside $\mathcal{V}_2$ is the part of the update that the conditional model does not already produce. $\text{D}^2$-CFG keeps only this component (at $\gamma_2 = 1$) and replaces the $w$-dependent reweighting with explicit controls: $q$ for density and $\gamma_2$ for amplitude.

\subsubsection{Density Guarantees}
\label{sec:guarantees}

The projection removes the direct density forcing of guidance. We now make precise what this guarantees: for Gaussian data, the final density of a sample does not depend on $w$, so that the dial alone sets it (Proposition~\ref{prop:gaussian_exact}); and for general data, a single, indirect term remains (Proposition~\ref{prop:general_drift}).

\paragraph{Exact Decoupling for Gaussian Data.}
By~\eqref{eq:density-continuity}, the density of a sample changes through two terms: the unperturbed rate $-\operatorname{div}\bm{u}_t$, set by the conditional model at the current state, and the forcing, which $\text{D}^2$-CFG reduces to the dial's $R_{\mathrm{target}}(\eta_t)$. For a Gaussian conditional, as in the linear diffusion models of~\citet{li2026towards}, the score is affine, so the unperturbed rate is the same at every state. Nothing in the density rate then depends on where the sample is, and hence on where guidance has moved it:

\begin{proposition}[Exact decoupling for Gaussian data]
\label{prop:gaussian_exact}
Let $p(\bm{x}_0 \mid \bm{c}) = \mathcal{N}(\bm{\mu}_c, \bm{\Sigma}_c)$ with $\bm{\Sigma}_c \succ 0$, let $p(\bm{x}_0)$ be arbitrary, and assume exact scores. Along the probability-flow ODE with $\bm{\epsilon}_{\mathrm{D}^2}$ of~\eqref{eq:d2_rule} (without retraction), and as long as $\epsc(\bm{x}_t) \neq \bm{0}$, $\frac{d}{dt}\log p_t(\bm{x}_t \mid \bm{c}) = -\operatorname{div}\bm{u}_t + R_{\mathrm{target}}(\eta_t)$, which depends only on $t$ and $q$, not on $\bm{x}_t$, $w$, or $\gamma_2$. Hence, from a given initial state, the final log-density of the sample is the same for every $w$ and $\gamma_2$, provided the target is attainable, i.e., the trajectory does not reach the mode of $p_t(\cdot \mid \bm{c})$.
\end{proposition}

Proposition~\ref{prop:gaussian_exact} implies that, for Gaussian data, the guidance term moves a sample only along the level sets of the conditional density: it changes the content of the sample but not its density. The density still evolves during sampling, but identically for every sample and every $w$, up to the shift set by the dial. This result has an important consequence: the two controls are decoupled, i.e., $w$ steers prompt alignment without changing the density, while $q$ alone sets the density, shifting every sample by the same amount at every $w$. In contrast, under CFG, each increase of $w$ also shifts the density, by an amount that depends on the prompt and the step (Section~\ref{sec:conflation}). The proof is in Appendix~\ref{sec:linear_model}, and the size of the dial's shift is given in closed form in Appendix~\ref{sec:density_calibration} (Proposition~\ref{prop:dial_law}), where we also note that $q$ acts as a monotone control rather than a calibrated quantile.

\paragraph{Beyond Gaussian Data.}
For non-Gaussian data, the unperturbed rate is no longer the same at every state: by the second-order Tweedie formula~\citep{efron2011tweedie}, it depends on the posterior variance $V_t$, i.e., on how uncertain the denoiser is at $\bm{x}_t$. Without any forcing, guidance can therefore still change the density indirectly, by moving the sample to where the denoiser is more or less certain. This is the only term that remains:

\begin{proposition}[Residual density drift for general data]
\label{prop:general_drift}
Let $p(\bm{x}_0 \mid \bm{c})$ have finite second moments, let $V_t(\bm{x}) \coloneqq \operatorname{tr}\operatorname{Cov}[\bm{x}_0 \mid \bm{x}_t = \bm{x}, \bm{c}]$ denote its posterior variance, and assume exact scores. Along the probability-flow ODE with $\bm{\epsilon}_{\mathrm{D}^2}$ of~\eqref{eq:d2_rule},
\begin{equation}
\frac{d}{dt}\log p_t(\bm{x}_t \mid \bm{c}) \;=\; -\frac{\beta(t)\,\alpha_t^2}{2\sigma_t^2}\Big(D - \frac{V_t(\bm{x}_t)}{\sigma_t^2}\Big) + R_{\mathrm{target}}(\eta_t).
\label{eq:general_rate}
\end{equation}
Hence, for two trajectories from the same initial state and with the same $q$, at guidance weights $w$ and $0$,
\begin{equation}
\log p_0(\bm{x}_0^{w} \mid \bm{c}) - \log p_0(\bm{x}_0^{0} \mid \bm{c}) \;=\; -\int_0^1 \frac{\beta(t)\,\alpha_t^2}{2\sigma_t^4}\big(V_t(\bm{x}_t^{w}) - V_t(\bm{x}_t^{0})\big)\,dt .
\label{eq:general_drift}
\end{equation}
For DGSCFG, the right-hand side of~\eqref{eq:general_drift} gains the forcing term $-\int_0^1 \eta_t R(\bm{x}_t^{w}, t; w)\,dt$.
\end{proposition}

Intuitively, Proposition~\ref{prop:general_drift} states that the more uncertain the denoiser along the guided path, the lower the final log-density. Importantly, it characterizes exactly what the decoupling leaves, and when this residual vanishes. For a Gaussian mixture, $V_t$ is nearly constant wherever the sample's component is unambiguous, so that $q$ nearly alone sets its density; the density changes mainly where the component of the sample is ambiguous, as at high noise, or changes along the trajectory, i.e., when guidance changes the content of the sample rather than its details (Appendix~\ref{app:beyond_gaussian}; Section~\ref{sec:gaussian}). In particular, a Gaussian conditional has a single component, so $V_t$ is constant, and we recover Proposition~\ref{prop:gaussian_exact}. Finally, by the law of total variance, $\mathbb{E}_{\bm{x}_t}[V_t(\bm{x}_t)] = \operatorname{tr}\operatorname{Cov}[\bm{x}_0 \mid \bm{c}] - \operatorname{tr}\operatorname{Cov}\big[\mathbb{E}[\bm{x}_0 \mid \bm{x}_t, \bm{c}]\big]$; in expectation, $V_t$ is thus the variance that posterior-mean predictions lack, which concurrent work identifies as the variance that guidance restores~\citep{backour2026guidance}, and here it is the quantity whose change along the guided path sets the remaining drift.

\subsection{Norm Control and the Spherical Retraction}
\label{sec:retraction}

The two constraints fix the \emph{direction} of the update, but not the \emph{length} of the guided estimates. Since the update is orthogonal to both $\epsc$ and $\hat{\bm{x}}_0^c$, it adds to their norms as a leg of a right triangle adds to the hypotenuse: expanding~\eqref{eq:d2_rule} at $\bm{g}^\star$ ($\gamma_2 = 1, \eta_t = 1$) gives
\begin{equation}
\|\bm{\epsilon}_{\mathrm{D}^2}\|^2 = \|\epsc\|^2 + w^2\|\Delta\bm{\epsilon}_\perp^{\text{joint}}\|^2,
\qquad
\|\hat{\bm{x}}_0^{\mathrm{D}^2}\|^2 = \|\hat{\bm{x}}_0^c\|^2 + \big(\tfrac{\sigma_t}{\alpha_t}\big)^2 w^2\|\Delta\bm{\epsilon}_\perp^{\text{joint}}\|^2,
\label{eq:norm_growth}
\end{equation}
where the linear cross terms vanish by~\eqref{eq:two_constraints}. Intuitively, the projection removes the first-order growth of both norms, but not the second-order growth $w^2\|\Delta\bm{\epsilon}_\perp^{\text{joint}}\|^2$, which is the squared length of the update itself and therefore remains for any projection.

\paragraph{Diffusion versus Flow Matching.}
Empirically, this growth matters far more on SD3.5 than on SDXL: on SDXL the projection alone suffices (Section~\ref{sec:sd}), whereas on SD3.5 every variant without norm control saturates at $w = 15$ (Table~\ref{tab:sd35_retraction_ladder}). This difference is not structural, since linear flow matching is a diffusion with data coefficient $t$ and noise coefficient $1 - t$, whose Euler step coincides with a DDIM step. Instead, by~\eqref{eq:norm_growth}, the excess grows with $w^2$ and, for the clean estimate, with $(\sigma_t/\alpha_t)^2$, which the time-schedule shift of SD3.5 raises at a given step. We therefore attribute the gap to the guidance scales, this shift, and the latent dimension of the two models, although we do not isolate the cause.

\paragraph{The Spherical Retraction.}
To control the second-order growth, we pair the projection with a \emph{spherical retraction}: after each update, we rescale the guided clean and noise estimates back to their target norms, $\|\hat{\bm{x}}_0^c\|$ and $\eta_t(q)\|\epsc\|$. This rescaling restores both norms exactly at no extra network cost, as EP-CFG~\citep{zhang2024epcfg} does for the whole prediction (Appendices~\ref{app:flow_matching} and~\ref{app:retraction_epcfg}). However, the retraction is not density-neutral: when $\gamma_2 < 1$, the guided clean estimate keeps a component along $\hat{\bm{x}}_0^c$, so rescaling it changes the velocity at first order in $w$ along a direction that is not orthogonal to the score; even at $\gamma_2 = 1$, the rescaling of the noise estimate changes its score-parallel coordinate at second order. The exact rescaling also shrinks the orthogonal part of the update (Appendix~\ref{app:why_plane}). Therefore, the decoupling results of Section~\ref{sec:method} apply to the projection alone, and on SD3.5, our evidence is empirical.

\section{Numerical Experiments}
\label{sec:validation}
We test $(a)$ whether the joint projection decouples density from $w$, as Section~\ref{sec:d2cfg} predicts, and $(b)$ whether the observable predictions carry over to text-to-image models at high guidance ($w \ge 10$), and how much of the gain on flow matching comes from the projection rather than the retraction.

\begin{figure}[t]
\centering
\begin{subfigure}{\linewidth}
\centering
\includegraphics[width=\linewidth]{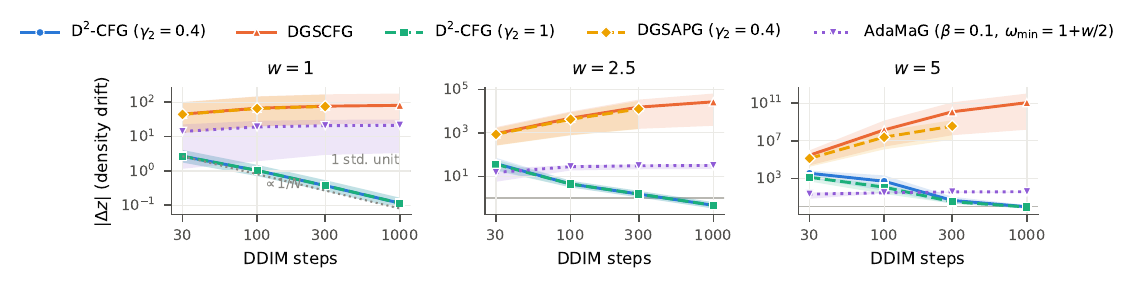}
\caption{Density drift $\Delta z(w, q)$ of the final samples vs.\ number of DDIM steps $N$ of each run ($\tilde{D} = D$).}
\label{fig:e1_drift}
\end{subfigure}

\vspace{3pt}
\begin{subfigure}{\linewidth}
\centering
\includegraphics[width=\linewidth]{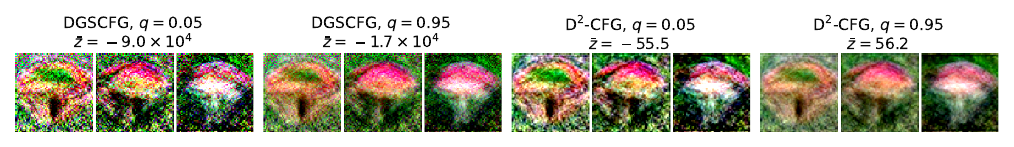}
\caption{Class 947 at $w = 2.5$ with $\tilde{D} = 1{,}024$ (first three samples per setting; full grids in Fig.~\ref{fig:mushroom}).}
\label{fig:e1_strip}
\end{subfigure}
\caption{{\textbf{Exact likelihoods in the linear diffusion model} ($D = 12{,}288$; $w = \tilde{w} - 1$). (a) $\Delta z(w, q)$ (Section~\ref{sec:gaussian}): median over four classes and $q \in \{0.05, 0.95\}$, band = min--max; gray line: one standard unit. The drift of $\text{D}^2$-CFG (both $\gamma_2$; curves overlap) is discretization error and vanishes as $N$ grows (Proposition~\ref{prop:gaussian_exact}); that of DGSCFG and DGSAPG grows, and exceeds $10^8$ at $w = 5$ (Appendix~\ref{app:e1_details}). AdaMaG: relative to the unguided sampler (Appendix~\ref{app:adamag_linear}). (b) $\bar z$: mean $z$; the dial alone ($w = 0$) gives $-54.8$ and $56.3$, and $\text{D}^2$-CFG lands there, whereas DGSCFG falls far below.}}
\label{fig:e1}
\end{figure}

\begin{table}[t]
\centering
\caption{{\textbf{Quantitative evaluation on MS-COCO 5k with fixed $q=0.30$ (SDXL; single seed).} $w = 7.5$ and $20$ correspond to standard CFG scales of $8.5$ and $21$. \textbf{Best} and \underline{second-best} per guidance scale. At $w=20$, $\text{D}^2\text{-CFG}$ has the best FID, CLIP, Precision, and ImageReward ($\gamma_2 = 0.4$) and the best Recall ($\gamma_2 = 1.0$); among the metrics repeated over three seeds, only the FID gain over DGSAPG and the slightly higher saturation at $\gamma_2 = 0.4$ stand out from the seed spread (Table~\ref{tab:seed_variation}). IR: ImageReward.}}
\label{tab:t2i_sdxl_5k_compact_g1}
\begin{tabular}{llcccccc}
\toprule
$\bm{w}$ & \textbf{Method} & \textbf{FID} $\downarrow$ & \textbf{CLIP} $\uparrow$ & \textbf{Prec.} $\uparrow$ & \textbf{Rec.} $\uparrow$ & \textbf{Sat.} $\downarrow$ & \textbf{IR} $\uparrow$ \\
\midrule
\multirow{7}{*}{$7.5$}
 & Standard CFG & \textbf{23.23} & 27.00 & \textbf{0.735} & 0.615 & 22.49\% & 0.7981 \\
 & DGSCFG & 23.30 & 26.98 & \textbf{0.735} & \underline{0.616} & 23.04\% & \textbf{0.8120} \\
 & TSR & \underline{23.28} & 27.00 & \underline{0.731} & \underline{0.616} & 22.50\% & 0.7988 \\
 & DGSAPG ($\gamma_2 = 1.0$) & 23.79 & \textbf{27.06} & 0.723 & 0.610 & \textbf{18.14\%} & 0.7539 \\
 & DGSAPG ($\gamma_2 = 0.4$) & 23.34 & 27.01 & \textbf{0.735} & \underline{0.616} & 21.48\% & 0.8045 \\
 & $\text{D}^2\text{-CFG}$ ($\gamma_2 = 1.0$, Ours) & 23.78 & \underline{27.04} & 0.720 & 0.611 & \underline{18.62\%} & 0.7672 \\
 & $\text{D}^2\text{-CFG}$ ($\gamma_2 = 0.4$, Ours) & 23.35 & 27.00 & \underline{0.731} & \textbf{0.628} & 21.87\% & \underline{0.8110} \\
\midrule
\multirow{7}{*}{$20.0$}
 & Standard CFG & 25.29 & 27.29 & 0.683 & 0.596 & 32.44\% & 0.8838 \\
 & DGSCFG & 25.08 & 27.31 & 0.692 & 0.593 & 32.90\% & 0.8847 \\
 & TSR & 25.42 & 27.29 & 0.693 & 0.593 & 32.42\% & 0.8826 \\
 & DGSAPG ($\gamma_2 = 1.0$) & 25.23 & 27.27 & 0.689 & \underline{0.599} & \textbf{28.00\%} & 0.8814 \\
 & DGSAPG ($\gamma_2 = 0.4$) & 25.32 & 27.31 & 0.678 & 0.594 & 31.12\% & 0.8850 \\
 & $\text{D}^2\text{-CFG}$ ($\gamma_2 = 1.0$, Ours) & \underline{24.81} & \underline{27.32} & \underline{0.696} & \textbf{0.605} & \underline{28.34\%} & \underline{0.8934} \\
 & $\text{D}^2\text{-CFG}$ ($\gamma_2 = 0.4$, Ours) & \textbf{24.79} & \textbf{27.34} & \textbf{0.706} & 0.591 & 31.40\% & \textbf{0.8994} \\
\bottomrule
\end{tabular}
\end{table}

\subsection{Exact Likelihoods in a Linear Diffusion Model}
\label{sec:gaussian}

\paragraph{Setup.} Since likelihoods are expensive to compute for text-to-image models, we answer $(a)$ in the optimal linear diffusion models of~\citet{li2026towards} for ImageNet $64 \times 64$, i.e., diffusion models of Gaussian data, where scores and log-densities are exact, and which approximate trained diffusion models at high to moderate noise levels (Appendix~\ref{sec:linear_model}). We sample four classes with DDIM from the exact noisy marginal of the class, $\mathcal{N}(\bm{\mu}_c, \bm{\Sigma}_c + \sigma_{\max}^2\mathbf{I})$, so that at $w = 0$ the sampler lands on the class distribution, and compare $\text{D}^2$-CFG with DGSCFG and DGSAPG at $q \in \{0.05, 0.95\}$.

\paragraph{Metric.} We standardize the exact log-density of each final sample $\bm{x}$ under its class (Appendix~\ref{app:e1_details}) as $z = (\log p(\bm{x} \mid c) - \mathbb{E}[\log p])/\sqrt{D/2}$, so that exact class samples have $z \approx \mathcal{N}(0, 1)$, and one unit is the standard deviation of their log-densities. For each method, we run the sampler with $N$ DDIM steps from the same $n$ initial states, once with guidance weight $w$ and once with $w = 0$, at the same $q$, and report the mean difference between the final samples, $\Delta z(w, q) \coloneqq \frac{1}{n}\sum_{i} \big[z(\bm{x}^{(i)}_{w, q}) - z(\bm{x}^{(i)}_{0, q})\big]$. Since the two runs differ only in $w$, the difference removes the shift set by the dial and the bias of the unguided finite-step sampler; what remains is the density change caused by guidance, including its discretization error. $\Delta z(w, q)$ is thus the density change caused by guidance alone, and Proposition~\ref{prop:gaussian_exact}, which states that the final log-density does not depend on $w$, predicts $\Delta z(w, q) = 0$ for $\text{D}^2$-CFG in continuous time. Repeating the runs for $N$ from $30$ to $1{,}000$ steps separates discretization error, which vanishes as $N$ grows, from a density forcing, which does not.

\paragraph{Results.} As predicted by Proposition~\ref{prop:gaussian_exact}, the drift of $\text{D}^2$-CFG, both with the full joint projection ($\gamma_2 = 1$) and with $\gamma_2 = 0.4$, is only discretization error: it vanishes as the number of steps grows, to below one standard unit at $w \le 2.5$ with $1{,}000$ steps (Fig.~\ref{fig:e1_drift}). At $30$ steps, as in our text-to-image runs, $\text{D}^2$-CFG still drifts (Appendix~\ref{app:e1_details}). In contrast, the drift of DGSCFG grows with the number of steps, to tens or hundreds of units at $w = 1$, and DGSAPG behaves the same, so composing APG with DGS does not remove the coupling~\eqref{eq:apg_leak}. The score projection alone keeps the density but leaves the amplitude gain ($\gamma_2 = 0$; Appendix~\ref{app:adamag_linear}); only the joint projection controls both. In this model, the three controls are independent: $w$ raises class specificity at fixed density, as measured by the implicit classifier $\log p(\bm{x} \mid c) - \log p(\bm{x})$ (Table~\ref{tab:e2_specificity}); $q$ shifts the density by nearly the same amount at every $w$ tested (Fig.~\ref{fig:e1_strip}; Appendix~\ref{sec:linear_model}), with smoother samples at high $q$ and more detail at low $q$; and $\gamma_2$ lowers the amplitude without changing the density (Appendix~\ref{app:adamag_linear}).

\paragraph{What $w$ Still Does.} Proposition~\ref{prop:gaussian_exact} fixes the final log-density, which raises the question of what $w$ still does. Let $\ell_t(\bm{x}) \coloneqq \log p_t(\bm{x} \mid c) - \log p_t(\bm{x})$ denote the implicit classifier that CFG sharpens, so that $\deps = -\sigma_t\nabla\ell_t$. The $\text{D}^2$-CFG update $w\bm{P}\deps$, with $\bm{P}$ the orthogonal projector onto $\mathcal{V}_2^\perp$, changes $\ell_t$ at first order with the same sign as the CFG update, since $\langle \bm{P}\deps, \deps\rangle = \|\bm{P}\deps\|^2 \ge 0$, while it leaves $\log p_t(\bm{x} \mid c)$ unchanged at first order: $w$ moves samples along the level set of the conditional density, toward regions that the unconditional model finds less likely. Table~\ref{tab:e2_specificity} confirms this with exact $\ell$: $\text{D}^2$-CFG raises $\ell$ at every $w$ while its density stays put ($|\Delta z| \le 0.65$ at $w = 2.5$ in every class; the table shows class means), and at $w = 0.5$ it retains $64\%$ of the gain of CFG in $\ell$ with a density drift about $1{,}000$ times smaller. At $w = 2.5$, the samples of CFG and DGSCFG move so far from the target density that the posterior of the target class among the four classes drops from $1$ to $0$ for three of the four classes, whereas it stays at $1$ for $\text{D}^2$-CFG at every $w$ (Appendix~\ref{app:e2_specificity}).

\begin{table}[t]
\centering
\caption{{\textbf{Class specificity at fixed density in the linear diffusion model} (mean over four classes; $N = 1{,}000$; $500$ samples per setting; $w = \tilde{w} - 1$). $\Delta\ell$: change, relative to $w = 0$, of the implicit classifier $\log p(\bm{x} \mid c) - \log p(\bm{x})$, in $10^3$ nats; $\Delta z$: change of the standardized log-density, as in Fig.~\ref{fig:e1}.}}
\label{tab:e2_specificity}
\begin{tabular}{lcccccc}
\toprule
 & \multicolumn{2}{c}{$w = 0.5$} & \multicolumn{2}{c}{$w = 1$} & \multicolumn{2}{c}{$w = 2.5$} \\
\cmidrule(lr){2-3}\cmidrule(lr){4-5}\cmidrule(lr){6-7}
\textbf{Method} & $\Delta\ell$ & $\Delta z$ & $\Delta\ell$ & $\Delta z$ & $\Delta\ell$ & $\Delta z$ \\
\midrule
Standard CFG & $10.5$ & $-18$ & $57.1$ & $-88$ & $6.4 \times 10^4$ & $-2.9 \times 10^4$ \\
DGSCFG ($q = 0.05$) & $12.6$ & $-22$ & $68.8$ & $-106$ & $7.6 \times 10^4$ & $-3.4 \times 10^4$ \\
DGSCFG ($q = 0.95$) & $8.3$ & $-14$ & $45.5$ & $-70$ & $5.3 \times 10^4$ & $-2.4 \times 10^4$ \\
\midrule
$\text{D}^2$-CFG ($q = 0.05$) & $8.1$ & $-0.02$ & $18.6$ & $-0.14$ & $41.0$ & $-0.57$ \\
$\text{D}^2$-CFG ($q = 0.5$) & $6.7$ & $-0.02$ & $15.4$ & $-0.11$ & $34.0$ & $-0.47$ \\
$\text{D}^2$-CFG ($q = 0.95$) & $5.3$ & $-0.01$ & $12.2$ & $-0.09$ & $26.9$ & $-0.38$ \\
\bottomrule
\end{tabular}
\end{table}

\paragraph{Non-Gaussian Data.} With a four-class Gaussian mixture as the conditional, the prediction of Proposition~\ref{prop:general_drift} matches the measured drift of $\text{D}^2$-CFG with a per-sample correlation of $1.000$ (Appendix~\ref{app:beyond_gaussian}). Samples that end in the same mixture component as at $w = 0$ keep their log-density ($|\Delta z| \le 0.06$), whereas the $24$--$43\%$ of samples that guidance moves to another component change it by the difference between components (Table~\ref{tab:mixture_modes}). For a multimodal conditional, $q$ thus sets the density within each mode, and guidance that moves a sample to another mode, i.e., a semantic change, also changes its density.

\subsection{Text-to-Image Generation}
\label{sec:sd}

\begin{figure}[t]
    \centering
    \includegraphics[width=0.95\linewidth]{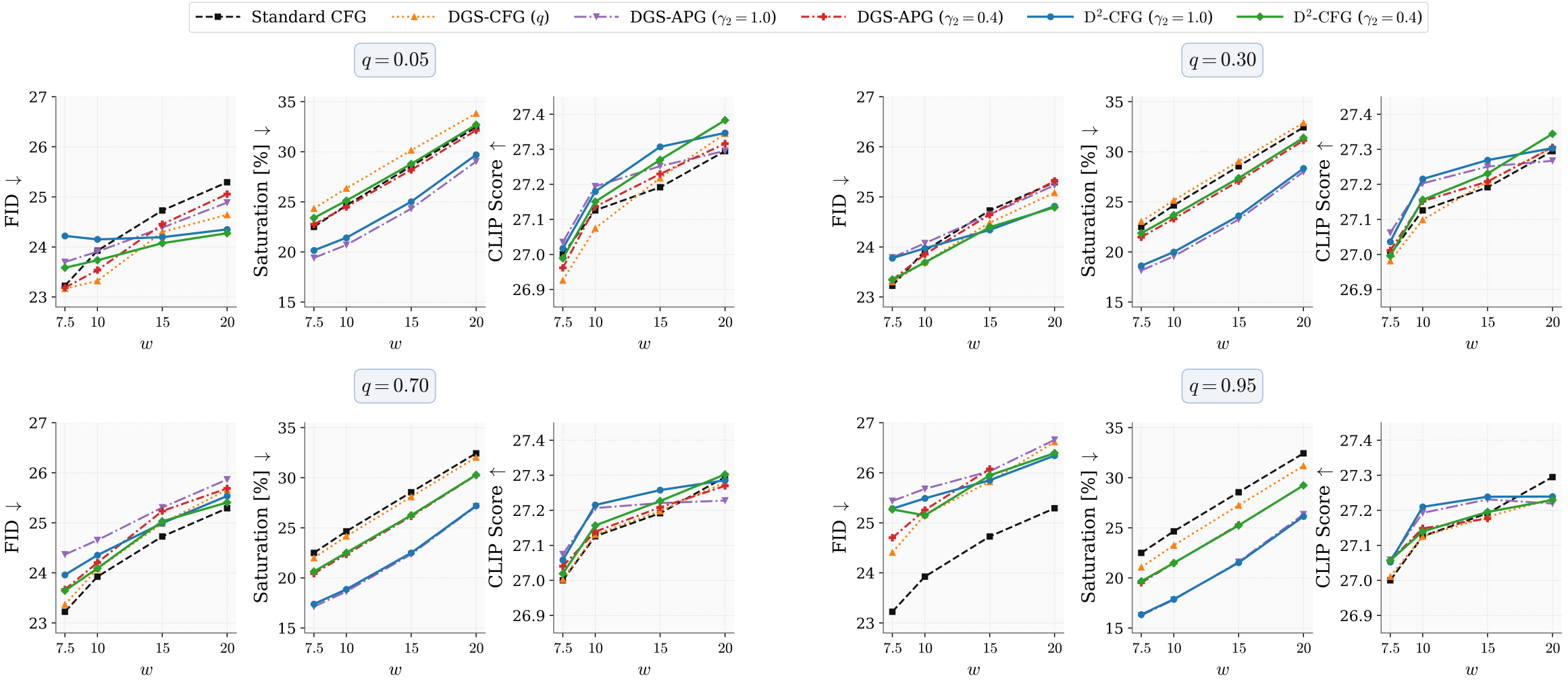}
\caption{{\textbf{Guidance sweeps across quantiles $q$ on MS-COCO 5k (SDXL).} Each panel fixes $q$ and sweeps $w$; standard CFG does not depend on $q$. $\gamma_2 = 1.0$ lowers saturation relative to CFG and DGSCFG at every $q$, whereas $\gamma_2 = 0.4$ does so only for $q \ge 0.30$. For $q \le 0.30$, $\text{D}^2$-CFG has the lowest FID and the highest CLIP at $w = 20$; for $q = 0.95$, standard CFG has the lowest FID at every $w$.}}
\label{fig:sdxl_q_sweeps_w}
\end{figure}

\paragraph{Setup and Metrics.} We evaluate on SDXL~\citep{podell2024sdxl} (we used 30-step DDIM) for diffusion and SD3.5-Medium~\citep{esser2024scaling} (we used 28-step Euler ODE) for flow matching, using 5k caption--image pairs from MS-COCO 2014~\citep{lin2014microsoft} and 5k prompts from Pick-a-Pic~\citep{kirstain2023pick}.
$\text{D}^2$-CFG uses one default per model family, $q = 0.30$ and $\gamma_2 = 0.4$ (SDXL) or $0.6$ (SD3.5), so that only $w$ is tuned, as in standard CFG; we also report $\gamma_2 = 1.0$ to illustrate the contrast--saturation trade-off ($q$-sweeps in Fig.~\ref{fig:sdxl_q_sweeps_w}). On SDXL we use $\tilde{D} = D$, so that $q$ approximates a per-step quantile; on SD3.5, where the dial loses its effect with $\tilde{D} = D$, we use $\tilde{D} = 1{,}024$ (Appendix~\ref{sec:density_calibration}).
We report FID~\citep{heusel2017gans}, CLIP Score~\citep{hessel2021clipscore}, and precision and recall~\citep{kynkaanniemi2019improved} in DINOv2 feature space~\citep{oquab2024dinov2, stein2023exposing}; HSV saturation and RMS contrast~\citep{sadat2024apg}; and ImageReward~\citep{xu2023imagereward}, with PickScore~\citep{kirstain2023pick} and HPSv2~\citep{wu2023human} in Appendix~\ref{app:quant_results}.
Lastly, (i)~we refer to $w \ge 10$ as high guidance; (ii)~tables report a single sampling seed unless noted, with three-seed checks at the highest scales in Tables~\ref{tab:seed_variation} and~\ref{tab:seed_variation_sd35}; and (iii)~SD3.5 baselines run without spherical retraction except in Table~\ref{tab:sd35_ret_main}.

\paragraph{Baselines.} We compare $\text{D}^2\text{-CFG}$ against standard CFG, DGS~\citep{karczewski2025dgs} applied directly to CFG (DGSCFG), DGSAPG, which combines DGS with APG~\citep{sadat2024apg}, and TSR~\citep{xu2025temporal}; for flow matching, we also include CFG-Zero*~\citep{fan2025cfg}. DGSAPG applies APG's projection along $\hat{\bm{x}}_0^c$ with the same $\gamma_2$ as $\text{D}^2\text{-CFG}$ and no score projection, without APG's momentum and norm threshold, separate mechanisms that could be added to either method, so that the comparison isolates the score projection; TSR uses its defaults ($k = 0.93$, $\sigma = 3.0$). Since the methods trade the metrics off differently, Fig.~\ref{fig:t2i_pareto_metrics} also compares them on SDXL along the FID--CLIP frontier across $w$, including TCFG~\citep{kwon2025tcfg}, which operates at a different effective guidance scale. As we do not compute likelihoods for text-to-image models, we organize the results by the predictions of Section~\ref{sec:d2cfg} that concern observable quantities.

\begin{figure*}[t]
    \centering
    \includegraphics[width=1.0\linewidth]{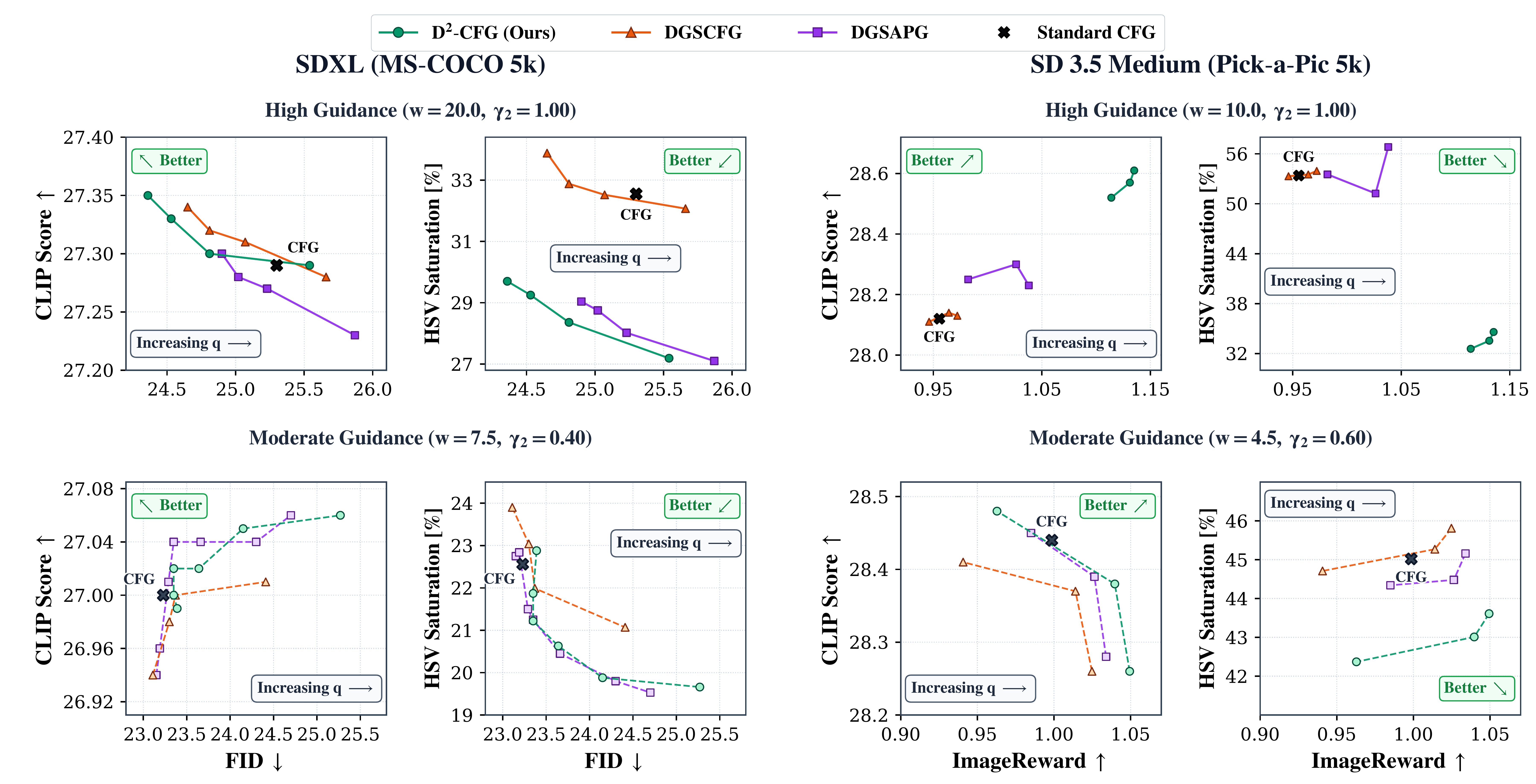}
    \caption{{\textbf{Guidance Pareto frontiers across density quantiles $q$} on SDXL (MS-COCO 5k, left) and SD~3.5 Medium (Pick-a-Pic 5k, right) at high (top, solid) and moderate guidance (bottom, dashed); $w$ ($= \tilde{w} - 1$) and $\gamma_2$ as in the panel titles, matched between $\text{D}^2\text{-CFG}$ and DGSAPG (flow-matching models operate at smaller guidance scales, and the best $\gamma_2$ differs between the two models); $q \in [0.05, 0.95]$. At high guidance, $\text{D}^2\text{-CFG}$ extends the FID--CLIP and saturation frontiers on SDXL and lies above the SD3.5 baselines, which run without retraction (Table~\ref{tab:sd35_ret_main} separates the two ingredients).}}
    \label{fig:fid-clip-sdxl-all}
\end{figure*}

\begin{figure*}[t]
    \centering
    \includegraphics[width=1.0\linewidth]{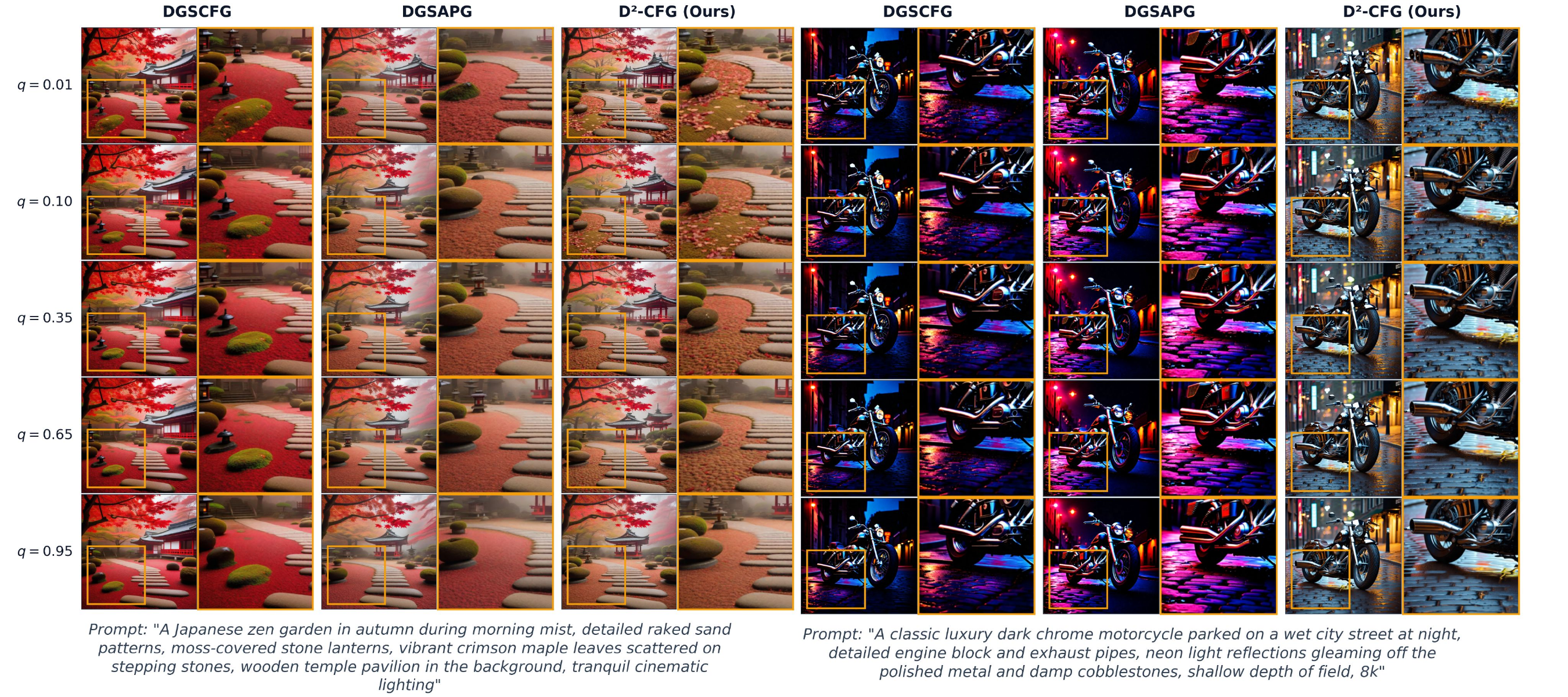}
    \caption{{\textbf{Qualitative comparison across density quantiles $q$ at high guidance ($w = 15.0$; SDXL left, SD3.5 right).}
    For each prompt, we compare DGSCFG, DGSAPG, and $\text{D}^2\text{-CFG}$ across $q \in \{0.01, 0.10, 0.35, 0.65, 0.95\}$.
    Lower $q$ adds detail and complexity to the background.}}
    \label{fig:q_images}
\end{figure*}

\paragraph{The Effect of the Score Projection Grows with $w$.}
DGSAPG and $\text{D}^2$-CFG share the amplitude projection and differ in the score component~\eqref{eq:apg_leak}, which DGSAPG keeps and whose density forcing grows with $w$~\eqref{eq:R-derivation}, so the effect of removing it should grow with $w$, as the drift of DGSAPG does in the linear model (Fig.~\ref{fig:e1_drift}). At moderate guidance ($w = 7.5$), the two have the same FID, and all methods perform comparably, with standard CFG attaining the best FID (Fig.~\ref{fig:fid-clip-sdxl-all}; Table~\ref{tab:t2i_sdxl_5k_compact_g1}). As $w$ grows, so does the FID gain of $\text{D}^2$-CFG over DGSAPG, to $0.6$--$0.8$ at $w = 25$ (Table~\ref{tab:d2_minus_dgsapg}), and sweeping the weight of the score projection shows the same trend (Appendix~\ref{app:gamma_sweep}). The two remain matched on CLIP, and DGSAPG stays slightly less saturated. Over three seeds at $w = 20$, the FID gain is about twice the standard deviation of the difference, whereas the differences in CLIP, precision, and recall stay below $1.3$ standard deviations, and the saturation of $\text{D}^2$-CFG is slightly higher, by one to two standard deviations (Table~\ref{tab:seed_variation}).

\paragraph{The Amplitude Projection Controls Saturation.}
For standard CFG, the amplitude gain~\eqref{eq:cfgx0} is directly visible: from $w = 7.5$ to $w = 20$, saturation rises from $22\%$ to $32\%$, and both precision and recall drop; DGSCFG, which has no amplitude projection, follows the same trend. The amplitude projection lowers saturation at every $w$, by $3$--$6$ points from $\gamma_2 = 0$ to $\gamma_2 = 1$ (Appendix~\ref{app:gamma_sweep}): full projection ($\gamma_2 = 1.0$) strongly suppresses oversaturation in both $\text{D}^2$-CFG and DGSAPG, while $\gamma_2 = 0.4$ balances CLIP, contrast, and mode coverage (Recall) at a similar FID (Table~\ref{tab:t2i_sdxl_5k_larger}). The preference proxy ImageReward rises with guidance up to $w \approx 20$ for every method and falls at $w = 25$, and $\text{D}^2$-CFG has the best ImageReward at every $w \ge 10$ (single seed); since preference proxies tend to reward saturated images~\citep{xie2026guidance}, it matters that these gains come with lower saturation than standard CFG and DGSCFG at every $w \ge 10$.

\begin{table}[t]
\centering
\caption{{\textbf{Retraction versus projection on SD3.5} (Pick-a-Pic 5k, $q = 0.30$, $\gamma_2 = 0.6$ for DGSAPG and $\text{D}^2$-CFG; single seed). $w = 10$ and $15$ correspond to standard CFG scales of $11$ and $16$; IR denotes ImageReward. Without the retraction (top), every variant saturates; with it (bottom), the retraction accounts for most of the gain and the projection adds a smaller one, of which only the lower saturation at $w = 15$ exceeds the seed spread measured on MS-COCO (Table~\ref{tab:seed_variation_sd35}). \textbf{Best} per column; full ablation in Table~\ref{tab:sd35_retraction_ladder}.}}
\label{tab:sd35_ret_main}
\begin{tabular}{lcccccccc}
\toprule
 & & \multicolumn{3}{c}{$w = 10$} & & \multicolumn{3}{c}{$w = 15$} \\
\cmidrule(lr){3-5}\cmidrule(lr){7-9}
\textbf{Variant} & \textbf{Retr.} & \textbf{IR} $\uparrow$ & \textbf{CLIP} $\uparrow$ & \textbf{Sat.} $\downarrow$ & & \textbf{IR} $\uparrow$ & \textbf{CLIP} $\uparrow$ & \textbf{Sat.} $\downarrow$ \\
\midrule
Standard CFG & \xmark & 0.96 & 28.12 & 53.4\% & & 0.51 & 26.97 & 56.4\% \\
DGSAPG & \xmark & 1.02 & 28.38 & 51.8\% & & 0.66 & 27.28 & 59.7\% \\
$\text{D}^2$-CFG & \xmark & 1.01 & 28.21 & 55.1\% & & 0.66 & 27.19 & 59.6\% \\
\midrule
Standard CFG & \cmark & 1.13 & 28.66 & 44.1\% & & 1.12 & 28.47 & 45.9\% \\
DGSCFG & \cmark & 1.14 & 28.65 & 44.3\% & & 1.13 & 28.52 & 46.2\% \\
DGSAPG & \cmark & 1.16 & 28.65 & 43.7\% & & 1.16 & 28.65 & 45.7\% \\
$\text{D}^2$-CFG (Ours) & \cmark & \textbf{1.18} & \textbf{28.67} & \textbf{43.5\%} & & \textbf{1.17} & \textbf{28.68} & \textbf{44.4\%} \\
\bottomrule
\end{tabular}
\end{table}

\paragraph{The Projection Does Not Control Norm Growth.}
By~\eqref{eq:norm_growth}, the projection controls the norms of the guided estimates only to first order, and the remaining growth is quadratic in $w$ for any basis (Section~\ref{sec:retraction}). On SD3.5, where this growth matters most, every method without norm control degrades at high guidance (Fig.~\ref{fig:fid-clip-sdxl-all}, right; Tables~\ref{tab:t2i_sd35_5k}--\ref{tab:t2i_sd35_pickapic_5k}): saturation reaches about $50\%$ at $w = 10$, and at $w = 15$ ImageReward drops sharply, to $0.51$--$0.70$ (CFG-Zero* drops less); the projection alone does not prevent this. The spherical retraction removes most of the degradation: with it, standard CFG reaches an ImageReward of $1.12$ at $w = 15$, against $0.51$ without it (Table~\ref{tab:sd35_ret_main}). On top of the retraction, the projection adds a smaller gain over the strongest retraction-matched baseline (DGSAPG with retraction); of this gain, only the lower saturation at $w = 15$ exceeds the seed spread measured on MS-COCO (Table~\ref{tab:seed_variation_sd35}), and the ImageReward gains were not tested across seeds. On MS-COCO, $\text{D}^2$-CFG has the best FID at $w = 15$, far below that of the baselines without retraction ($27.5$--$28.3$ against $\ge 35.8$), but trails DGSCFG by up to $1.7$ FID at $w = 7.5$--$10$; at $w = 15$, full projection ($\gamma_2 = 1.0$) removes too much contrast.

\paragraph{The Dial Controls Detail.}
With the score-parallel forcing removed, $q$ is the only direct control on density, and traversing it changes the level of detail at each $w$ tested, a \emph{perception--density} relationship visible both qualitatively (Fig.~\ref{fig:q_images}) and quantitatively (Fig.~\ref{fig:sdxl_q_sweeps_w}; more in Appendices~\ref{app:additional_exp} and~\ref{app:ablation}). High density ($q = 0.95$) gives smooth, low-variance images with less saturation but oversmoothed textures, and a higher FID than standard CFG at every $w$; low density ($q \le 0.30$) adds high-frequency detail, and at $w = 20$, $\text{D}^2\text{-CFG}$ then has the lowest FID and the highest CLIP. This matches the linear model, where high $q$ moves samples toward the class mean, smoothing them, and low $q$ moves them outward, adding texture (Appendix~\ref{sec:linear_model}).

\section{Discussion and Limitations}
\label{sec:discussion}

We showed that the CFG update couples prompt alignment with density through its component along the score and with amplitude through its component along the clean estimate, and that, since the two directions are not orthogonal, removing them one after the other does not remove both. The joint projection of $\text{D}^2$-CFG removes both and leaves density and amplitude to explicit controls, $q$ and $\gamma_2$; the decoupling is exact for Gaussian data, and at high guidance $\text{D}^2$-CFG reduces oversaturation on SDXL and SD3.5 while maintaining prompt alignment. In text-to-image models, where density is expensive to measure, the results are consistent with the observable predictions of the analysis (Section~\ref{sec:sd}). More broadly, corrections that each act on one direction of the update interact whenever their directions are not orthogonal, so they are better designed jointly than composed. In concurrent work, \citet{backour2026guidance} explain why guidance improves samples by modeling the prediction errors of the two branches, which guidance scales up to restore the variance that posterior-mean predictions lack; we instead analyze how the guidance update, including the conditioning signal that separates the branches, couples prompt alignment with sample density.

Our evidence has limits. First, the benefits of $\text{D}^2$-CFG concentrate at high guidance. At moderate scales, it performs comparably to CFG and existing variants on SDXL and trails DGSCFG on SD3.5 by $0.6$--$1.7$ FID at $w = 7.5$--$10$, and our SDXL evaluation starts at $w = 7.5$, a standard scale of $8.5$, above common default settings. Second, on SD3.5 most of the gain comes from the spherical retraction, since the projection does not control norm growth; the projection adds a smaller gain on top (Table~\ref{tab:sd35_ret_main}). The retraction also reintroduces a density forcing, first order in $w$ for $\gamma_2 < 1$, so our decoupling results apply to the projection alone, and on SD3.5 our evidence is empirical (Section~\ref{sec:retraction}). Third, the dial sets the density, but no single density is best: high density ($q = 0.95$) gives smoother images with a higher FID than standard CFG (Fig.~\ref{fig:sdxl_q_sweeps_w}), so $q$ must be chosen, as $w$ is. Despite its name, $q$ is also not the quantile of the final density that a sample reaches, but a monotone control whose effect depends on $\tilde{D}$ (Appendix~\ref{sec:density_calibration}). Fourth, the decoupling is exact only for a Gaussian conditional (Proposition~\ref{prop:gaussian_exact}) and holds only within each mode for multimodal ones (Proposition~\ref{prop:general_drift}). On learned models, $\bm{\epsilon}_c$ only approximates the score of the model's own density, so the component of the update along the score error can still shift the model's likelihood. Our evidence for the decoupling in text-to-image models is indirect, and at about $30$ steps, discretization drift may also matter (Section~\ref{sec:gaussian}). Finally, we do not evaluate guidance-distilled models or image editing.

These limitations suggest several directions for future work. A step-dependent $\gamma_2$, full in the early, layout-setting steps and relaxed at low noise, is a natural extension. Characterizing the distribution that $\text{D}^2$-CFG samples from, which differs from the tilted one of standard CFG, remains an open question. Few-step flow-map models build CFG into their training target~\citep{gengmean} and thus inherit the same density forcing; extending the decoupling to them is a natural next step. Finally, image restoration is a promising application, connecting density control with the distortion--perception trade-off.

\makeatletter
\if@accepted

\subsubsection*{Acknowledgments}
The authors thank Ashwini Pokle for useful discussions and feedback on the manuscript.
\fi
\makeatother

\clearpage
\bibliography{citations}
\bibliographystyle{tmlr}

\newpage
\appendix
\raggedbottom

\addtocontents{toc}{\protect\setcounter{tocdepth}{1}}
\renewcommand{\contentsname}{Appendix Contents}
\tableofcontents
\hrule

\section{Algorithm and Implementation Details}
\label{app:implementation_details}

Alg.~\ref{alg:d2cfg} summarizes our method for diffusion models (probability-flow ODE or DDIM); Alg.~\ref{alg:d2cfg_fm} in Appendix~\ref{app:flow_matching} gives the flow-matching variant.

\begin{algorithm}[H]
\caption{$\text{D}^2$-CFG Sampling Algorithm (Probability-Flow ODE / DDIM)}
\label{alg:d2cfg}
\begin{algorithmic}[1]
\REQUIRE Conditional and unconditional score networks $\bm{\epsilon}_\theta(\cdot, t, c)$ and $\bm{\epsilon}_\theta(\cdot, t, \varnothing)$; noise schedule $\{\alpha_t, \sigma_t\}_{t=0}^T$; guidance scale $w \ge 0$; density quantile $q \in (0, 1)$; effective dimension $\tilde{D}$ ($D$ for SDXL); amplitude-projection weight $\gamma_2 \in [0, 1]$.
\STATE Initialize latent state $\bm{x}_T \sim \mathcal{N}(\bm{0}, \bm{I})$.
\FOR{$k = T$ \textbf{downto} $1$}
    \STATE Evaluate conditional and unconditional noise predictions: $\bm{\epsilon}_c \leftarrow \bm{\epsilon}_\theta(\bm{x}_{t_k}, t_k, c), \quad \bm{\epsilon}_u \leftarrow \bm{\epsilon}_\theta(\bm{x}_{t_k}, t_k, \varnothing)$
    \STATE Compute clean image estimate and guidance difference: $\hat{\bm{x}}_0^c \leftarrow \frac{\bm{x}_{t_k} - \sigma_{t_k}\bm{\epsilon}_c}{\alpha_{t_k}}, \quad \Delta\bm{\epsilon} \leftarrow \bm{\epsilon}_c - \bm{\epsilon}_u$
    \STATE Construct orthonormal basis for $\mathcal{V}_2 = \operatorname{span}\{\bm{\epsilon}_c, \hat{\bm{x}}_0^c\}$ via Gram--Schmidt (score direction first; the order matters for $\gamma_2 < 1$):
    \STATE \quad $\hat{\bm{e}}_1 \leftarrow \frac{\bm{\epsilon}_c}{\|\bm{\epsilon}_c\|}, \qquad \tilde{\bm{e}}_2 \leftarrow \hat{\bm{x}}_0^c - \langle \hat{\bm{x}}_0^c, \hat{\bm{e}}_1\rangle \hat{\bm{e}}_1, \qquad \hat{\bm{e}}_2 \leftarrow \frac{\tilde{\bm{e}}_2}{\|\tilde{\bm{e}}_2\|}$
    \STATE Project guidance update onto $\mathcal{V}_2^\perp$: $\Delta\bm{\epsilon}_\perp^{\mathrm{joint}} \leftarrow \Delta\bm{\epsilon} - \langle \Delta\bm{\epsilon}, \hat{\bm{e}}_1\rangle \hat{\bm{e}}_1 - \gamma_2\langle \Delta\bm{\epsilon}, \hat{\bm{e}}_2\rangle \hat{\bm{e}}_2$
    \STATE Compute density scale factor: $\eta_{t_k}(q) \leftarrow 1 + \frac{D\sqrt{2/\tilde{D}}\,\Phi^{-1}(q)}{\|\bm{\epsilon}_c\|^2}$ if $\operatorname{logSNR}(t_k) \le 1$, else $\eta_{t_k}(q) \leftarrow 1$
    \STATE Build guided noise prediction and step ODE: $\bm{\epsilon}_{\mathrm{D}^2} \leftarrow \eta_{t_k}(q)\bm{\epsilon}_c + w\,\Delta\bm{\epsilon}_\perp^{\mathrm{joint}}, \quad \bm{x}_{t_{k-1}} \leftarrow \text{ODEStep}(\bm{x}_{t_k}, \bm{\epsilon}_{\mathrm{D}^2})$
\ENDFOR
\STATE \textbf{return} Generated sample $\bm{x}_0$.
\end{algorithmic}
\end{algorithm}
\vspace{-0.5cm}
\paragraph{Models.}
We use SDXL-base-1.0, a $2.6$B UNet on $4 \times 128 \times 128$ latents ($D = 65{,}536$), sampled with 30 DDIM~\citep{song2020denoising} steps over $w \in [7.5, 25.0]$, and SD3.5 Medium, a $2$B MMDiT on $16 \times 128 \times 128$ latents ($D = 262{,}144$), sampled with 28 Euler steps over $w \in [4.5, 15.0]$ ($w = 20$ in Fig.~\ref{fig:gamma1_ablation_sd35}), both at $1024 \times 1024$ resolution. In practice, the per-step Gram--Schmidt orthogonalization requires only two inner products in latent space, adding negligible runtime and memory overhead.

\section{Additional Qualitative Results}
\label{app:additional_exp}

\begin{figure}[H]
    \centering
    \includegraphics[width=0.96\linewidth,height=0.86\textheight,keepaspectratio]{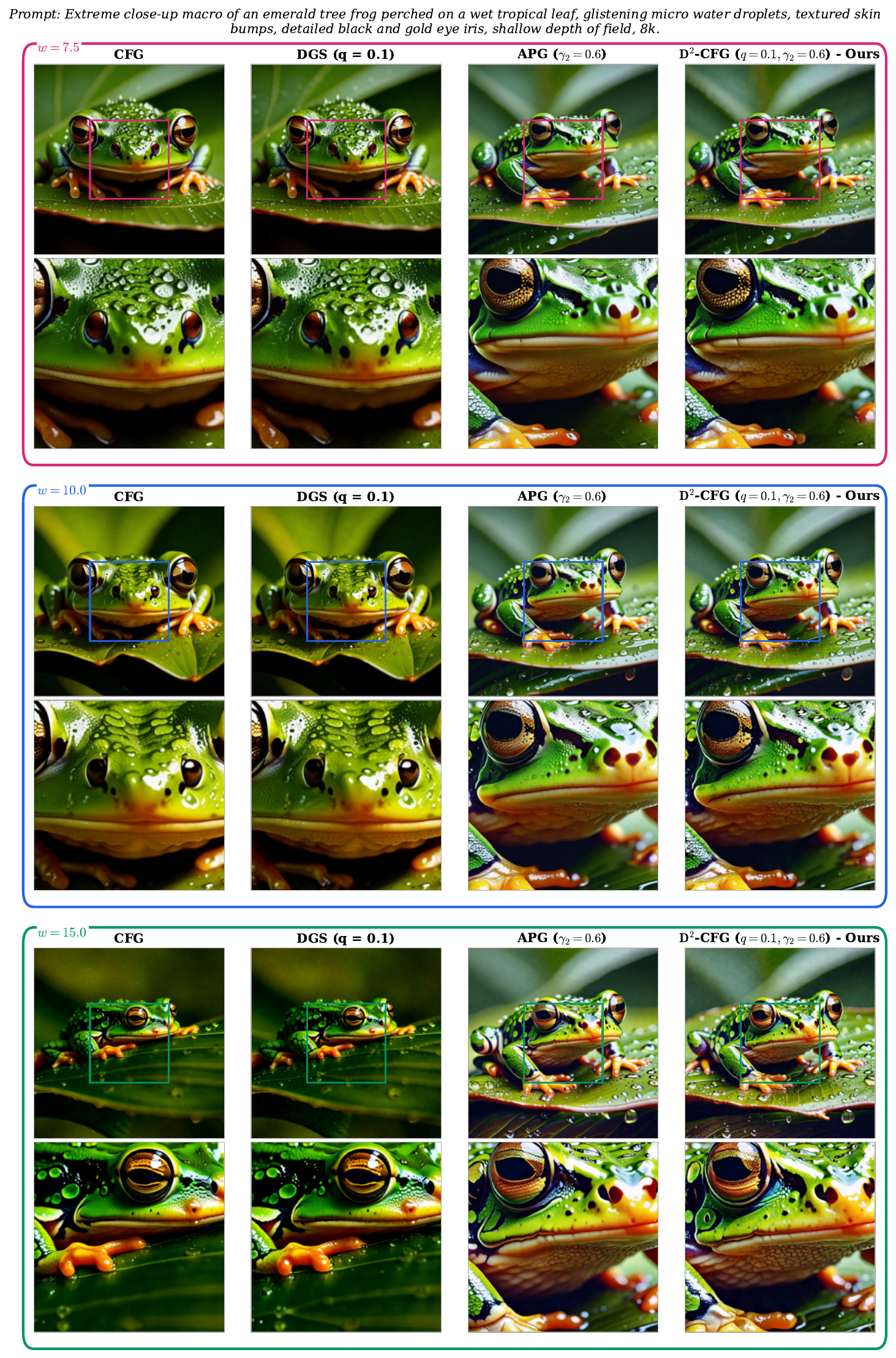}
    \caption{\textbf{Qualitative comparison on SD3.5 ($w \in \{7.5, 10, 15\}$; DGS and $\text{D}^2$-CFG at $q = 0.1$).} Standard CFG and DGS suffer from severe oversaturation and prompt misalignment as $w$ grows. APG and $\text{D}^2$-CFG both avoid oversaturated, clipped colors in this example; in addition, $\text{D}^2$-CFG exposes the density dial, which at $q = 0.1$ keeps fine skin texture at every guidance scale shown.}
    \label{fig:app_comparison}
\end{figure}

\begin{figure}[H]
    \centering
    \includegraphics[width=0.94\linewidth,height=0.82\textheight,keepaspectratio]{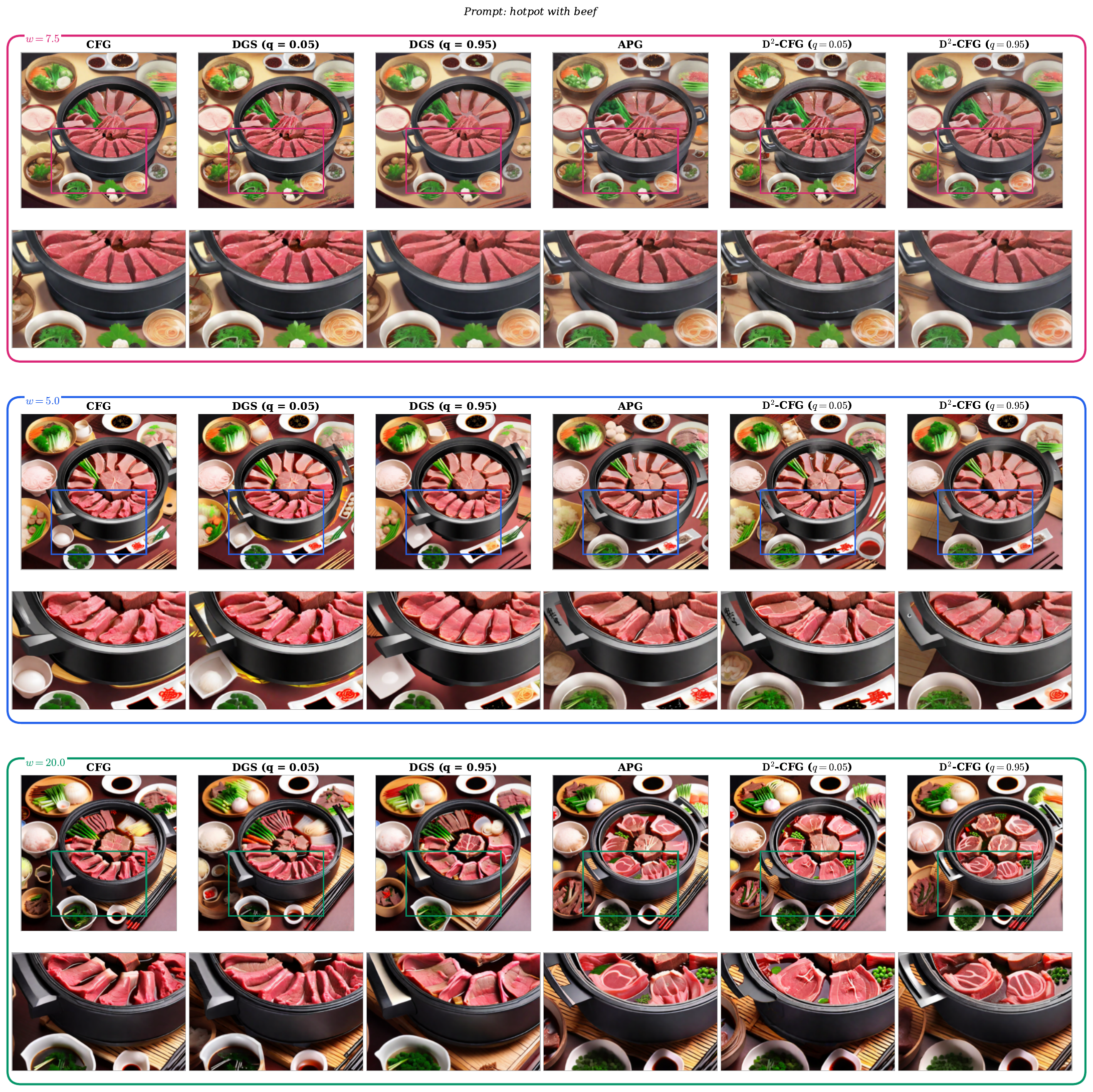}
    \caption{\textbf{Qualitative comparison on SDXL with Pick-a-Pic prompts~\citep{kirstain2023pick}.} For $w \ge 15$, DGS entangles prompt alignment with the density dial, whereas $\text{D}^2$-CFG modulates structural detail across $q$ without contrast clipping.}
    \label{fig:app_comparison_pick}
\end{figure}

\section{Extended Quantitative Evaluations and 2D Benchmarks}
\label{app:quant_results}

In this section, we report the full text-to-image results across guidance scales and give the details of the exact-likelihood 2D benchmark.

\subsection{SDXL Quantitative Evaluation}
\label{app:quant_results_SDXL}

\begin{figure}[H]
    \centering
    \includegraphics[width=1.0\linewidth,height=0.34\textheight,keepaspectratio]{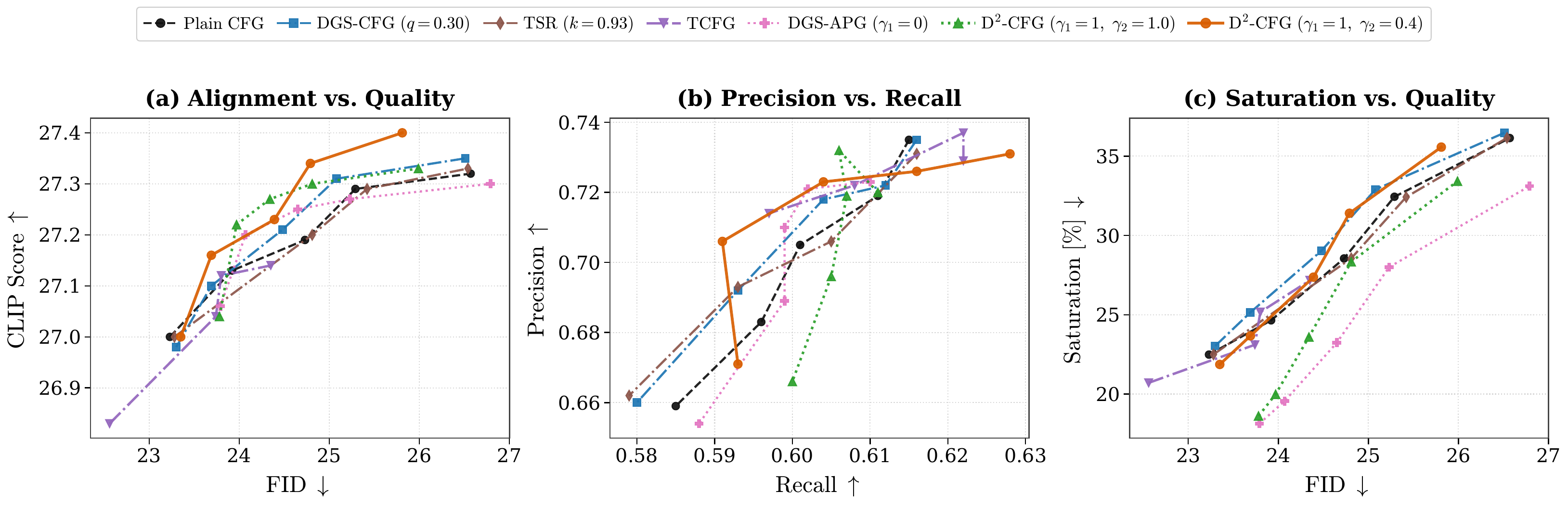}
    \caption{{\textbf{Pareto frontiers across guidance scales $w \in [7.5, 25]$ on MS-COCO 5k (SDXL, $q = 0.30$).} Each marker is one $w$, increasing from left to right in (a) and (c). TCFG~\citep{kwon2025tcfg} lowers the effective guidance scale, so we compare it along the frontier rather than at matched $w$: at matched CLIP its FID is on par with $\text{D}^2\text{-CFG}$, and it does not reach the high-alignment regime ($\text{CLIP} > 27.15$). TCFG is shown for $w \ge 10$. In the legend, Plain CFG, DGS-CFG, and DGS-APG denote Standard CFG, DGSCFG, and DGSAPG.}}
    \label{fig:t2i_pareto_metrics}
\end{figure}

Tables~\ref{tab:t2i_sdxl_5k_larger} (MS-COCO) and~\ref{tab:t2i_sdxl_pickapic_q030} (Pick-a-Pic) extend Table~\ref{tab:t2i_sdxl_5k_compact_g1} to more guidance scales, and Fig.~\ref{fig:t2i_pareto_metrics} shows the corresponding Pareto frontiers. Throughout these tables, DGSAPG denotes the default setting ($\gamma_2 = 1.0$) and TSR uses $k = 0.93, \sigma = 3.0$, as in the original papers; we also include the relaxed variant DGSAPG ($\gamma_2 = 0.4$) for a matched comparison. TSR multiplies the guided noise prediction by $r_t = (s_t\sigma^2 + 1)/(s_t\sigma^2/k + 1)$, with $s_t = \alpha_t^2/\sigma_t^2$, so it reduces to standard CFG for $k = 1$, for any $\sigma$. With $k = 0.93$, $r_t$ lies between $0.93$ and $1$, which is why its rows closely track standard CFG. IQA denotes CLIP-IQA~\citep{wang2023exploring} ($\times 100$) and Cont.\ the RMS contrast; the remaining metrics are defined in Section~\ref{sec:sd}.

\begin{table}[H]
\centering
\caption{{\textbf{Quantitative evaluation on MS-COCO 5k with fixed $q=0.30$ (SDXL).} We compare Standard CFG against DGSCFG, TSR (not evaluated at $w = 10.0$), DGSAPG, DGSAPG ($\gamma_2 = 0.4$), and $\text{D}^2\text{-CFG}$ ($\gamma_2 = 1.0, 0.4$). The \textbf{best} and \underline{second-best} results per guidance scale are bolded and underlined, respectively. Guidance scales follow $w = \tilde{w} - 1$ (Section~\ref{sec:cfg}). IR: ImageReward.}}
\label{tab:t2i_sdxl_5k_larger}
\begin{tabular}{@{}llcccccccc@{}}
\toprule
$\bm{w}$ & \textbf{Method} & \textbf{FID} $\downarrow$ & \textbf{CLIP} $\uparrow$ & \textbf{Prec} $\uparrow$ & \textbf{Rec} $\uparrow$ & \textbf{Sat.} $\downarrow$ & \textbf{Cont.} & \textbf{IQA} $\uparrow$ & \textbf{IR} $\uparrow$ \\
\midrule
\multirow{7}{*}{$7.5$} 
 & Standard CFG & \textbf{23.23} & 27.00 & \textbf{0.735} & 0.615 & 22.49\% & 0.2002 & 91.97 & 0.7981 \\
 & DGSCFG & 23.30 & 26.98 & \textbf{0.735} & \underline{0.616} & 23.04\% & 0.2026 & \textbf{92.09} & \textbf{0.8120} \\
 & TSR & \underline{23.28} & 27.00 & \underline{0.731} & \underline{0.616} & 22.50\% & 0.2002 & \underline{91.98} & 0.7988 \\
 & DGSAPG & 23.79 & \textbf{27.06} & 0.723 & 0.610 & \textbf{18.14\%} & 0.1611 & 89.90 & 0.7539 \\
 & DGSAPG ($\gamma_2 = 0.4$) & 23.34 & 27.01 & \textbf{0.735} & \underline{0.616} & 21.48\% & 0.1903 & 91.65 & 0.8045 \\
 & $\text{D}^2\text{-CFG}$ ($\gamma_2 = 1.0$) & 23.78 & \underline{27.04} & 0.720 & 0.611 & \underline{18.62\%} & 0.1628 & 89.75 & 0.7672 \\
 & $\text{D}^2\text{-CFG}$ ($\gamma_2 = 0.4$) & 23.35 & 27.00 & \underline{0.731} & \textbf{0.628} & 21.87\% & 0.1918 & 91.57 & \underline{0.8110} \\
\midrule
\multirow{6}{*}{$10.0$} 
 & Standard CFG & 23.92 & 27.13 & 0.719 & 0.611 & 24.65\% & 0.2146 & \underline{92.83} & 0.8516 \\
 & DGSCFG & \textbf{23.69} & 27.10 & 0.722 & 0.612 & 25.15\% & 0.2167 & \textbf{92.84} & \underline{0.8591} \\
 & DGSAPG & 24.07 & \underline{27.20} & 0.721 & 0.602 & \textbf{19.56\%} & 0.1760 & 91.14 & 0.8420 \\
 & DGSAPG ($\gamma_2 = 0.4$) & \underline{23.85} & 27.15 & 0.724 & \textbf{0.618} & 23.31\% & 0.2048 & 92.51 & 0.8569 \\
 & $\text{D}^2\text{-CFG}$ ($\gamma_2 = 1.0$) & 23.97 & \textbf{27.22} & \textbf{0.732} & 0.606 & \underline{19.99\%} & 0.1777 & 90.92 & 0.8411 \\
 & $\text{D}^2\text{-CFG}$ ($\gamma_2 = 0.4$) & \textbf{23.69} & 27.16 & \underline{0.726} & \underline{0.616} & 23.67\% & 0.2060 & 92.33 & \textbf{0.8703} \\
\midrule
\multirow{7}{*}{$15.0$} 
 & Standard CFG & 24.73 & 27.19 & 0.705 & 0.601 & 28.55\% & 0.2382 & \textbf{93.83} & 0.8832 \\
 & DGSCFG & 24.48 & 27.21 & 0.718 & 0.604 & 29.04\% & 0.2399 & 93.80 & 0.8845 \\
 & TSR & 24.81 & 27.20 & 0.706 & \underline{0.605} & 28.56\% & 0.2382 & \underline{93.81} & 0.8828 \\
 & DGSAPG & 24.65 & \underline{27.25} & 0.710 & 0.599 & \textbf{23.24\%} & 0.2081 & 92.91 & 0.8794 \\
 & DGSAPG ($\gamma_2 = 0.4$) & 24.64 & 27.21 & 0.709 & 0.595 & 27.07\% & 0.2302 & 93.60 & 0.8794 \\
 & $\text{D}^2\text{-CFG}$ ($\gamma_2 = 1.0$) & \textbf{24.34} & \textbf{27.27} & \underline{0.719} & \textbf{0.607} & \underline{23.60\%} & 0.2094 & 92.65 & \textbf{0.8927} \\
 & $\text{D}^2\text{-CFG}$ ($\gamma_2 = 0.4$) & \underline{24.39} & 27.23 & \textbf{0.723} & 0.604 & 27.37\% & 0.2310 & 93.36 & \underline{0.8880} \\
\midrule
\multirow{7}{*}{$20.0$} 
 & Standard CFG & 25.29 & 27.29 & 0.683 & 0.596 & 32.44\% & 0.2583 & \textbf{94.38} & 0.8838 \\
 & DGSCFG & 25.08 & 27.31 & 0.692 & 0.593 & 32.90\% & 0.2596 & 94.30 & 0.8847 \\
 & TSR & 25.42 & 27.29 & 0.693 & 0.593 & 32.42\% & 0.2583 & \underline{94.36} & 0.8826 \\
 & DGSAPG & 25.23 & 27.27 & 0.689 & \underline{0.599} & \textbf{28.00\%} & 0.2384 & 93.84 & 0.8814 \\
 & DGSAPG ($\gamma_2 = 0.4$) & 25.32 & 27.31 & 0.678 & 0.594 & 31.12\% & 0.2525 & 94.27 & 0.8850 \\
 & $\text{D}^2\text{-CFG}$ ($\gamma_2 = 1.0$) & \underline{24.81} & \underline{27.32} & \underline{0.696} & \textbf{0.605} & \underline{28.34\%} & 0.2393 & 93.68 & \underline{0.8934} \\
 & $\text{D}^2\text{-CFG}$ ($\gamma_2 = 0.4$) & \textbf{24.79} & \textbf{27.34} & \textbf{0.706} & 0.591 & 31.40\% & 0.2531 & 94.00 & \textbf{0.8994} \\
\midrule
\multirow{7}{*}{$25.0$} 
 & Standard CFG & 26.57 & 27.32 & 0.659 & 0.585 & 36.14\% & 0.2751 & \textbf{94.50} & 0.8494 \\
 & DGSCFG & 26.51 & \underline{27.35} & 0.660 & 0.580 & 36.47\% & 0.2762 & 94.46 & 0.8505 \\
 & TSR & 26.54 & 27.33 & 0.662 & 0.579 & 36.15\% & 0.2751 & 94.43 & 0.8492 \\
 & DGSAPG & 26.79 & 27.30 & 0.654 & 0.588 & \textbf{33.11\%} & 0.2630 & 94.11 & 0.8355 \\
 & DGSAPG ($\gamma_2 = 0.4$) & 26.38 & 27.32 & \underline{0.666} & 0.582 & 35.36\% & 0.2719 & \underline{94.47} & \underline{0.8566} \\
 & $\text{D}^2\text{-CFG}$ ($\gamma_2 = 1.0$) & \underline{25.99} & 27.33 & \underline{0.666} & \textbf{0.600} & \underline{33.42\%} & 0.2636 & 93.78 & 0.8420 \\
 & $\text{D}^2\text{-CFG}$ ($\gamma_2 = 0.4$) & \textbf{25.81} & \textbf{27.40} & \textbf{0.671} & \underline{0.593} & 35.57\% & 0.2720 & 94.20 & \textbf{0.8647} \\
\bottomrule
\end{tabular}%

\end{table}

\begin{table}[H]
\centering
\caption{{\textbf{Quantitative evaluation on Pick-a-Pic 5k with fixed $q=0.30$ (SDXL).} We compare Standard CFG against TSR, DGSCFG, DGSAPG, DGSAPG ($\gamma_2 = 0.4$), and $\text{D}^2\text{-CFG}$ ($\gamma_2 = 1.0, 0.6, 0.4$). PickScore and HPSv2 are reported on the $[0, 1]$ cosine scale. The \textbf{best} and \underline{second-best} results per guidance scale are bolded and underlined, respectively. Guidance scales follow $w = \tilde{w} - 1$ (Section~\ref{sec:cfg}). IR: ImageReward.}}
\label{tab:t2i_sdxl_pickapic_q030}
\begin{tabular}{llcccccc}
\toprule
$\bm{w}$ & \textbf{Method} & \textbf{CLIP $\uparrow$} & \textbf{PickScore $\uparrow$} & \textbf{HPSv2 $\uparrow$} & \textbf{IR $\uparrow$} & \textbf{Sat. $\downarrow$} & \textbf{Cont.} \\
\midrule
  \multirow{8}{*}{$7.5$} & Standard CFG                                  & 29.80 & 0.2210 & \underline{0.2804} & +0.8503 & 25.0\% & 0.1986 \\
                     & TSR                                           & 29.80 & 0.2210 & 0.2803 & +0.8499 & 25.0\% & 0.1986 \\
                     & DGSCFG                                       & 29.80 & \textbf{0.2212} & \textbf{0.2806} & \underline{+0.8576} & 25.4\% & 0.2010 \\
                     & DGSAPG                                       & 29.75 & 0.2198 & 0.2766 & +0.7906 & \textbf{19.2\%} & 0.1564 \\
                     & DGSAPG ($\gamma_2 = 0.4$)                    & 29.80 & 0.2210 & 0.2800 & +0.8500 & 23.6\% & 0.1883 \\
                     & $\text{D}^2\text{-CFG}$ ($\gamma_2 = 1.0$)    & 29.77 & 0.2200 & 0.2768 & +0.7972 & \underline{19.8\%} & 0.1585 \\
                     & $\text{D}^2\text{-CFG}$ ($\gamma_2 = 0.6$)    & \textbf{29.83} & 0.2210 & 0.2793 & +0.8552 & 22.9\% & 0.1822 \\
                     & $\text{D}^2\text{-CFG}$ ($\gamma_2 = 0.4$)    & \textbf{29.83} & \textbf{0.2212} & 0.2799 & \textbf{+0.8633} & 24.0\% & 0.1901 \\
\midrule
  \multirow{8}{*}{$10.0$} & Standard CFG                                  & 30.01 & \underline{0.2215} & \underline{0.2824} & +0.9157 & 27.6\% & 0.2122 \\
                     & TSR                                           & 30.00 & 0.2214 & \underline{0.2824} & +0.9159 & 27.6\% & 0.2122 \\
                     & DGSCFG                                       & 30.02 & \underline{0.2215} & \textbf{0.2825} & +0.9217 & 28.0\% & 0.2142 \\
                     & DGSAPG                                       & 30.02 & 0.2207 & 0.2794 & +0.8782 & \textbf{20.8\%} & 0.1707 \\
                     & DGSAPG ($\gamma_2 = 0.4$)                    & 30.02 & \underline{0.2215} & 0.2820 & +0.9172 & 25.8\% & 0.2020 \\
                     & $\text{D}^2\text{-CFG}$ ($\gamma_2 = 1.0$)    & \textbf{30.06} & 0.2208 & 0.2795 & +0.8895 & \underline{21.3\%} & 0.1728 \\
                     & $\text{D}^2\text{-CFG}$ ($\gamma_2 = 0.6$)    & \textbf{30.06} & \underline{0.2215} & 0.2815 & \underline{+0.9250} & 25.0\% & 0.1961 \\
                     & $\text{D}^2\text{-CFG}$ ($\gamma_2 = 0.4$)    & 30.03 & \textbf{0.2216} & 0.2820 & \textbf{+0.9294} & 26.3\% & 0.2037 \\
\midrule
  \multirow{8}{*}{$15.0$} & Standard CFG                                  & 30.13 & 0.2212 & \underline{0.2838} & +0.9576 & 32.2\% & 0.2339 \\
                     & TSR                                           & 30.13 & 0.2212 & \underline{0.2838} & +0.9559 & 32.2\% & 0.2339 \\
                     & DGSCFG                                       & 30.15 & 0.2213 & \textbf{0.2839} & +0.9635 & 32.5\% & 0.2354 \\
                     & DGSAPG                                       & 30.21 & 0.2210 & 0.2824 & +0.9571 & \textbf{24.7\%} & 0.2001 \\
                     & DGSAPG ($\gamma_2 = 0.4$)                    & 30.18 & 0.2214 & 0.2837 & +0.9673 & 30.1\% & 0.2254 \\
                     & $\text{D}^2\text{-CFG}$ ($\gamma_2 = 1.0$)    & \textbf{30.27} & 0.2212 & 0.2824 & +0.9699 & \underline{25.1\%} & 0.2021 \\
                     & $\text{D}^2\text{-CFG}$ ($\gamma_2 = 0.6$)    & 30.21 & \textbf{0.2215} & 0.2835 & \textbf{+0.9890} & 29.1\% & 0.2205 \\
                     & $\text{D}^2\text{-CFG}$ ($\gamma_2 = 0.4$)    & \underline{30.23} & \textbf{0.2215} & 0.2836 & \underline{+0.9814} & 30.5\% & 0.2266 \\
\midrule
  \multirow{8}{*}{$20.0$} & Standard CFG                                  & 30.14 & 0.2204 & \underline{0.2838} & +0.9645 & 36.3\% & 0.2512 \\
                     & TSR                                           & 30.13 & 0.2204 & \underline{0.2838} & +0.9635 & 36.3\% & 0.2512 \\
                     & DGSCFG                                       & 30.14 & 0.2204 & \underline{0.2838} & +0.9681 & 36.6\% & 0.2525 \\
                     & DGSAPG                                       & 30.20 & \textbf{0.2207} & 0.2835 & +0.9755 & \textbf{29.5\%} & 0.2276 \\
                     & DGSAPG ($\gamma_2 = 0.4$)                    & 30.16 & 0.2206 & \textbf{0.2839} & +0.9740 & 34.2\% & 0.2447 \\
                     & $\text{D}^2\text{-CFG}$ ($\gamma_2 = 1.0$)    & 30.24 & \textbf{0.2207} & 0.2832 & +0.9845 & \underline{29.9\%} & 0.2291 \\
                     & $\text{D}^2\text{-CFG}$ ($\gamma_2 = 0.6$)    & \textbf{30.26} & \textbf{0.2207} & 0.2837 & \textbf{+0.9910} & 33.3\% & 0.2415 \\
                     & $\text{D}^2\text{-CFG}$ ($\gamma_2 = 0.4$)    & \underline{30.25} & \textbf{0.2207} & \underline{0.2838} & \underline{+0.9848} & 34.6\% & 0.2458 \\
\midrule
  \multirow{8}{*}{$25.0$} & Standard CFG                                  & 30.11 & 0.2194 & \textbf{0.2831} & +0.9474 & 39.7\% & 0.2656 \\
                     & TSR                                           & 30.11 & 0.2194 & \textbf{0.2831} & +0.9480 & 39.7\% & 0.2656 \\
                     & DGSCFG                                       & 30.11 & 0.2194 & \textbf{0.2831} & +0.9514 & 40.0\% & 0.2666 \\
                     & DGSAPG                                       & 30.04 & 0.2193 & 0.2826 & +0.9382 & \textbf{34.8\%} & 0.2499 \\
                     & DGSAPG ($\gamma_2 = 0.4$)                    & 30.11 & 0.2195 & \textbf{0.2831} & +0.9555 & 38.2\% & 0.2612 \\
                     & $\text{D}^2\text{-CFG}$ ($\gamma_2 = 1.0$)    & 30.07 & 0.2193 & 0.2824 & +0.9422 & \underline{35.2\%} & 0.2512 \\
                     & $\text{D}^2\text{-CFG}$ ($\gamma_2 = 0.6$)    & \underline{30.17} & \textbf{0.2196} & \textbf{0.2831} & \textbf{+0.9658} & 37.5\% & 0.2591 \\
                     & $\text{D}^2\text{-CFG}$ ($\gamma_2 = 0.4$)    & \textbf{30.19} & \textbf{0.2196} & 0.2830 & \underline{+0.9642} & 38.5\% & 0.2620 \\
\bottomrule
\end{tabular}%

\end{table}

\paragraph{Comparison between Single (DGSAPG) and Double Projection ($\text{D}^2\text{-CFG}$).}
To assess whether the joint projection provides an advantage over stacking prior corrections sequentially, we compare $\text{D}^2\text{-CFG}$ directly with DGSAPG, which projects out only the component along the clean estimate $\hat{\bm{x}}_0^c$ and rescales the residual by $\eta_t(q)$, leaving the score direction $\bm{\epsilon}_c$ unconstrained. 
As shown in Table~\ref{tab:d2_minus_dgsapg}, both methods reach nearly identical saturation at every guidance scale ($\Delta\text{Sat} \le 0.5\,\text{pp}$) and closely matched text alignment (within $0.08$ CLIP points), which is consistent with the amplitude projection, shared by both, being what reduces saturation.
However, $\text{D}^2\text{-CFG}$ has a lower FID than DGSAPG at every $w \ge 10$, with the advantage widening monotonically from parity at $w=7.5$ ($|\Delta\text{FID}| \le 0.01$) to $0.57$--$0.80$ at $w=25.0$ (Table~\ref{tab:d2_minus_dgsapg}). Over three seeds at $w = 20$, this FID gain is about twice the standard deviation of the difference, whereas the recall differences ($\le 0.012$) are comparable to the seed spread (Table~\ref{tab:seed_variation}). 
We attribute this gap to the score component that DGSAPG leaves in the update,~\eqref{eq:apg_leak} in Section~\ref{sec:denoiser}: by~\eqref{eq:R-derivation}, it is an uncalibrated density forcing proportional to $w$ and, since it depends on the prompt and the step, no constant recalibration of $q$ can remove it.

\begin{table}[H]
\centering
\caption{{\textbf{$\text{D}^2\text{-CFG}$ relative to DGSAPG at matched $\gamma_2$} on MS-COCO 5k ($q=0.30$, SDXL Base 1.0). Negative $\Delta\text{FID}$ and positive $\Delta\text{Recall}$ favor $\text{D}^2\text{-CFG}$. Guidance scales follow $w = \tilde{w} - 1$ (Section~\ref{sec:cfg}).}}
\label{tab:d2_minus_dgsapg}
\begin{tabular}{llrrrrr}
\toprule
 & & \multicolumn{5}{c}{Guidance Scale $w$} \\
\cmidrule(lr){3-7}
Quantity & $\gamma_2$ & 7.5 & 10.0 & 15.0 & 20.0 & 25.0 \\
\midrule
\multirow{2}{*}{$\Delta\text{FID} \downarrow$} 
 & 1.0 & $-0.01$ & $-0.10$ & $-0.31$ & $-0.42$ & $\mathbf{-0.80}$ \\
 & 0.4 & $+0.01$ & $-0.16$ & $-0.25$ & $-0.53$ & $\mathbf{-0.57}$ \\
\multirow{2}{*}{$\Delta\text{Recall} \uparrow$} 
 & 1.0 & $+0.001$ & $+0.004$ & $+0.008$ & $+0.006$ & $\mathbf{+0.012}$ \\
 & 0.4 & $+0.012$ & $-0.002$ & $+0.009$ & $-0.003$ & $\mathbf{+0.011}$ \\
\multirow{2}{*}{$\Delta\text{CLIP} \uparrow$} 
 & 1.0 & $-0.02$ & $+0.02$ & $+0.02$ & $\mathbf{+0.05}$ & $+0.03$ \\
 & 0.4 & $-0.01$ & $+0.01$ & $+0.02$ & $+0.03$ & $\mathbf{+0.08}$ \\
\multirow{2}{*}{$\Delta\text{Sat.} \downarrow$ (pp)} 
 & 1.0 & $+0.5$ & $+0.4$ & $+0.4$ & $+0.3$ & $+0.3$ \\
 & 0.4 & $+0.4$ & $+0.4$ & $+0.3$ & $+0.3$ & $+0.2$ \\
\bottomrule
\end{tabular}
\end{table}

\paragraph{Seed variation.}
Table~\ref{tab:seed_variation} repeats the $w = 20$ comparison of Table~\ref{tab:t2i_sdxl_5k_compact_g1} over three sampling seeds (all other tables report seed 0). At matched $\gamma_2$, $\text{D}^2\text{-CFG}$ improves FID over DGSAPG by $0.40$ and $0.53$, i.e., about twice the standard deviation of the difference, $\sqrt{s_1^2 + s_2^2}$ for the per-method standard deviations $s_1$ and $s_2$ of the table ($2.4$ and $2.3$ times). The differences in CLIP, precision, and recall are at most $1.3$ times this value. Saturation is slightly higher with $\text{D}^2\text{-CFG}$: by $0.34$ points at $\gamma_2 = 1.0$ ($28.17$ against $27.83$, i.e., $1.2$ standard deviations of the difference) and by $0.27$ points at $\gamma_2 = 0.4$ ($31.35$ against $31.08$, i.e., $2.2$).

\begin{table}[H]
\centering
\caption{{\textbf{Seed variation at $w = 20$ on MS-COCO 5k (SDXL, $q = 0.30$).} Mean $\pm$ standard deviation over three sampling seeds. \textbf{Best} and \underline{second-best} per column. Guidance scales follow $w = \tilde{w} - 1$ (Section~\ref{sec:cfg}).}}
\label{tab:seed_variation}
\begin{tabular}{@{}lccccc@{}}
\toprule
\textbf{Method} & \textbf{FID} $\downarrow$ & \textbf{CLIP} $\uparrow$ & \textbf{Prec} $\uparrow$ & \textbf{Rec} $\uparrow$ & \textbf{Sat.\ \%} $\downarrow$ \\
\midrule
Standard CFG & $25.52 \pm 0.28$ & $27.30 \pm 0.00$ & $0.693 \pm 0.010$ & $0.583 \pm 0.011$ & $32.46 \pm 0.11$ \\
DGSAPG ($\gamma_2 = 1.0$) & $25.10 \pm 0.13$ & $27.29 \pm 0.03$ & $0.695 \pm 0.007$ & $\underline{0.595 \pm 0.006}$ & $\mathbf{27.83 \pm 0.20}$ \\
DGSAPG ($\gamma_2 = 0.4$) & $25.36 \pm 0.18$ & $27.31 \pm 0.01$ & $0.691 \pm 0.011$ & $0.591 \pm 0.004$ & $31.08 \pm 0.09$ \\
$\text{D}^2\text{-CFG}$ ($\gamma_2 = 1.0$) & $\mathbf{24.70 \pm 0.10}$ & $\underline{27.33 \pm 0.04}$ & $\underline{0.701 \pm 0.008}$ & $\mathbf{0.604 \pm 0.006}$ & $\underline{28.17 \pm 0.20}$ \\
$\text{D}^2\text{-CFG}$ ($\gamma_2 = 0.4$) & $\underline{24.83 \pm 0.15}$ & $\mathbf{27.34 \pm 0.02}$ & $\mathbf{0.704 \pm 0.005}$ & $0.594 \pm 0.005$ & $31.35 \pm 0.08$ \\
\bottomrule
\end{tabular}%

\end{table}

\subsection{SD3.5 Quantitative Evaluation}

Table~\ref{tab:t2i_sd35_5k} reports the results on MS-COCO, and Table~\ref{tab:t2i_sd35_pickapic_5k} those on Pick-a-Pic.

\paragraph{MS-COCO analysis.} 
As shown in Table~\ref{tab:t2i_sd35_5k}, at moderate guidance ($w \in [4.5, 10.0]$), the FID of the baselines rises at $w = 7.5$ and recovers at $w = 10.0$, where their recall is highest ($0.561$ for standard CFG and $0.568$ for DGSCFG). In this intermediate regime, $\text{D}^2\text{-CFG}$ trails DGSCFG in FID ($29.60$--$30.12$ vs.\ $28.42$ at $w = 10$). A plausible cause is its lower dynamic range under the default $q = 0.30$ and $\gamma_2 > 0$ (RMS contrast of $0.21$--$0.27$ vs.\ $0.28$ for the baselines at $w = 10$), which may move its image statistics away from those of natural COCO images; however, we did not test this explanation.
At $w = 15$, the baselines without retraction fail: standard CFG, DGSCFG, and DGSAPG reach FID $\ge 35.75$, saturation $> 56\%$, and precision $< 0.59$. In contrast, with the spherical retraction, which bounds the norm growth of~\eqref{eq:norm_growth}, and the projection, $\text{D}^2\text{-CFG}$ keeps precision at $0.751$--$0.783$ for $\gamma_2 \in \{0.4, 0.6\}$ and attains the best FID ($27.51$ for $\gamma_2 = 0.4$), the best CLIP-IQA ($93.02$ for $\gamma_2 = 0.6$), and the best CLIP ($28.02$ for $\gamma_2 = 1.0$). Since these baselines run without the retraction, the gap combines both ingredients; Table~\ref{tab:sd35_retraction_ladder} separates them on Pick-a-Pic.

\begin{table}[H]
\centering
\caption{{\textbf{Quantitative evaluation on MS-COCO 5k with fixed $q=0.30$ on SD3.5 Medium.} We compare Standard CFG against DGSCFG, DGSAPG, DGSAPG ($\gamma_2 = 0.4$), and $\text{D}^2\text{-CFG}$ ($\gamma_2 = 1.0, 0.6, 0.4$). The \textbf{best} and \underline{second-best} results per guidance scale are bolded and underlined, respectively. Guidance scales follow $w = \tilde{w} - 1$ (Section~\ref{sec:cfg}).}}
\label{tab:t2i_sd35_5k}
\begin{tabular}{llccccccc}
\toprule
$\bm{w}$ & \textbf{Method} & \textbf{FID} $\downarrow$ & \textbf{CLIP} $\uparrow$ & \textbf{Prec} $\uparrow$ & \textbf{Rec} $\uparrow$ & \textbf{Sat.} $\downarrow$ & \textbf{Cont.} & \textbf{IQA} $\uparrow$ \\
\midrule
\multirow{7}{*}{$4.5$} 
 & Standard CFG & 29.62 & \textbf{26.75} & 0.788 & 0.545 & 39.46\% & 0.2244 & 90.05 \\
 & DGSCFG & 28.69 & 26.59 & 0.800 & 0.565 & 39.60\% & 0.2256 & 89.89 \\
 & DGSAPG & 29.07 & 26.59 & 0.803 & 0.566 & 39.48\% & 0.2250 & 89.99 \\
 & DGSAPG ($\gamma_2 = 0.4$) & 28.85 & 26.59 & 0.803 & 0.565 & 39.70\% & 0.2253 & 89.91 \\
 & $\text{D}^2\text{-CFG}$ ($\gamma_2 = 1.0$) & \textbf{28.37} & \underline{26.65} & \underline{0.808} & \textbf{0.574} & \textbf{34.39\%} & 0.2114 & \textbf{90.25} \\
 & $\text{D}^2\text{-CFG}$ ($\gamma_2 = 0.6$) & 28.58 & 26.59 & \textbf{0.809} & \underline{0.571} & \underline{36.92\%} & 0.2177 & \underline{90.17} \\
 & $\text{D}^2\text{-CFG}$ ($\gamma_2 = 0.4$) & \underline{28.49} & 26.58 & 0.804 & \underline{0.571} & 38.04\% & 0.2206 & 89.97 \\
\midrule
\multirow{7}{*}{$7.5$} 
 & Standard CFG & 30.13 & 26.82 & 0.779 & 0.549 & 43.76\% & 0.2620 & 91.53 \\
 & DGSCFG & \textbf{29.48} & 26.75 & 0.787 & 0.555 & 43.89\% & 0.2628 & 91.33 \\
 & DGSAPG & 30.18 & 26.78 & 0.782 & \underline{0.559} & 45.61\% & 0.2638 & 91.40 \\
 & DGSAPG ($\gamma_2 = 0.4$) & \underline{29.79} & 26.79 & 0.790 & 0.553 & 44.64\% & 0.2632 & 91.44 \\
 & $\text{D}^2\text{-CFG}$ ($\gamma_2 = 1.0$) & 30.06 & \textbf{27.03} & \textbf{0.804} & 0.551 & \textbf{31.50\%} & 0.2195 & \underline{92.00} \\
 & $\text{D}^2\text{-CFG}$ ($\gamma_2 = 0.6$) & 30.16 & \underline{26.83} & \underline{0.802} & \textbf{0.561} & \underline{37.35\%} & 0.2424 & \textbf{92.06} \\
 & $\text{D}^2\text{-CFG}$ ($\gamma_2 = 0.4$) & 30.24 & 26.77 & \textbf{0.804} & 0.552 & 39.60\% & 0.2513 & 91.84 \\
\midrule
\multirow{7}{*}{$10.0$} 
 & Standard CFG & 29.01 & \underline{26.93} & 0.731 & \underline{0.561} & 49.02\% & 0.2767 & 90.55 \\
 & DGSCFG & \textbf{28.42} & 26.89 & 0.738 & \textbf{0.568} & 49.03\% & 0.2773 & 90.38 \\
 & DGSAPG & 28.86 & 26.89 & 0.744 & 0.559 & 52.57\% & 0.2793 & 90.35 \\
 & DGSAPG ($\gamma_2 = 0.4$) & \underline{28.58} & 26.91 & 0.744 & 0.555 & 50.36\% & 0.2789 & 90.51 \\
 & $\text{D}^2\text{-CFG}$ ($\gamma_2 = 1.0$) & 29.95 & \textbf{27.48} & 0.798 & 0.535 & \textbf{28.64\%} & 0.2070 & 92.14 \\
 & $\text{D}^2\text{-CFG}$ ($\gamma_2 = 0.6$) & 30.12 & 26.91 & \textbf{0.804} & 0.538 & \underline{37.63\%} & 0.2540 & \textbf{92.66} \\
 & $\text{D}^2\text{-CFG}$ ($\gamma_2 = 0.4$) & 29.60 & 26.88 & \underline{0.802} & 0.550 & 42.00\% & 0.2675 & \underline{92.24} \\
\midrule
\multirow{7}{*}{$15.0$} 
 & Standard CFG & 37.51 & 26.69 & 0.571 & \underline{0.574} & 56.44\% & 0.2819 & 83.53 \\
 & DGSCFG & 35.75 & 26.76 & 0.587 & \textbf{0.585} & 56.59\% & 0.2830 & 82.95 \\
 & DGSAPG & 37.73 & 26.72 & 0.578 & 0.553 & 60.21\% & 0.2813 & 83.62 \\
 & DGSAPG ($\gamma_2 = 0.4$) & 36.46 & 26.80 & 0.585 & 0.554 & 58.09\% & 0.2838 & 84.04 \\
 & $\text{D}^2\text{-CFG}$ ($\gamma_2 = 1.0$) & 33.32 & \textbf{28.02} & 0.717 & 0.503 & \textbf{24.78\%} & 0.1556 & 81.59 \\
 & $\text{D}^2\text{-CFG}$ ($\gamma_2 = 0.6$) & \underline{28.26} & \underline{27.11} & \textbf{0.783} & 0.549 & \underline{40.78\%} & 0.2694 & \textbf{93.02} \\
 & $\text{D}^2\text{-CFG}$ ($\gamma_2 = 0.4$) & \textbf{27.51} & 27.05 & \underline{0.751} & 0.556 & 50.96\% & 0.2849 & \underline{90.89} \\
\bottomrule
\end{tabular}%

\end{table}

\paragraph{Seed variation.}
Table~\ref{tab:seed_variation_sd35} repeats the $w = 15$ comparison of Table~\ref{tab:t2i_sd35_5k} over three sampling seeds. Since the baselines run without the retraction, these gaps combine the retraction and the projection (Table~\ref{tab:sd35_retraction_ladder} separates the two). At $\gamma_2 = 1.0$, $\text{D}^2\text{-CFG}$ has a $4.0$ lower FID than DGSAPG and reduces saturation from $60\%$ to $25\%$; at $\gamma_2 = 0.6$, it attains the best FID and precision in the table. The seed spread is below $0.4$ FID for every method, an order of magnitude smaller than these gaps.

\begin{table}[H]
\centering
\caption{{\textbf{Seed variation at $w = 15$ on MS-COCO 5k (SD3.5 Medium, $q = 0.30$).} Mean $\pm$ standard deviation over three sampling seeds. Baselines run without the retraction. \textbf{Best} and \underline{second-best} per column. Guidance scales follow $w = \tilde{w} - 1$ (Section~\ref{sec:cfg}).}}
\label{tab:seed_variation_sd35}
\begin{tabular}{@{}lccccc@{}}
\toprule
\textbf{Method} & \textbf{FID} $\downarrow$ & \textbf{CLIP} $\uparrow$ & \textbf{Prec} $\uparrow$ & \textbf{Rec} $\uparrow$ & \textbf{Sat.\ \%} $\downarrow$ \\
\midrule
Standard CFG & $37.28 \pm 0.27$ & $26.73 \pm 0.03$ & $0.573 \pm 0.010$ & $\mathbf{0.567 \pm 0.007}$ & $56.26 \pm 0.17$ \\
DGSAPG ($\gamma_2 = 1.0$) & $37.38 \pm 0.35$ & $26.73 \pm 0.01$ & $0.575 \pm 0.004$ & $0.552 \pm 0.007$ & $59.98 \pm 0.20$ \\
DGSAPG ($\gamma_2 = 0.4$) & $36.02 \pm 0.39$ & $26.82 \pm 0.02$ & $0.584 \pm 0.011$ & $\underline{0.556 \pm 0.009}$ & $57.87 \pm 0.21$ \\
$\text{D}^2\text{-CFG}$ ($\gamma_2 = 1.0$) & $\underline{33.35 \pm 0.09}$ & $\mathbf{28.03 \pm 0.04}$ & $\underline{0.718 \pm 0.011}$ & $0.492 \pm 0.014$ & $\mathbf{24.76 \pm 0.04}$ \\
$\text{D}^2\text{-CFG}$ ($\gamma_2 = 0.6$) & $\mathbf{28.40 \pm 0.12}$ & $\underline{27.11 \pm 0.02}$ & $\mathbf{0.785 \pm 0.005}$ & $0.544 \pm 0.008$ & $\underline{40.78 \pm 0.09}$ \\
\bottomrule
\end{tabular}%

\end{table}

\paragraph{Pick-a-Pic analysis.}
As $w$ increases on SD~3.5 Medium, standard CFG saturates and its preference scores drop. DGSCFG rescales the score but leaves the guidance update, and hence its norm growth, unchanged. In contrast, with the spherical retraction and the projection, $\text{D}^2\text{-CFG}$ keeps CLIP and preference scores high at large $w$; as Table~\ref{tab:sd35_retraction_ladder} shows, most of this gain comes from the retraction. In particular, $\gamma_2 = 1.0$ gives the lowest saturation ($28.0\%$ at $w = 15$, against $\ge 49.9\%$ for the baselines without retraction), while $\gamma_2 = 0.6$ keeps more contrast and has the best CLIP, PickScore, HPSv2, and ImageReward at every $w \ge 7.5$, placing it on the empirical Pareto frontier among the methods tested.

\begin{table}[H]
\centering
\caption{{\textbf{Quantitative evaluation on Pick-a-Pic 5k with fixed $q=0.30$ on SD3.5 Medium.} We compare Standard CFG against DGSCFG, TSR, CFG-Zero*, DGSAPG ($\gamma_2 = 1.0, 0.6, 0.4$), and $\text{D}^2\text{-CFG}$ ($\gamma_2 = 1.0, 0.6, 0.4$). The \textbf{best} and \underline{second-best} results per guidance scale are bolded and underlined, respectively. Guidance scales follow $w = \tilde{w} - 1$ (Section~\ref{sec:cfg}). IR: ImageReward.}}
\label{tab:t2i_sd35_pickapic_5k}
\begin{tabular}{llcccccc}
\toprule
$\bm{w}$ & \textbf{Method} & \textbf{CLIP $\uparrow$} & \textbf{PickScore $\uparrow$} & \textbf{HPSv2 $\uparrow$} & \textbf{IR $\uparrow$} & \textbf{Sat. $\downarrow$} & \textbf{Cont.} \\
\midrule
  \multirow{10}{*}{$4.5$} & Standard CFG                                       & \underline{28.44} & 0.2217 & 0.2825 & +0.9986 & 45.0\% & 0.2170 \\
                     & DGSCFG                   & 28.37 & 0.2220 & 0.2823 & +1.0140 & 45.3\% & 0.2183 \\
                     & TSR                         & \underline{28.44} & 0.2217 & 0.2825 & +0.9985 & 45.0\% & 0.2170 \\
                     & CFG-Zero*                       & \textbf{28.45} & 0.2221 & 0.2827 & +1.0152 & 40.0\% & 0.2135 \\
                     & DGSAPG                         & 28.39 & \textbf{0.2226} & \underline{0.2829} & \underline{+1.0413} & \underline{39.3\%} & 0.2110 \\
                     & DGSAPG ($\gamma_2 = 0.6$)                         & 28.39 & 0.2222 & 0.2826 & +1.0264 & 44.5\% & 0.2178 \\
                     & DGSAPG ($\gamma_2 = 0.4$)                         & 28.39 & 0.2222 & 0.2825 & +1.0236 & 45.1\% & 0.2182 \\
                     & $\text{D}^2\text{-CFG}$ ($\gamma_2 = 1.0$) & 28.38 & \textbf{0.2226} & 0.2828 & \textbf{+1.0414} & \textbf{39.0\%} & 0.2108 \\
                     & $\text{D}^2\text{-CFG}$ ($\gamma_2 = 0.6$) & 28.40 & \textbf{0.2226} & \textbf{0.2830} & +1.0397 & 41.7\% & 0.2144 \\
                     & $\text{D}^2\text{-CFG}$ ($\gamma_2 = 0.4$) & 28.38 & \underline{0.2225} & 0.2828 & +1.0350 & 43.0\% & 0.2159 \\
\midrule
  \multirow{10}{*}{$7.5$} & Standard CFG                                       & 28.46 & 0.2205 & 0.2831 & +1.0493 & 49.8\% & 0.2515 \\
                     & DGSCFG                  & 28.43 & 0.2208 & 0.2829 & +1.0581 & 50.0\% & 0.2523 \\
                     & TSR                         & 28.47 & 0.2205 & 0.2831 & +1.0499 & 49.7\% & 0.2515 \\
                     & CFG-Zero*                      & 28.56 & 0.2220 & \underline{0.2853} & +1.1093 & 47.7\% & 0.2450 \\
                     & DGSAPG                         & 28.47 & 0.2213 & 0.2838 & +1.0878 & 50.8\% & 0.2529 \\
                     & DGSAPG ($\gamma_2 = 0.6$)                         & 28.52 & 0.2212 & 0.2836 & +1.0790 & 48.1\% & 0.2484 \\
                     & DGSAPG ($\gamma_2 = 0.4$)                         & 28.45 & 0.2211 & 0.2835 & +1.0766 & 50.4\% & 0.2524 \\
                     & $\text{D}^2\text{-CFG}$ ($\gamma_2 = 1.0$) & 28.59 & 0.2222 & 0.2847 & +1.1333 & \textbf{36.4\%} & 0.2226 \\
                     & $\text{D}^2\text{-CFG}$ ($\gamma_2 = 0.6$) & \textbf{28.64} & \textbf{0.2229} & \textbf{0.2855} & \textbf{+1.1508} & \underline{42.9\%} & 0.2403 \\
                     & $\text{D}^2\text{-CFG}$ ($\gamma_2 = 0.4$) & \underline{28.62} & \underline{0.2226} & 0.2851 & \underline{+1.1341} & 45.8\% & 0.2459 \\
\midrule
  \multirow{10}{*}{$10.0$} & Standard CFG                                       & 28.12 & 0.2174 & 0.2798 & +0.9556 & 53.4\% & 0.2680 \\
                     & DGSCFG                  & 28.14 & 0.2177 & 0.2798 & +0.9643 & 53.5\% & 0.2687 \\
                     & TSR                         & 28.20 & 0.2179 & 0.2805 & +0.9809 & 52.8\% & 0.2683 \\
                     & CFG-Zero*                     & 28.53 & 0.2205 & 0.2843 & +1.1009 & 54.0\% & 0.2620 \\
                     & DGSAPG                         & 28.30 & 0.2184 & 0.2809 & +1.0263 & 51.2\% & 0.2584 \\
                     & DGSAPG ($\gamma_2 = 0.6$)                         & 28.38 & 0.2183 & 0.2808 & +1.0175 & 51.8\% & 0.2653 \\
                     & DGSAPG ($\gamma_2 = 0.4$)                         & 28.39 & 0.2194 & 0.2821 & +1.0561 & 51.3\% & 0.2665 \\
                     & $\text{D}^2\text{-CFG}$ ($\gamma_2 = 1.0$) & 28.57 & 0.2202 & 0.2830 & +1.1311 & \textbf{33.5\%} & 0.2145 \\
                     & $\text{D}^2\text{-CFG}$ ($\gamma_2 = 0.6$) & \textbf{28.67} & \textbf{0.2223} & \textbf{0.2856} & \textbf{+1.1775} & \underline{43.5\%} & 0.2535 \\
                     & $\text{D}^2\text{-CFG}$ ($\gamma_2 = 0.4$) & \underline{28.61} & \underline{0.2215} & \underline{0.2847} & \underline{+1.1460} & 47.9\% & 0.2629 \\
\midrule
  \multirow{10}{*}{$15.0$} & Standard CFG                                       & 26.97 & 0.2094 & 0.2698 & +0.5067 & 56.4\% & 0.2793 \\
                     & DGSCFG                  & 26.97 & 0.2095 & 0.2697 & +0.5094 & 56.5\% & 0.2796 \\
                     & TSR                         & 27.85 & 0.2141 & 0.2762 & +0.8228 & 54.6\% & 0.2859 \\
                     & CFG-Zero*                      & 28.25 & 0.2145 & 0.2760 & +0.9610 & 55.8\% & 0.2750 \\
                     & DGSAPG                         & 27.55 & 0.2109 & 0.2725 & +0.7038 & 49.9\% & 0.2480 \\
                     & DGSAPG ($\gamma_2 = 0.6$)                         & 27.28 & 0.2107 & 0.2721 & +0.6583 & 59.7\% & 0.2857 \\
                     & DGSAPG ($\gamma_2 = 0.4$)                         & 27.26 & 0.2105 & 0.2716 & +0.6323 & 58.6\% & 0.2843 \\
                     & $\text{D}^2\text{-CFG}$ ($\gamma_2 = 1.0$) & 28.04 & 0.2139 & 0.2752 & +0.9306 & \textbf{28.0\%} & 0.1722 \\
                     & $\text{D}^2\text{-CFG}$ ($\gamma_2 = 0.6$) & \textbf{28.68} & \textbf{0.2203} & \textbf{0.2840} & \textbf{+1.1717} & \underline{44.4\%} & 0.2704 \\
                     & $\text{D}^2\text{-CFG}$ ($ \gamma_2 = 0.4$) & \underline{28.36} & \underline{0.2181} & \underline{0.2814} & \underline{+1.0762} & 53.0\% & 0.2845 \\
\bottomrule
\end{tabular}%

\end{table}

\subsection{Fractal 2D Experiment}
\label{app:fractal_2d_exp}

We use the 2D ground-truth distribution of~\citet{karras2024autoguidance}. Each class is a tree-like Gaussian mixture with $K = 1016$ anisotropic components, obtained by recursively subdividing a main branch six times ($127$ branches with $8$ components each). The two trees grow from a common origin in opposite directions (class $A$ toward $45^\circ$, class $B$ toward $225^\circ$), so their main branches are collinear and meet at the origin. The unconditional distribution is their union ($2032$ components), and we guide toward class $A$. We do not train any network; instead, we use the pretrained toy models released by~\citet{karras2024autoguidance}: their class-$A$ model (\texttt{clsA-layers04-dim64}, 4{,}096 iterations) as the conditional model, their model trained on $A \cup B$ with the same size and training length (\texttt{clsAB-layers04-dim64}, 4{,}096 iterations) as the unconditional model for CFG, and their weak class-$A$ model (\texttt{clsA-layers04-dim32}, 512 iterations) as the guiding model for autoguidance. Note that the CFG example of~\citet{karras2024autoguidance} uses a smaller, briefly trained $A \cup B$ model (\texttt{dim32}, 512 iterations); our unconditional model differs from the conditional one only in its training classes, which makes the CFG baseline stronger. Samples are generated with the second-order Heun sampler of~\citet{karras2022elucidating} (32 steps), and the ground-truth likelihood is evaluated analytically via the mixture density. For autoguidance, we use the weak model and setup of~\citet{karras2024autoguidance} at $w = 4$. Since $\mathcal{V}_2 = \operatorname{span}\{\epsc, \hat{\bm{x}}_0^c\} = \mathbb{R}^2$ in two dimensions, the joint projection is degenerate; the 2D benchmark therefore uses the score projection alone ($\gamma_2 = 0$), which removes the density forcing $R$ while keeping the component of $\deps$ orthogonal to $\epsc$.

\begin{figure}[H]
\centering
\includegraphics[width=\textwidth,height=3.8cm,keepaspectratio]{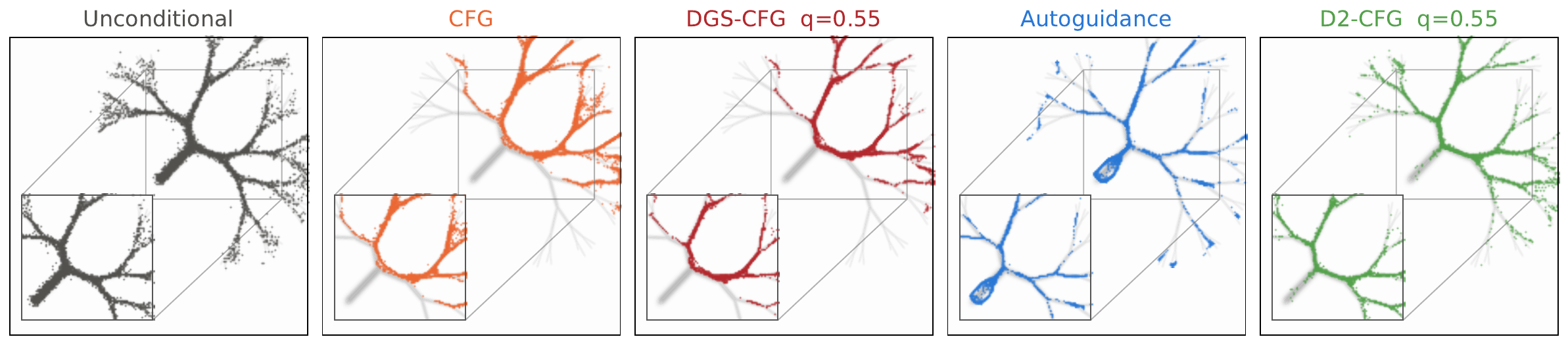}
\caption{{\textbf{Class-A samples at strong guidance ($w=4$;} ground truth in gray; insets zoom into the region where the two classes meet). CFG scatters off the manifold, DGSCFG drops modes, and autoguidance requires an auxiliary network. $\text{D}^2$-CFG stays on the manifold and preserves broad coverage using only CFG's native signal. In the panel titles, DGS-CFG denotes DGSCFG.}}
\label{fig:toy-w4}
\end{figure}

\begin{figure}[H]
\centering
\includegraphics[width=1.0\textwidth]{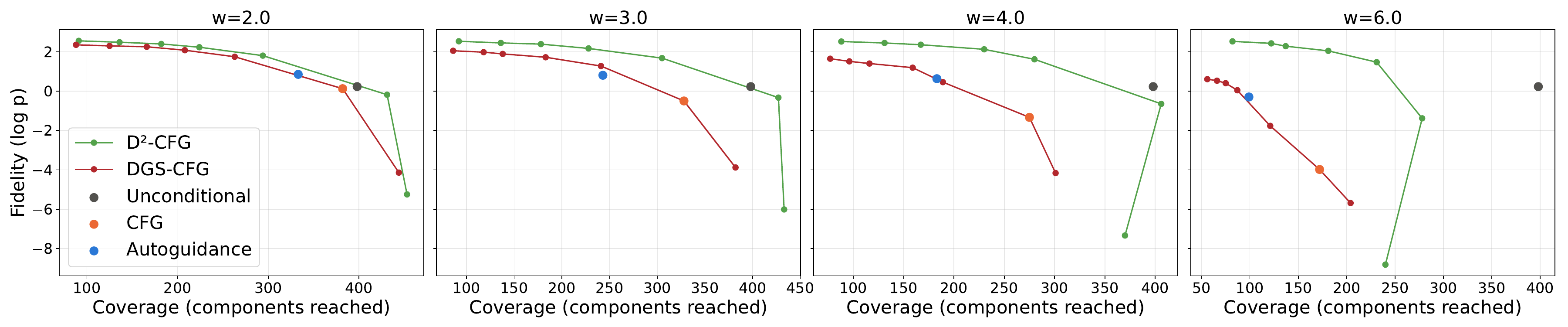}
\caption{{\textbf{Fidelity ($\mathbb{E}[\log p_{\mathrm{gt}}]$) vs.\ Mode Coverage across guidance scales $w \in \{2, 3, 4, 6\}$.} 
At every guidance scale, the fidelity--coverage frontier of $\text{D}^2$-CFG lies above that of DGSCFG (red curve), standard CFG (orange dot), and autoguidance (blue dot). 
At $w = 6$, $\text{D}^2$-CFG retains $\log p \approx 1.5$ at about $230$ components, whereas DGSCFG falls below $0$ beyond about $100$. In the legend, DGS-CFG denotes DGSCFG.}}
\label{fig:toy-fidelity}
\end{figure}

\paragraph{Results.}
At $w = 4$, $\text{D}^2$-CFG stays on the class manifold with broad mode coverage, whereas CFG scatters off it and DGSCFG drops modes (Fig.~\ref{fig:toy-w4}). Figure~\ref{fig:toy-fidelity} validates the interference relation in~\eqref{eq:interference-div}: we sweep $q \in \{0.45, 0.5, 0.55, 0.6, 0.65, 0.7, 0.8\}$ across guidance scales $w \in [2, 6]$.
As predicted by our analysis, the gap between DGSCFG and $\text{D}^2$-CFG widens as $w$ increases, since larger guidance scales amplify the interference term $R(\bm{x}_t, t; w)$.
Moreover, at $q = 0.5$ ($\eta_t = 1$), DGSCFG reduces to standard CFG and thus inherits its off-manifold degradation.
In contrast, $\text{D}^2$-CFG retains its orthogonal projection $\Delta\bm{\epsilon}_\perp$ and maintains high likelihood and manifold fidelity even without density boosting.

\section{Continuous Likelihood Tracking and the Density Dial}
\label{sec:likelihood_tracking}
\label{app:dgs_eta}

Given the probability-flow ODE~\eqref{eq:pf_ode}, the instantaneous change of variables~\citep{chen2018neural} describes how the log-density of a sample evolves along the trajectory under the marginal $p_t$:
\begin{equation}
\frac{d}{dt}\log p_t(\bm{x}_t) \;=\; -\operatorname{div} \bm{u}_t(\bm{x}_t).
\label{eq:nominal_density}
\end{equation}
When the trajectory is instead steered by a perturbed velocity field $d\bm{x}_t = \tilde{\bm{u}}_t(\bm{x}_t)\,dt$, the evolution of the log-density under the conditional marginal $p_t(\cdot \mid c)$ generalizes to~\citep{karczewski2025dgs, skreta2025feynman}
\begin{equation}
\frac{d}{dt}\log p_t(\bm{x}_t \mid c) \;=\; \underbrace{-\operatorname{div} \bm{u}_t(\bm{x}_t)}_{\text{unperturbed rate}} \;+\; \underbrace{\big\langle\nabla_{\bm{x}_t}\log p_t(\bm{x}_t \mid c),\; \tilde{\bm{u}}_t(\bm{x}_t) - \bm{u}_t(\bm{x}_t)\big\rangle}_{\text{guidance-induced density forcing } R}.
\label{eq:dgs-identity}
\end{equation}
Under the probability-flow drift $\bm{u}_t(\bm{x}_t) = -\frac{1}{2}\beta(t)\big(\bm{x}_t - \frac{1}{\sigma_t}\bm{\epsilon}_c\big)$ in~\eqref{eq:pf_ode}, replacing $\bm{\epsilon}_c$ with the CFG noise prediction $\bm{\epsilon}_{\mathrm{cfg}} = \bm{\epsilon}_c + w\Delta\bm{\epsilon}$ yields the velocity perturbation
\begin{equation}
\tilde{\bm{u}}_t(\bm{x}_t) - \bm{u}_t(\bm{x}_t) \;=\; -\frac{1}{2}\beta(t)\left(\bm{x}_t - \frac{\bm{\epsilon}_c + w\Delta\bm{\epsilon}}{\sigma_t}\right) + \frac{1}{2}\beta(t)\left(\bm{x}_t - \frac{\bm{\epsilon}_c}{\sigma_t}\right) \;=\; \frac{\beta(t)}{2\sigma_t}w\,\Delta\bm{\epsilon}.
\end{equation}
Substituting this perturbation, together with $\nabla_{\bm{x}_t}\log p_t(\bm{x}_t \mid c) \approx -\bm{\epsilon}_c/\sigma_t$, into~\eqref{eq:dgs-identity} recovers~\eqref{eq:R-derivation} in the main text. In particular, any guidance update orthogonal to $\bm{\epsilon}_c$ exerts no direct forcing on the log-density of the sample.

\subsection{Asymptotic Normality of the Score Curvature}
\label{app:asymptotics_dgs}

In~\citet{karczewski2025dgs}, \eqref{eq:dgs-identity} is used constructively to build the minimum-norm velocity perturbation $\min_{\tilde{\bm{u}}} \frac{1}{2}\|\tilde{\bm{u}} - \bm{u}_t\|^2$ that enforces a prescribed log-density rate. The optimal perturbation is parallel to the score and is governed by the identity
\begin{equation}
\Delta \log p_t(\bm{x}) + \|\nabla \log p_t(\bm{x})\|^2 \;=\; \frac{\Delta p_t(\bm{x})}{p_t(\bm{x})}.
\label{eq:dgs_laplacian_identity}
\end{equation}
To characterize the typical values of this quantity in high dimensions, we define the normalized score-curvature statistic
\begin{equation}
h(\bm{x}) \;:=\; \frac{\sigma_t^2 \big(\Delta \log p_t(\bm{x}) + \|\nabla \log p_t(\bm{x})\|^2\big)}{\sqrt{2D}}, \qquad D \coloneqq \dim(\bm{x}).
\label{eq:h_statistic}
\end{equation}
\citet{karczewski2025dgs} prove that $h(\bm{x}) \xrightarrow{d} \mathcal{N}(0, 1)$ as $D \to \infty$ when $p_0$ is a point mass, so that $p_t = \mathcal{N}(\alpha_t\bm{x}_0, \sigma_t^2\mathbf{I})$, and, more generally, when $p_t$ is a finite mixture of Gaussians with common covariance $\sigma_t^2\mathbf{I}$, which includes the noised empirical distribution of a finite data set (their Appendix~F and Theorem~1). For a non-isotropic Gaussian, they prove the same limit for a differently normalized statistic, with $\sqrt{2}\,\|\nabla^2 \log p_t\|_F$ in place of $\sqrt{2D}/\sigma_t^2$, under a non-dominance condition on the precision spectrum~\citep{de1987central}. For~\eqref{eq:h_statistic} and a Gaussian $p_t = \mathcal{N}(\bm{m}, \bm{\Omega})$, $\operatorname{Var} h = \sigma_t^4 \operatorname{tr}(\bm{\Omega}^{-2})/D$, which equals $1$ only when $\bm{\Omega} = \sigma_t^2\mathbf{I}$ (e.g., in the high-noise limit); at moderate noise, the quantile interpretation is therefore approximate even with $\tilde{D} = D$. In practice, we use $q$ as a monotone dial (Appendix~\ref{sec:density_calibration}).
Mapping a target density quantile $q \in (0, 1)$ through the inverse CDF $\Phi^{-1}(q)$ of $\mathcal{N}(0, 1)$, i.e., selecting the $q$-quantile of $h(\bm{x})$, yields the DGS score-rescaling factor
\begin{equation}
\eta_t(\bm{x}_t) \;=\; 1 + \frac{\sqrt{2D}\;\Phi^{-1}(q)}{\|\epsc\|^2} \;\approx\; 1 + \sqrt{\frac{2}{D}}\,\Phi^{-1}(q),
\label{eq:eta}
\end{equation}
where the approximation on the right reflects the high-dimensional concentration $\|\epsc\|^2 \approx D$.

\subsection{The Effective Dimension \texorpdfstring{$\tilde{D}$}{D-tilde} and the Total Effect of the Dial}
\label{sec:density_calibration}

On SDXL ($D = 4 \times 128 \times 128 = 65{,}536$), the per-step rescaling of~\eqref{eq:eta}, of order $\sqrt{2/D} \approx 0.55\%$, gives $q$ enough range to regulate density over the structural sampling steps ($\operatorname{logSNR}(t) \le 1$). In higher-dimensional latent spaces such as that of SD3.5 ($D = 16 \times 128 \times 128 = 262{,}144$), however, it shrinks to $\sqrt{2/D} \approx 0.28\%$, which leaves $q$ almost no effect over $28$ sampling steps. We therefore introduce an effective dimension $\tilde{D}$ into~\eqref{eq:eta},
\begin{equation}
\eta_t(q) \;=\; 1 + \frac{D\sqrt{2/\tilde{D}}\,\Phi^{-1}(q)}{\|\bm{\epsilon}_c\|^2} \;\approx\; 1 + \sqrt{\frac{2}{\tilde{D}}}\,\Phi^{-1}(q),
\label{eq:calibrated_eta}
\end{equation}
which reduces to~\eqref{eq:eta} for $\tilde{D} = D$ (as for SDXL). For $q < 0.5$, the factor would become negative only if $\|\bm{\epsilon}_c\|^2 < D\sqrt{2/\tilde{D}}\,|\Phi^{-1}(q)|$, i.e., below $0.08D$ on SD3.5 at $q = 0.05$, far from its typical value $D$ during the gated, high-noise steps. For $q \in [0.05, 0.95]$, $|\eta_t - 1| \approx \sqrt{2/\tilde{D}}\,|\Phi^{-1}(q)|$ is at most $0.01$ on SDXL and $0.08$ on SD3.5, so a clamp of $\eta_t$ to $[0.5, 1.5]$, as in the implementation of DGS, would guarantee positivity without binding. The following result gives the total effect of this factor on the log-density, and thus the role of $\tilde{D}$.

\begin{proposition}[Total effect of the dial]
\label{prop:dial_law}
Let sampling start at $\operatorname{logSNR} = \lambda_{\mathrm{s}}$, let the factor~\eqref{eq:calibrated_eta} be active for $\operatorname{logSNR}(t) \le \lambda_{\mathrm{g}}$, and let $L \coloneqq \frac{1}{2}(\lambda_{\mathrm{g}} - \lambda_{\mathrm{s}})$. Along the probability-flow ODE, the forcing $R_{\mathrm{target}}(\eta_t)$ adds
\begin{equation}
\Delta_q \;\coloneqq\; L\,D\sqrt{2/\tilde{D}}\;\Phi^{-1}(q) \ \text{nats}
\label{eq:dial_law}
\end{equation}
to the final log-density of every sample, i.e., $L\sqrt{2/\tilde{D}}\,\Phi^{-1}(q)$ nats per dimension, for any data and whatever the guidance term. For a Gaussian conditional and $\text{D}^2$-CFG, $\Delta_q$ is the whole effect of the dial whenever the target is attainable (Proposition~\ref{prop:gaussian_exact}): from a given initial state and for every $w$ and $\gamma_2$, the final log-density at $q$ exceeds that at $q = 0.5$ by exactly $\Delta_q$, i.e., by $2L\sqrt{D/\tilde{D}}\,\Phi^{-1}(q)$ standard deviations of the log-density.
\end{proposition}

\begin{proof}
By~\eqref{eq:calibrated_eta}, $(\eta_t - 1)\|\epsc\|^2 = D\sqrt{2/\tilde{D}}\,\Phi^{-1}(q)$ wherever the factor is active, so the forcing depends only on $t$. For any schedule $(\alpha_t, \sigma_t)$, the probability-flow ODE has diffusion coefficient $g^2(t) = 2\sigma_t^2\frac{d}{dt}\log\frac{\sigma_t}{\alpha_t}$ ($= \beta(t)$ under VP, and $\frac{d}{dt}\sigma_t^2$ under VE), so replacing $\epsc$ by $\eta_t\epsc$ changes the velocity by $\frac{g^2(t)}{2\sigma_t}(\eta_t - 1)\epsc$, and the forcing is $R_{\mathrm{target}}(\eta_t) = -\frac{g^2(t)}{2\sigma_t^2}(\eta_t - 1)\|\epsc\|^2 = \frac{1}{2}\frac{d\operatorname{logSNR}(t)}{dt}\,D\sqrt{2/\tilde{D}}\,\Phi^{-1}(q)$. Integrating backward in time over the active interval gives~\eqref{eq:dial_law}. For a Gaussian conditional, the rest of the rate, $-\operatorname{div}\bm{u}_t$, depends only on $t$ for any schedule (Proposition~\ref{prop:gaussian_exact}) and is thus the same for every $q$; finally, the log-density of a Gaussian in dimension $D$ has standard deviation $\sqrt{D/2}$.
\end{proof}

\paragraph{Consequences for $q$ and $\tilde{D}$.} First, $q$ is the quantile of the per-step rate, not of the final density: the dial shifts the whole distribution of log-densities, by $2L\sqrt{D/\tilde{D}}\,\Phi^{-1}(q)$ standard deviations for Gaussian data. In the setup of Section~\ref{sec:gaussian} ($\operatorname{logSNR} = -2\log\sigma$, $\sigma_{\max} = 80$, $\lambda_{\mathrm{g}} = 1$), $L = \frac{1}{2}(1 + 2\ln 80) = 4.88$, so with $\tilde{D} = D$, $q = 0.05$ and $0.95$ move every sample by $\mp 16.1$ standard deviations, and the realized quantile is close to $0$ or $1$. Choosing $\tilde{D} = 4L^2 D$ instead gives a shift of $\Phi^{-1}(q)$ standard deviations, so that the median sample lands at quantile $q$. Second, the effect of $\tilde{D}$ depends on the scale. With $\tilde{D} = D$, the shift is $2L\Phi^{-1}(q)$ standard deviations of the log-density for every $D$, but, per dimension, $L\sqrt{2/D}\,\Phi^{-1}(q)$, it vanishes as $D$ grows. We use the per-dimension scale, since it sets the relative change in the norm of the sample: for Gaussian data, $\log p = -r^2/2 + \text{const}$, so the relative change of the squared Mahalanobis norm is $\Delta(r^2)/D = -2\,\Delta_q/D$. A fixed $\tilde{D}$ keeps this relative change the same across latent sizes, whereas with $\tilde{D} = D$ it shrinks as $1/\sqrt{D}$, consistent with the dial losing its effect on SD3.5. On SD3.5, we use $\tilde{D} = 1{,}024$, i.e., a per-step rescaling of about $7\%$ at the extreme quantiles. On both models, $q$ is thus an approximate quantile of the per-step rate (Appendix~\ref{app:asymptotics_dgs}) and a monotone dial on the final density. For flow matching, which starts at pure noise and applies $\eta_t(q)$ through the retraction (Appendix~\ref{app:flow_matching}), we use~\eqref{eq:dial_law} only to motivate a fixed $\tilde{D}$.

\paragraph{Check.} We tested Proposition~\ref{prop:dial_law} in the linear diffusion model of Section~\ref{sec:gaussian}, with criteria fixed before the runs: four classes, $500$ new initial states per class, $N = 1{,}000$ steps, $\tilde{D} \in \{D, 1{,}024, 4L^2 D\}$, and $q \in \{0.05, 0.25, 0.75, 0.95\}$. In all $48$ settings, the measured shift relative to $q = 0.5$, from the same initial states, matches $2L\sqrt{D/\tilde{D}}\,\Phi^{-1}(q)$ within $0.25\%$ (e.g., $16.03$ against $16.06$ standard deviations for $\tilde{D} = D$ and $q = 0.95$), and its standard deviation over samples is at most $10^{-3}$: every sample shifts by the same amount, in every class, although the class covariances differ. With $\tilde{D} = 4L^2 D$ and $N = 10{,}000$, the median realized quantile is within $0.007$ of $q$ for $q \in \{0.05, 0.25, 0.5, 0.75, 0.95\}$, and within $0.003$ of $q$ under guidance ($w = 2.5$, $q \in \{0.05, 0.95\}$). Since the classes share the same whitened initial noise, their realized quantiles nearly coincide and are not independent checks.

\paragraph{Why we use $q$ as a dial.} If $\tilde{D} = 4L^2 D$ makes $q$ a calibrated quantile, why not use it? Because the calibrated shift is too small to change the samples visibly. For class 947 at $w = 0$, $q = 0.05$ and $0.95$ change the squared Mahalanobis norm by only $\pm 2.1\%$ relative to $q = 0.5$, and their ratio of high-frequency energy (the mean squared discrete Laplacian of the image) is $1.04$, against $\pm 21\%$ and $1.5$ for $\tilde{D} = D$, and $\pm 72\%$ and $5.8$ for $\tilde{D} = 1{,}024$ (the last as in Fig.~\ref{fig:mushroom}). At the dimension of SDXL, the calibrated shift would change the squared norm of Gaussian data by under $1\%$. A calibrated $q$ thus keeps samples well inside the typical set, whereas visible control over detail needs larger shifts; in practice, we therefore use $q$ as a dial, with $\tilde{D} = D$ on SDXL and $\tilde{D} = 1{,}024$ on SD3.5.

\section{Denoiser Perspective of \texorpdfstring{$\text{D}^2$}{D2}-CFG}
\label{app:denoiser}

\paragraph{Sign of the amplitude gain.} Without the condition, the denoiser commits less: the unconditional estimate $\hat{\bm{x}}_0^\varnothing$ is typically closer to the data mean, whereas the conditional estimate $\hat{\bm{x}}_0^c$ also contains the content specific to the prompt. Their difference $\Delta\hat{\bm{x}}_0 = \hat{\bm{x}}_0^c - \hat{\bm{x}}_0^\varnothing$ therefore points partly along $\hat{\bm{x}}_0^c$ itself, so that $\rho_t > 0$ in~\eqref{eq:cfgx0}, and $w$ scales up the norm of the clean estimate. This is the component that APG down-weights to reduce oversaturation~\citep{sadat2024apg}. In the linear diffusion model, the sign follows in expectation: the class-mean term of~\eqref{eq:content_gain_expectation} is positive and dominates when classes are well separated (Appendix~\ref{sec:linear_model}).

Applying Tweedie's formula to~\eqref{eq:d2_rule} gives a complementary decomposition directly in terms of the denoiser predictions $\hat{\bm{x}}_0^c$ and $\hat{\bm{x}}_0^\varnothing$. 
Specifically, defining the clean denoising displacement $\bm{d}_t \coloneqq \hat{\bm{x}}_0^c - \frac{\bm{x}_t}{\alpha_t}$ and the projected semantic update $\Delta_\perp \coloneqq -\frac{\sigma_t}{\alpha_t}\Delta\bm{\epsilon}_\perp^{\text{joint}}$, i.e., the update of the clean estimate, $\hat{\bm{x}}_0^c - \hat{\bm{x}}_0^\varnothing = -\frac{\sigma_t}{\alpha_t}\deps$, after the joint projection~\eqref{eq:joint_proj}, and grouping terms yields

\begin{equation}
\hat{\bm{x}}_0^{\mathrm{D}^2}
\;=\; \underbrace{\frac{\bm{x}_t}{\alpha_t}}_{\text{current state}}
 \;+\; \underbrace{\eta_t(q)\,\bm{d}_t}_{\text{controlled denoising step}}
 \;+\; \underbrace{w\,\Delta_\perp}_{\text{projected semantic steer}} .
\label{eq:d2_x0}
\end{equation}

Eq.~\eqref{eq:d2_x0} makes the separation explicit: $(i)$ the noisy reference $\frac{\bm{x}_t}{\alpha_t}$ is moved along the denoising direction $\bm{d}_t$, scaled only by the density factor $\eta_t(q)$; $(ii)$ when $\eta_t(q) = 1$, the guided clean estimate is the conditional one plus the steer, $\hat{\bm{x}}_0^c + w\Delta_\perp$; and $(iii)$ the guidance scale $w$ acts only through $\Delta_\perp$, which has no component along $\epsc$ for every $\gamma_2$ and, for $\gamma_2 = 1$, lies in $\mathcal{V}_2^\perp$, with $\mathcal{V}_2 = \operatorname{span}\{\epsc, \hat{\bm{x}}_0^c\} = \operatorname{span}\{\bm{x}_t, \hat{\bm{x}}_0^c\}$, so that it has no component along either the current state or the clean estimate; in that case, $\Delta_\perp = \Pi_{\mathcal{V}_2^\perp}\big(\hat{\bm{x}}_0^c - \hat{\bm{x}}_0^\varnothing\big)$.

\subsection{Linear Diffusion Model}
\label{sec:linear_model}

To understand the mechanism in an analytically solvable setting, we study $\text{D}^2$-CFG in the linear diffusion models of~\citet{li2026towards}. A linear diffusion model restricts the denoiser to be affine in $\bm{x}_t$. For data with mean $\bm{\mu}$ and covariance $\bm{\Sigma}$, the optimal affine denoiser is the exact denoiser of $\mathcal{N}(\bm{\mu}, \bm{\Sigma})$, so a linear diffusion model is equivalently a diffusion model of Gaussian data with the same first two moments, and its scores and log-densities are available in closed form. Notably, \citet{li2026towards} show that, over a broad range of noise levels (high to moderate), trained diffusion models are well approximated by their linear counterparts, and that CFG behaves similarly in both.

Specifically, we consider a class-conditional setting in which $p(\bm{x}_0 \mid c) = \mathcal{N}(\bm{\mu}_c, \bm{\Sigma}_c)$ is the class-conditional Gaussian and $p(\bm{x}_0) = \mathcal{N}(\bm{\mu}_u, \bm{\Sigma}_u)$ a Gaussian approximation of the unconditional mixture. By the law of total variance, the unconditional covariance satisfies $\bm{\Sigma}_u = \mathbb{E}_c[\bm{\Sigma}_c] + \mathrm{Cov}_c(\bm{\mu}_c) \succeq \mathbb{E}_c[\bm{\Sigma}_c]$. Under the forward process $\bm{x}_t = \alpha_t\bm{x}_0 + \sigma_t\bm{\epsilon}$, the noisy state conditioned on class $c$ is $\bm{x}_t \mid c \sim \mathcal{N}(\alpha_t\bm{\mu}_c, \bm{\Omega}_t^c)$ with $\bm{\Omega}_t^c \coloneqq \alpha_t^2\bm{\Sigma}_c + \sigma_t^2\mathbf{I}$.

We first state the result referred to in the main text, and then derive it. Related analyses of guidance in Gaussian mixtures show that it raises classification confidence while reducing diversity~\citep{wu2024theoretical}, and that it pushes samples toward the boundary of the conditional support~\citep{chidambaram2024does}.

\begin{proposition}[Linear Diffusion Model]
\label{prop:linear_dual_bias}
Let $p(\bm{x}_0 \mid c) = \mathcal{N}(\bm{\mu}_c, \bm{\Sigma}_c)$ and $p(\bm{x}_0) = \mathcal{N}(\bm{\mu}_u, \bm{\Sigma}_u)$ (a single-Gaussian approximation of the unconditional mixture), with $\bm{x}_t \mid c \sim \mathcal{N}(\alpha_t\bm{\mu}_c, \bm{\Omega}_t^c)$, $\bm{\Omega}_t^c \coloneqq \alpha_t^2\bm{\Sigma}_c + \sigma_t^2\mathbf{I}$, and $\mathbf{W}_t^c \coloneqq \alpha_t\bm{\Sigma}_c(\bm{\Omega}_t^c)^{-1}$. Under the Bayes-optimal affine denoisers, standard CFG satisfies:
\begin{equation}
\begin{aligned}
\mathbb{E}_{\bm{x}_t \mid c}\big[\langle \Delta\hat{\bm{x}}_0(\bm{x}_t),\, \hat{\bm{x}}_0^c(\bm{x}_t)\rangle\big] &\;=\; \mathrm{Tr}\big(\Delta\mathbf{W}_t\bm{\Omega}_t^c(\mathbf{W}_t^c)^\top\big) \;+\; \sigma_t^2\bm{\mu}_c^\top(\bm{\Omega}_t^u)^{-1}(\bm{\mu}_c - \bm{\mu}_u), \\
\mathbb{E}_{\bm{x}_t \mid c}\big[\langle \Delta\bm{\epsilon}(\bm{x}_t),\, \bm{\epsilon}_c(\bm{x}_t)\rangle\big] &\;=\; \sigma_t^2 \mathrm{Tr}\big((\bm{\Omega}_t^c)^{-1} - (\bm{\Omega}_t^u)^{-1}\big).
\end{aligned}
\label{eq:prop_dual_bias}
\end{equation}
The second expectation is positive when $\bm{\Sigma}_c \prec \bm{\Sigma}_u$; otherwise, its sign can change with the class and with $t$.
\end{proposition}

Under this model, the Bayes-optimal denoisers and noise predictions are affine maps,
\begin{equation}
\hat{\bm{x}}_0^c(\bm{x}_t) \;=\; \mathbf{W}_t^c\bm{x}_t + \bm{b}_t^c, \qquad
\hat{\bm{x}}_0^u(\bm{x}_t) \;=\; \mathbf{W}_t^u\bm{x}_t + \bm{b}_t^u,
\end{equation}
\begin{equation}
\bm{\epsilon}_c(\bm{x}_t) \;=\; \mathbf{K}_t^c\bm{x}_t - \tilde{\bm{b}}_t^c, \qquad
\bm{\epsilon}_u(\bm{x}_t) \;=\; \mathbf{K}_t^u\bm{x}_t - \tilde{\bm{b}}_t^u,
\end{equation}
where the linear operators and bias vectors are given in closed form by
\begin{equation}
\begin{aligned}
\mathbf{W}_t^c &\;=\; \alpha_t\bm{\Sigma}_c\big(\bm{\Omega}_t^c\big)^{-1}, &\qquad \bm{b}_t^c &\;=\; \big(\mathbf{I} - \alpha_t\mathbf{W}_t^c\big)\bm{\mu}_c \;=\; \sigma_t^2\big(\bm{\Omega}_t^c\big)^{-1}\bm{\mu}_c, \\
\mathbf{K}_t^c &\;=\; \sigma_t\big(\bm{\Omega}_t^c\big)^{-1}, &\qquad \tilde{\bm{b}}_t^c &\;=\; \frac{\alpha_t}{\sigma_t}\bm{b}_t^c \;=\; \alpha_t\sigma_t\big(\bm{\Omega}_t^c\big)^{-1}\bm{\mu}_c,
\end{aligned}
\end{equation}
with identical expressions holding for $\mathbf{W}_t^u, \bm{b}_t^u, \mathbf{K}_t^u, \tilde{\bm{b}}_t^u$ upon replacing $(\bm{\mu}_c, \bm{\Sigma}_c, \bm{\Omega}_t^c)$ with $(\bm{\mu}_u, \bm{\Sigma}_u, \bm{\Omega}_t^u)$.

\paragraph{Why Standard CFG Conflates Saturation and Density.}
Standard CFG applies the raw guidance perturbation:
\begin{equation}
\Delta\hat{\bm{x}}_0(\bm{x}_t) \;=\; \Delta\mathbf{W}_t\bm{x}_t + \Delta\bm{b}_t, \qquad \Delta\bm{\epsilon}(\bm{x}_t) \;=\; \Delta\mathbf{K}_t\bm{x}_t - \Delta\tilde{\bm{b}}_t,
\end{equation}
where $\Delta\mathbf{W}_t \coloneqq \mathbf{W}_t^c - \mathbf{W}_t^u$, $\Delta\bm{b}_t \coloneqq \bm{b}_t^c - \bm{b}_t^u$, $\Delta\mathbf{K}_t \coloneqq \mathbf{K}_t^c - \mathbf{K}_t^u$, and $\Delta\tilde{\bm{b}}_t \coloneqq \tilde{\bm{b}}_t^c - \tilde{\bm{b}}_t^u$. This perturbation acts along two distinct geometric axes:
\begin{enumerate}
    \item \textbf{Saturation Axis (Mean-Shift Content Amplification):} 
    The instantaneous content gain is measured by the parallel projection onto the clean state:
    \begin{equation}
    \rho_t(\bm{x}_t) \;\coloneqq\; \frac{\langle \Delta\hat{\bm{x}}_0(\bm{x}_t),\, \hat{\bm{x}}_0^c(\bm{x}_t)\rangle}{\|\hat{\bm{x}}_0^c(\bm{x}_t)\|^2} \;=\; \frac{\langle \Delta\mathbf{W}_t\bm{x}_t + \Delta\bm{b}_t,\, \mathbf{W}_t^c\bm{x}_t + \bm{b}_t^c\rangle}{\|\mathbf{W}_t^c\bm{x}_t + \bm{b}_t^c\|^2}.
    \end{equation}
    Taking the expectation over $\bm{x}_t \mid c \sim \mathcal{N}(\alpha_t\bm{\mu}_c, \bm{\Omega}_t^c)$, the numerator decomposes into:
    \begin{equation}
    \mathbb{E}_{\bm{x}_t \mid c}\big[\langle \Delta\hat{\bm{x}}_0(\bm{x}_t),\, \hat{\bm{x}}_0^c(\bm{x}_t)\rangle\big] \;=\; \mathrm{Tr}\big(\Delta\mathbf{W}_t\bm{\Omega}_t^c(\mathbf{W}_t^c)^\top\big) \;+\; \sigma_t^2\bm{\mu}_c^\top(\bm{\Omega}_t^u)^{-1}(\bm{\mu}_c - \bm{\mu}_u).
    \label{eq:content_gain_expectation}
    \end{equation}
    Where $\bm{\Sigma}_u \succeq \bm{\Sigma}_c$, $\Delta\mathbf{W}_t \preceq 0$ along shared covariance modes; nevertheless, the class-mean term is positive (centering the data at $\bm{\mu}_u = \bm{0}$ gives $\sigma_t^2\bm{\mu}_c^\top(\bm{\Omega}_t^u)^{-1}\bm{\mu}_c > 0$) and dominates in high dimensions when classes are well separated~\citep{li2026towards}. This yields a positive expected parallel component, i.e., a positive content gain $\rho_t > 0$ for typical samples. Scaling $w > 0$ then increases the clean signal amplitude $(1 + w\rho_t)\hat{\bm{x}}_0^c$ (Section~\ref{sec:denoiser}), which causes oversaturation.

    \item \textbf{Density Axis (Second-Order Precision/Covariance Contraction):} 
    In noise space, writing $\bm{z} \coloneqq \bm{x}_t - \alpha_t\bm{\mu}_c \sim \mathcal{N}(\bm{0}, \bm{\Omega}_t^c)$ gives $\bm{\epsilon}_c(\bm{x}_t) = \sigma_t(\bm{\Omega}_t^c)^{-1}\bm{z}$, and the guidance vector decomposes into a zero-mean precision-gap term and a deterministic mean-shift term:
    \begin{equation}
    \Delta\bm{\epsilon}(\bm{x}_t) \;=\; \sigma_t\big((\bm{\Omega}_t^c)^{-1} - (\bm{\Omega}_t^u)^{-1}\big)\bm{z} \;-\; \alpha_t\sigma_t(\bm{\Omega}_t^u)^{-1}(\bm{\mu}_c - \bm{\mu}_u).
    \end{equation}
    Since the conditional noise prediction has zero mean ($\mathbb{E}_{\bm{x}_t \mid c}[\bm{\epsilon}_c(\bm{x}_t)] = \mathbf{0}$), the deterministic class-mean shift $(\bm{\mu}_c - \bm{\mu}_u)$ vanishes in expectation against $\bm{\epsilon}_c(\bm{x}_t)$, and the expected inner product is governed only by the precision gap:
    \begin{equation}
    \mathbb{E}_{\bm{x}_t \mid c}\big[\langle \Delta\bm{\epsilon}(\bm{x}_t),\, \bm{\epsilon}_c(\bm{x}_t)\rangle\big] \;=\; \mathrm{Tr}\big(\Delta\mathbf{K}_t\bm{\Omega}_t^c(\mathbf{K}_t^c)^\top\big) \;=\; \sigma_t^2 \mathrm{Tr}\big((\bm{\Omega}_t^c)^{-1} - (\bm{\Omega}_t^u)^{-1}\big) \;>\; 0.
    \end{equation}
    When the class has smaller variance than the unconditional model in every direction ($\bm{\Sigma}_c \prec \bm{\Sigma}_u \implies (\bm{\Omega}_t^c)^{-1} \succ (\bm{\Omega}_t^u)^{-1}$), scaling $\Delta\bm{\epsilon}$ by $w$ contracts the intra-class variance toward $\alpha_t\bm{\mu}_c$, which injects the uncalibrated density forcing $R(\bm{x}_t, t; w) = -\frac{\beta(t)w}{2\sigma_t^2}\langle \Delta\bm{\epsilon}, \bm{\epsilon}_c\rangle \neq 0$ (Section~\ref{sec:conflation}). However, this ordering need not hold class by class: the law of total variance only gives $\bm{\Sigma}_u \succeq \mathbb{E}_c[\bm{\Sigma}_c]$. For the ImageNet Gaussians of Section~\ref{sec:gaussian}, $\bm{\Sigma}_u - \bm{\Sigma}_c$ is indefinite for all four classes we test ($43$--$68\%$ of its eigenvalues are negative), and the sign of $\sigma_t^2\mathrm{Tr}\big((\bm{\Omega}_t^c)^{-1} - (\bm{\Omega}_t^u)^{-1}\big)$ changes with the class and along the trajectory (for class 947, it is positive only at the highest noise levels). The forcing $R$ is then nonzero, with a sign that depends on the class and the step, which no fixed choice of $q$ can compensate.
\end{enumerate}

\paragraph{How $\text{D}^2$-CFG Resolves Both Pathologies.}
Since $\bm{x}_t = \alpha_t\hat{\bm{x}}_0^c(\bm{x}_t) + \sigma_t\bm{\epsilon}_c(\bm{x}_t)$, the plane $\mathcal{V}_2$ is defined directly by the affine estimators, $\mathcal{V}_2(\bm{x}_t) = \operatorname{span}\{\hat{\bm{x}}_0^c(\bm{x}_t), \bm{\epsilon}_c(\bm{x}_t)\}$. For $\gamma_2 = 1$, projecting the contrastive guidance update onto its orthogonal complement,
\begin{equation}
\Delta_\perp(\bm{x}_t) \;=\; \mathbf{P}_{\mathcal{V}_2^\perp}(\bm{x}_t)\,\Delta\hat{\bm{x}}_0(\bm{x}_t) \;=\; \mathbf{P}_{\mathcal{V}_2^\perp}(\bm{x}_t)\big(\Delta\mathbf{W}_t\bm{x}_t + \Delta\bm{b}_t\big),
\end{equation}
$\text{D}^2$-CFG removes the direct source of both pathologies:
\begin{enumerate}
    \item \textbf{Amplitude gain:} 
    Because $\hat{\bm{x}}_0^c(\bm{x}_t) \in \mathcal{V}_2(\bm{x}_t)$, we have $\mathbf{P}_{\mathcal{V}_2^\perp}(\bm{x}_t)\hat{\bm{x}}_0^c(\bm{x}_t) \equiv \mathbf{0}$. The effective content gain vanishes for every sample:
    \begin{equation}
    \langle \Delta_\perp(\bm{x}_t),\, \hat{\bm{x}}_0^c(\bm{x}_t)\rangle \;=\; \langle \Delta\hat{\bm{x}}_0(\bm{x}_t),\, \underbrace{\mathbf{P}_{\mathcal{V}_2^\perp}(\bm{x}_t)\hat{\bm{x}}_0^c(\bm{x}_t)}_{=\,\mathbf{0}}\rangle \;\equiv\; 0.
    \end{equation}
    This enforces $\rho_t = 0$ identically, so $w$ no longer scales the clean signal amplitude linearly, regardless of the sign of $(\bm{\Sigma}_c - \bm{\Sigma}_u)$ or the magnitude of $\Delta\bm{b}_t$; only the second-order growth of~\eqref{eq:norm_growth} remains.

    \item \textbf{Density forcing:} 
    Similarly, since $\bm{\epsilon}_c(\bm{x}_t) \in \mathcal{V}_2(\bm{x}_t)$, the update has no component along the score (for every $\gamma_2$, since $\hat{\bm{e}}_2 \perp \epsc$):
    \begin{equation}
    \langle \Delta\bm{\epsilon}_\perp(\bm{x}_t),\, \bm{\epsilon}_c(\bm{x}_t)\rangle \;=\; \langle \Delta\bm{\epsilon}(\bm{x}_t),\, \underbrace{\mathbf{P}_{\mathcal{V}_2^\perp}(\bm{x}_t)\bm{\epsilon}_c(\bm{x}_t)}_{=\,\mathbf{0}}\rangle \;\equiv\; 0.
    \end{equation}
    This enforces $R(\bm{x}_t, t; w) \equiv 0$, i.e., no direct density forcing; for Gaussian data, the final log-density is then exactly independent of $w$ (Proposition~\ref{prop:gaussian_exact}).
\end{enumerate}

\paragraph{Proof of Proposition~\ref{prop:gaussian_exact}.}
For a Gaussian conditional, $p_t(\cdot \mid \bm{c}) = \mathcal{N}(\alpha_t\bm{\mu}_c, \bm{\Omega}_t^c)$ has an affine score, so the probability-flow velocity $\bm{u}_t$ is affine in $\bm{x}_t$ and $\operatorname{div}\bm{u}_t$ depends on $t$ only. Replacing $\bm{\epsilon}_c$ by $\bm{\epsilon}_{\mathrm{D}^2}$ perturbs the velocity by $\frac{\beta(t)}{2\sigma_t}(\bm{\epsilon}_{\mathrm{D}^2} - \bm{\epsilon}_c) = \frac{\beta(t)}{2\sigma_t}\big((\eta_t - 1)\bm{\epsilon}_c + w\Delta\bm{\epsilon}_\perp^{\text{joint}}\big)$ (Section~\ref{sec:conflation}). By~\eqref{eq:joint_proj}, $\langle \Delta\bm{\epsilon}_\perp^{\text{joint}}, \bm{\epsilon}_c\rangle = 0$ for every $\gamma_2$, because $\hat{\bm{e}}_2 \perp \bm{\epsilon}_c$ (Section~\ref{sec:method}). The forcing in~\eqref{eq:density-continuity} is therefore $-\frac{\beta(t)}{2\sigma_t^2}(\eta_t - 1)\|\bm{\epsilon}_c\|^2 = R_{\mathrm{target}}(\eta_t)$, and by the definition of $\eta_t(q)$, $(\eta_t - 1)\|\bm{\epsilon}_c\|^2 = D\sqrt{2/\tilde{D}}\,\Phi^{-1}(q)$ where the factor is active and $0$ elsewhere, so it depends only on $t$ and $q$. Both the basis~\eqref{eq:gram_schmidt} and the factor $\eta_t(q)$ require $\epsc(\bm{x}_t) \neq \bm{0}$, which is why the proposition assumes it. Both terms of~\eqref{eq:density-continuity} are thus independent of $\bm{x}_t$, $w$, and $\gamma_2$, and integrating along the trajectory gives the claim. The unconditional model enters only through $\deps$, whose component along $\bm{\epsilon}_c$ is removed, so the argument holds for any $p(\bm{x}_0)$, and indeed for any guidance vector without a component along $\bm{\epsilon}_c$, with any time-dependent weight, such as AdaMaG with $\beta = 1$ and any schedule (Appendix~\ref{app:adamag_linear}). $\square$

We note that the argument uses Gaussianity only through the constancy of $\operatorname{div}\bm{u}_t$ in $\bm{x}_t$; for general data, Appendix~\ref{app:beyond_gaussian} gives the exact remaining dependence. Since the level sets of a Gaussian density are bounded ellipsoids, the proposition also implies that, in continuous time, $\text{D}^2$-CFG trajectories stay bounded for every $w$, whereas those of CFG and DGSCFG, whose guided ODEs are linear, grow by about $10^{11}$ standard units at $w = 5$ (Appendix~\ref{app:e1_details}). A finite-step sampler, however, leaves the level set at second order in the step size, which is the residual measured in Fig.~\ref{fig:e1}; with $N = 30$ steps and $w = 5$, even $\text{D}^2$-CFG drifts by $500$--$7{,}000$ units. For DGSCFG, the same computation leaves the term $\eta_t R(\bm{x}_t, t; w)$ of~\eqref{eq:interference-div}, and for DGSAPG the leak~\eqref{eq:apg_leak}; both depend on $\bm{x}_t$ and $w$.

\begin{figure}[H]
    \centering
    \begin{subfigure}[t]{0.49\linewidth}
        \centering
        \includegraphics[width=\linewidth]{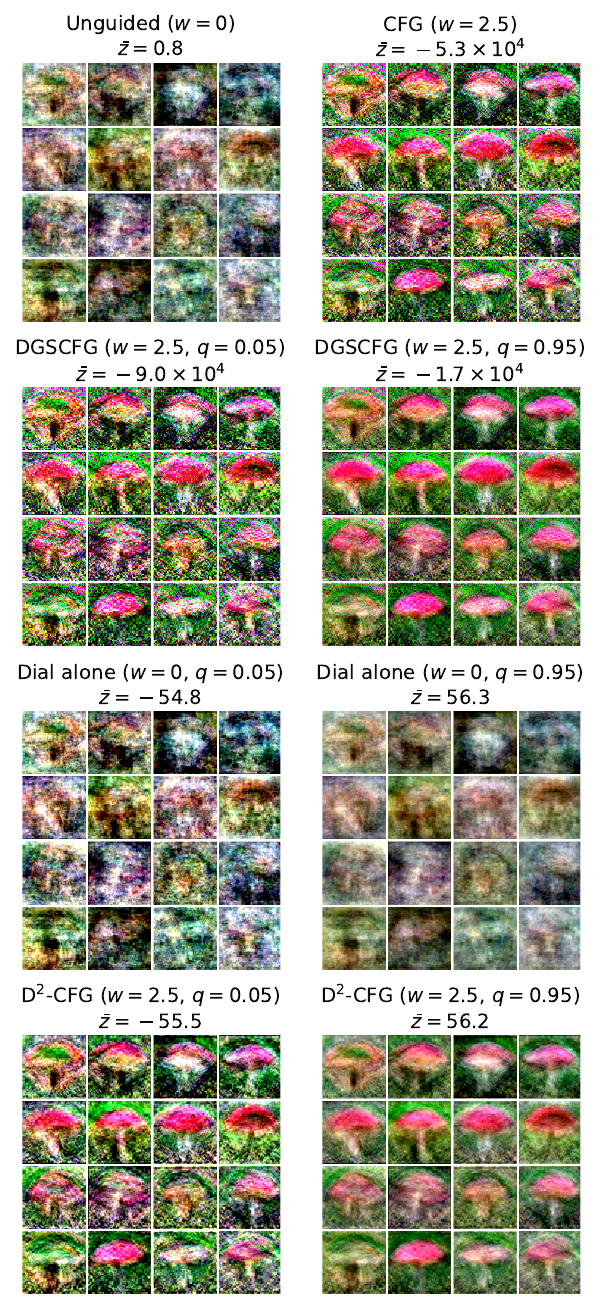}
        \caption{$w = 2.5$}
    \end{subfigure}
    \hfill
    \begin{subfigure}[t]{0.49\linewidth}
        \centering
        \includegraphics[width=\linewidth]{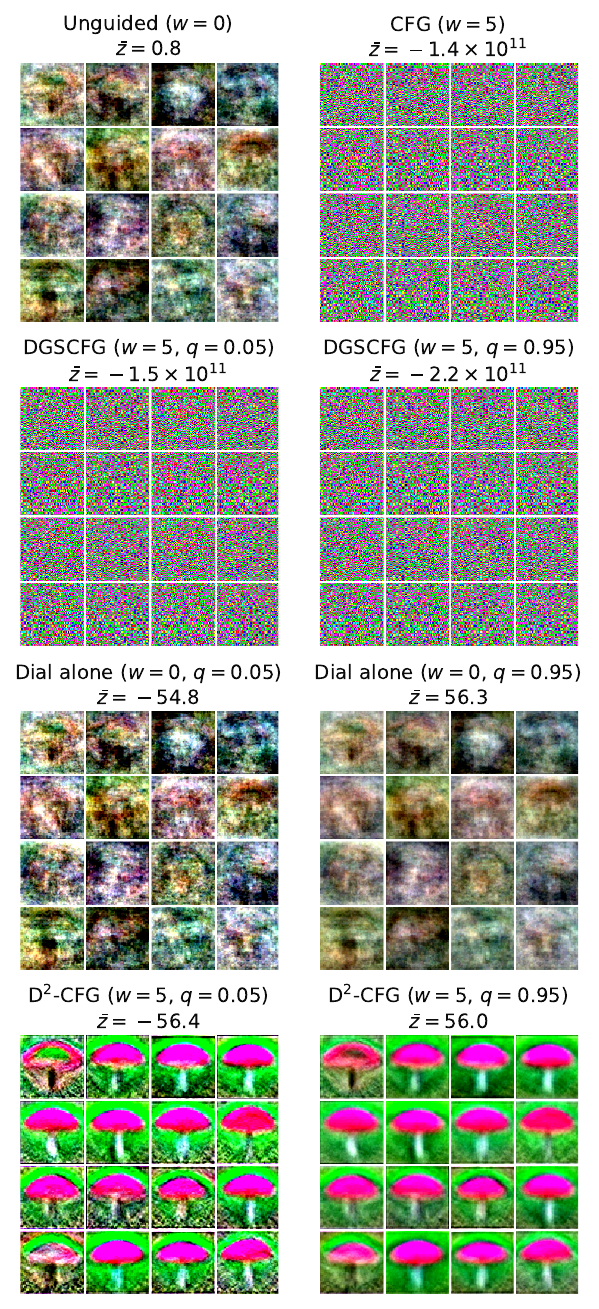}
        \caption{$w = 5$}
    \end{subfigure}
    \caption{{\textbf{Linear diffusion model for ImageNet $64\times 64$, class 947 (Appendix~\ref{sec:linear_model}).} Samples from the sampler of Section~\ref{sec:gaussian} at (a) $w = 2.5$ and (b) $w = 5$ ($\tilde{D} = 1{,}024$, $\gamma_2 = 0.4$, $N = 1{,}000$ DDIM steps, shared initial noise; pixel values clipped to $[-1, 1]$ for display). $\bar z$: mean standardized log-density over $256$ samples. The third row shows the dial alone ($w = 0$): $\text{D}^2$-CFG reaches the same density at both $w$ while adding class-specific content (Appendix~\ref{app:e2_specificity}), with smoother samples at high $q$ and more texture at low $q$; CFG and DGSCFG fall far below it at $w = 2.5$, and by about $10^{11}$ units at $w = 5$.}}
    \label{fig:mushroom}
\end{figure}

\paragraph{Numerical result.}
Fig.~\ref{fig:mushroom} shows samples from the linear diffusion model of this section for class 947 of ImageNet $64\times 64$~\citep{russakovsky2015imagenet}, with the per-class means and covariances of~\citet{li2026towards} and the sampler of Section~\ref{sec:gaussian} ($\gamma_2 = 0.4$, $N = 1{,}000$ steps, shared initial noise; Appendix~\ref{app:e1_details}). To make the dial visible, the figure uses $\tilde{D} = 1{,}024$, as on SD3.5 (Section~\ref{sec:sd}); Proposition~\ref{prop:gaussian_exact} holds for any $\tilde{D}$ for which the target is attainable: for example, with $D = 12{,}288$, $\tilde{D} = 1{,}024$, and $L = 4.88$, $q = 0.99$ requests a gain of about $6{,}170$ nats, more than the typical gap to the mode ($D/2 = 6{,}144$ nats), whereas $q = 0.95$, used here, is attainable. In a Gaussian model, the log-density is a function of the Mahalanobis radius: high $q$ moves samples inward, toward the class mean, which smooths them, whereas low $q$ moves them outward, which adds fine-scale texture. The dial alone, at $w = 0$ (third row), gives $\bar z = -54.8$ and $56.3$ for $q = 0.05$ and $0.95$, and $\text{D}^2$-CFG lands there at both guidance scales ($-55.5$ and $56.2$ at $w = 2.5$; $-56.4$ and $56.0$ at $w = 5$), with $6$--$8\times$ more high-frequency energy at $q = 0.05$ than at $q = 0.95$, as for the dial alone. In contrast, at $w = 2.5$, CFG and DGSCFG still produce class-specific samples, but far below the requested density ($\bar z$ between $-1.7 \times 10^4$ and $-9.0 \times 10^4$): the interference term of~\eqref{eq:interference-div} overrides the dial. At $w = 5$, they drift by about $10^{11}$ standard units ($\bar z \approx -10^{11}$), since the CFG term expands the directions along which the class is wider than the population (Appendix~\ref{app:e1_details}). Finally, the samples of $\text{D}^2$-CFG at $w = 5$ are saturated ($27$--$42\%$ of pixel values outside $[-1, 1]$): their density is preserved, but the guidance still moves them along the level set, toward directions of larger pixel variance.

\subsection{Exact-Likelihood Experiment: Details}
\label{app:e1_details}

\paragraph{Model.} We use classes 947 (mushroom, Fig.~\ref{fig:mushroom}), 0, 504, and 933 of ImageNet $64 \times 64$ and an unconditional Gaussian, with the means and covariances of~\citet{li2026towards}, estimated from $50{,}000$ images per class generated by a class-conditional EDM model~\citep{karras2022elucidating}; \citet{li2026towards} use generated rather than training images because ImageNet has too few training images per class to estimate a $12{,}288$-dimensional covariance accurately. Since the released covariance factors are stored in single precision and are not exactly orthonormal, we symmetrize each covariance and recompute its eigendecomposition in double precision (eigenvalues below $10^{-8}$ are set to $10^{-8}$), so that scores and log-densities are exact for the resulting Gaussians. Notably, for every class, $\bm{\Sigma}_u - \bm{\Sigma}_c$ is indefinite ($43$--$68\%$ of its eigenvalues are negative).

\paragraph{Sampler.} We use the variance-exploding parametrization $\bm{x}_\sigma = \bm{x}_0 + \sigma\bm{\epsilon}$ with the exact denoiser $\hat{\bm{x}}_0(\bm{x}, \sigma) = \bm{\mu} + \bm{U}\operatorname{diag}\big(\bm{S}/(\bm{S} + \sigma^2)\big)\bm{U}^\top(\bm{x} - \bm{\mu})$, and deterministic DDIM, i.e., Euler steps on the noise schedule of~\citet{karras2022elucidating} ($\sigma_{\max} = 80$, $\sigma_{\min} = 0.002$, $\rho = 7$). Initial states are drawn exactly from the conditional marginal at $\sigma_{\max}$ and shared across methods. The density factor uses $\tilde{D} = D$ ($\tilde{D} = 1{,}024$ in Fig.~\ref{fig:mushroom}) and is active where $\operatorname{logSNR} = -2\log\sigma \le 1$. Following Section~\ref{sec:conflation}, DGSCFG is $\eta_t(\bm{\epsilon}_c + w\Delta\bm{\epsilon})$, and DGSAPG is $\eta_t(\bm{\epsilon}_c + w\bm{g})$, where $\bm{g}$ removes a fraction $\gamma_2 = 0.4$ of the component of $\Delta\bm{\epsilon}$ along $\hat{\bm{x}}_0^c$.

\paragraph{Metric.} We measure density with the exact log-density of each final state $\bm{x}$ (at $\sigma_{\min}$) under the class marginal $\mathcal{N}(\bm{\mu}_c, \bm{\Omega})$, $\bm{\Omega} \coloneqq \bm{\Sigma}_c + \sigma_{\min}^2\mathbf{I}$:
\begin{equation}
\log p(\bm{x} \mid c) \;=\; -\tfrac{1}{2}\,r^2(\bm{x}) - \tfrac{1}{2}\log\det(2\pi\bm{\Omega}),
\qquad r^2(\bm{x}) \coloneqq (\bm{x} - \bm{\mu}_c)^\top\bm{\Omega}^{-1}(\bm{x} - \bm{\mu}_c).
\label{eq:e1_logp}
\end{equation}
For exact samples, the squared Mahalanobis radius $r^2$ is $\chi^2_D$-distributed, so the log-density has mean $-\frac{D}{2} - \frac{1}{2}\log\det(2\pi\bm{\Omega})$ and standard deviation $\sqrt{D/2}$ ($\approx 78$ nats for $D = 12{,}288$). We therefore standardize it,
\begin{equation}
z(\bm{x}) \;\coloneqq\; \frac{\log p(\bm{x} \mid c) - \mathbb{E}[\log p]}{\sqrt{D/2}} \;=\; -\frac{r^2(\bm{x}) - D}{\sqrt{2D}},
\label{eq:e1_z}
\end{equation}
so that exact samples have $z \approx \mathcal{N}(0, 1)$, larger $z$ means higher density, and one unit is the spread of the log-density of exact samples; integrating the ODE at $w = 0$ in closed form gives $z = 0.02 \pm 0.98$. The drift of a method is the change of $z$ caused by guidance,
\begin{equation}
\Delta z \;\coloneqq\; \frac{1}{n}\sum_{i=1}^{n}\Big(z\big(\bm{x}^{(i)}_{w}\big) - z\big(\bm{x}^{(i)}_{0}\big)\Big),
\label{eq:e1_dz}
\end{equation}
where $\bm{x}^{(i)}_{w}$ and $\bm{x}^{(i)}_{0}$ are the final states obtained from the same initial state $i$, with the same method, $q$, and number of steps $N$, at guidance weights $w$ and $0$, and $n$ is the number of samples. The pairing removes two effects that are not caused by guidance: the bias of the sampler at small $N$ ($z \approx 590/N$ at $w = 0$: $17.7$ at $N = 30$, $0.60$ at $N = 1{,}000$), and the shift set by the dial itself, which is the same at every $w$ ($2L\,\Phi^{-1}(q) = \mp 16.1$ units at $q = 0.05$ and $0.95$ for $\tilde{D} = D$; Proposition~\ref{prop:dial_law}). In continuous time, Proposition~\ref{prop:gaussian_exact} gives $\Delta z = 0$ for $\text{D}^2$-CFG at every $w$ and $\gamma_2$, so any nonzero value is discretization error; for DGSCFG and DGSAPG, $\Delta z$ also contains the interference term of~\eqref{eq:interference-div} and the leak~\eqref{eq:apg_leak}, respectively. For scale, $|\Delta z| = 1$ moves a typical sample from the median of the log-density of exact samples to about its $16$th or $84$th percentile, and $|\Delta z| = 10$ puts it far outside the range of exact samples. Fig.~\ref{fig:e1_drift} reports the median of $|\Delta z|$ over classes and $q$, with the min--max range as a band. Since the dial moves the realized quantile of the final sample close to $0$ or $1$, we report $z$ rather than a quantile.

\paragraph{Results.} We use $1{,}000$ samples per setting, the four classes above, $q \in \{0.05, 0.95\}$, and $N \in \{30, 100, 300, 1{,}000\}$ steps. For reference, the dial alone moves $z$ to $-15.4$ and $16.7$ at $q = 0.05$ and $0.95$, i.e., by $-16.0$ and $+16.1$ relative to the sampler bias of $0.60$ (predicted: $\mp 16.06$, Proposition~\ref{prop:dial_law}). At $N = 1{,}000$, the drift of $\text{D}^2$-CFG is $|\Delta z| \le 0.17$ at $w = 1$ and $\le 0.65$ at $w = 2.5$ (both $\gamma_2$), and it shrinks as $N$ grows; that of DGSCFG grows with $N$ toward its continuous-time value ($|\Delta z| = 24$--$180$ at $w = 1$), and DGSAPG tracks it. At $N = 30$, $\text{D}^2$-CFG still drifts, but $6$--$63\times$ less than DGSCFG at $w \le 2.5$.

\paragraph{Higher guidance.} Since the class is wider than the population along many directions, the CFG term expands the guided ODE along them, and the drift of DGSCFG grows quickly with $w$: at $w = 5$, it exceeds $10^8$ with $N = 1{,}000$. With $N = 30$ steps, the coarse discretization dominates at $w = 5$: $\text{D}^2$-CFG drifts by $500$--$7{,}000$ units and DGSCFG by $2 \times 10^4$--$10^6$. In contrast, the drift of $\text{D}^2$-CFG at $w = 5$ still vanishes with refinement, down to $|\Delta z| \le 1.5$ at $N = 1{,}000$ (Fig.~\ref{fig:e1_drift}, right).

\subsection{Guidance at Fixed Density: Class Specificity}
\label{app:e2_specificity}

Proposition~\ref{prop:gaussian_exact} states that, for Gaussian data, the final log-density of a sample does not depend on $w$, which raises the question of what $w$ still does. Let $\ell_t(\bm{x}) \coloneqq \log p_t(\bm{x} \mid c) - \log p_t(\bm{x})$ denote the implicit classifier that CFG sharpens, so that $\deps = -\sigma_t\nabla\ell_t$. The $\text{D}^2$-CFG update $w\bm{P}\deps$, with $\bm{P}$ the orthogonal projector onto $\mathcal{V}_2^\perp$, changes $\ell_t$ at first order with the same sign as the CFG update $w\deps$, since $\langle \bm{P}\deps, \deps\rangle = \|\bm{P}\deps\|^2 \ge 0$, while it leaves $\log p_t(\bm{x} \mid c)$ unchanged at first order. In other words, $w$ moves samples along the level set of the conditional density, toward regions that the unconditional model finds less likely.

We test this with the setup of Appendix~\ref{app:e1_details} ($N = 1{,}000$ steps, $\tilde{D} = D$, $500$ samples per setting, the same initial states for all methods), and measure the exact $\ell$ of the final samples (at $\sigma_{\min}$) and its change $\Delta\ell$ relative to $w = 0$, together with $\Delta z$. Our criteria, fixed before the runs, were that $\Delta\ell$ increases with $w$ for $\text{D}^2$-CFG in every class and at every $q$, with $|\Delta z| < 1$ at $w = 2.5$; both hold in all $12$ settings (four classes, three values of $q$). Table~\ref{tab:e2_specificity} reports the means over classes.

$\text{D}^2$-CFG raises $\ell$ at every $w$ while its density stays put ($|\Delta z| \le 0.65$ at $w = 2.5$ in every class; Table~\ref{tab:e2_specificity} shows class means). At $w = 0.5$, where the drift of CFG is still moderate ($\Delta z = -18$), $\text{D}^2$-CFG retains $64\%$ of the gain of CFG in $\ell$ ($q = 0.5$), with a density drift about $1{,}000$ times smaller. At larger $w$, the gains of CFG and DGSCFG are dominated by their density drift: at $w = 2.5$, their samples move so far from the target density that the posterior of the target class among the four classes drops from $1$ to $0$ for three of the four classes, whereas it stays at $1$ for $\text{D}^2$-CFG at every $w$. Since $\ell$ is a log-ratio in $D = 12{,}288$ dimensions, its absolute values are large; we therefore compare them across methods rather than interpret them in isolation. Fig.~\ref{fig:mushroom} shows the corresponding samples: at the same density as the dial alone, $\text{D}^2$-CFG adds class-specific content.

\subsection{Beyond Gaussian Data: Posterior Variance and Mode Changes}
\label{app:beyond_gaussian}

Proposition~\ref{prop:gaussian_exact} requires a Gaussian conditional. For general data, Proposition~\ref{prop:general_drift} (Section~\ref{sec:method}) shows that the remaining dependence of the final log-density on $w$ is exactly a posterior-variance term; here we prove it and test it in a non-Gaussian model with exact likelihoods.

\begin{proof}[Proof of Proposition~\ref{prop:general_drift}]
By Tweedie's formula, $\nabla\log p_t(\bm{x}) = (\alpha_t\mathbb{E}[\bm{x}_0 \mid \bm{x}_t = \bm{x}, \bm{c}] - \bm{x})/\sigma_t^2$, and by its second-order version~\citep{efron2011tweedie}, $\nabla_{\bm{x}}\mathbb{E}[\bm{x}_0 \mid \bm{x}_t = \bm{x}, \bm{c}] = (\alpha_t/\sigma_t^2)\operatorname{Cov}[\bm{x}_0 \mid \bm{x}_t = \bm{x}, \bm{c}]$, so $\Delta\log p_t = \alpha_t^2 V_t/\sigma_t^4 - D/\sigma_t^2$. Since $\bm{u}_t = -\frac{1}{2}\beta(t)(\bm{x}_t + \nabla\log p_t)$, we have $-\operatorname{div}\bm{u}_t = \frac{1}{2}\beta(t)(D + \Delta\log p_t)$, which, with $\alpha_t^2 + \sigma_t^2 = 1$, gives the first term of~\eqref{eq:general_rate}; the forcing is $R_{\mathrm{target}}(\eta_t)$, exactly as in the proof of Proposition~\ref{prop:gaussian_exact}. Since $R_{\mathrm{target}}$ depends only on $t$ and $q$, it cancels in the difference, and since sampling integrates backward in time, we obtain~\eqref{eq:general_drift}. For DGSCFG, the forcing is $R_{\mathrm{target}}(\eta_t) + \eta_t R(\bm{x}_t, t; w)$ (Section~\ref{sec:conflation}).
\end{proof}

The posterior-covariance form of the Laplacian used in this proof also underlies Lemma~B.1 and Proposition~A.1 of~\citet{esmati2026probability}, where it is applied to the divergence of the guidance residual rather than to the conditional posterior variance along the guided path.

Equivalently, $V_t = (\sigma_t^2/\alpha_t)\operatorname{tr}\nabla\hat{\bm{x}}_0^c$, the trace of the Jacobian of the denoiser. In other words, $\text{D}^2$-CFG removes the forcing, and what remains is the change in posterior uncertainty that guidance causes along the trajectory: the more uncertain the denoiser along the guided path, the lower the final log-density. For a Gaussian conditional, $V_t$ does not depend on $\bm{x}_t$, which recovers Proposition~\ref{prop:gaussian_exact}. For a Gaussian mixture $\sum_k \pi_k\mathcal{N}(\bm{\mu}_k, \bm{\Sigma}_k)$, with responsibilities $r_k(\bm{x})$ and component posterior means $\bm{m}_k(\bm{x})$,
\begin{equation}
V_t(\bm{x}) \;=\; \sum_k r_k(\bm{x})\big(\operatorname{tr}\bm{C}_k(t) + \|\bm{m}_k(\bm{x})\|^2\big) - \Big\|\sum_k r_k(\bm{x})\,\bm{m}_k(\bm{x})\Big\|^2,
\end{equation}
where the component posterior covariances $\bm{C}_k(t)$ do not depend on $\bm{x}$. Hence, where the responsibilities are one-hot ($r_k \approx 1$), $V_t = \operatorname{tr}\bm{C}_k(t)$ is constant, and $V_t$ varies only where they are mixed or switch; the remaining drift therefore arises where the mode of the sample is ambiguous or changes along the trajectory.

\paragraph{Experiment.} We test~\eqref{eq:general_drift} with the setup of Appendix~\ref{app:e1_details} ($500$ samples per setting, $w \in \{1, 2.5\}$, $q \in \{0.05, 0.95\}$), with criteria fixed before the runs; in the variance-exploding parametrization used there, \eqref{eq:general_drift} reads $-\int_{\sigma_{\min}}^{\sigma_{\max}} (V^w_\sigma - V^0_\sigma)/\sigma^3\,d\sigma$, which we evaluate along the sampled trajectories. In the first model, the conditional is a single class Gaussian and the unconditional is the equal-weight mixture of the four class Gaussians, which is not Gaussian. As predicted by Proposition~\ref{prop:gaussian_exact}, the drift of $\text{D}^2$-CFG vanishes as the number of steps grows, down to $|\Delta z| \le 1.1 \times 10^{-4}$ at $N = 1{,}000$ for all four classes; that of DGSCFG is small as well (at most $0.04$), since the unconditional mixture contains the class and guidance is weak at low noise. In the second model, the conditional is the four-class mixture and the unconditional is the Gaussian of Appendix~\ref{app:e1_details}; since~\eqref{eq:general_drift} holds for any unconditional model, this pairing is a stress test of the identity rather than a realistic model. Here, the prediction of~\eqref{eq:general_drift} matches the measured drift of DGSCFG within $2.5\%$ at $N = 1{,}000$ ($\Delta z$ between $-80$ and $-2.9 \times 10^4$), and that of $\text{D}^2$-CFG with a per-sample correlation of $1.000$. For $\text{D}^2$-CFG, however, the preregistered tolerance ($10\%$, or $0.1$ standard units) was met in only two of four settings at $N = 1{,}000$; in the other two, the gap was $0.14$ and $0.60$ units. In additional runs, decided after this result, the gap shrinks as $1/N$ in all four settings and meets the tolerance at $N = 10{,}000$ ($\le 0.061$ units), so it is discretization error.

Table~\ref{tab:mixture_modes} shows where the remaining drift of $\text{D}^2$-CFG comes from. Samples that end in the same mixture component as at $w = 0$ keep their log-density ($|\Delta z| \le 0.06$), whereas the $24$--$43\%$ of samples that guidance moves to another component change it by the difference between components (standard deviation $22$--$33$ units). On average, the drift of $\text{D}^2$-CFG is $1$--$9\%$ of that of DGSCFG at $w = 1$ and at most $0.05\%$ at $w = 2.5$. In other words, for a multimodal conditional, $q$ sets the density within each mode, and guidance that moves a sample to another mode, i.e., a semantic change, also changes its density. Since text-to-image conditionals are multimodal, we expect the same behavior there; note, however, that we do not measure $V_t$ on text-to-image models.

\begin{table}[H]
\centering
\caption{{\textbf{Remaining drift of $\text{D}^2$-CFG for a mixture conditional} (four-class Gaussian mixture; $N = 10{,}000$; $500$ samples; $w = \tilde{w} - 1$). $\Delta z$: change of the log-density relative to $w = 0$, in standard units ($\sqrt{D/2}$ nats), mean $\pm$ standard deviation over samples; the prediction is~\eqref{eq:general_drift} along the sampled trajectories. ``Switched'': samples whose most likely component at $\sigma_{\min}$ differs from that at $w = 0$.}}
\label{tab:mixture_modes}
\begin{tabular}{cccccc}
\toprule
$q$ & $w$ & All: $\Delta z$ (predicted) & Switched & Switched: $\Delta z$ & Stayed: $\Delta z$ \\
\midrule
$0.05$ & $1$ & $+0.99$ ($+1.01$) & $24\%$ & $+4.2 \pm 32.9$ & $-0.01 \pm 0.02$ \\
$0.05$ & $2.5$ & $-0.32$ ($-0.26$) & $37\%$ & $-0.8 \pm 31.3$ & $-0.06 \pm 0.02$ \\
$0.95$ & $1$ & $-6.83$ ($-6.82$) & $27\%$ & $-25.1 \pm 22.7$ & $-0.01 \pm 0.03$ \\
$0.95$ & $2.5$ & $-10.09$ ($-10.04$) & $43\%$ & $-23.3 \pm 22.0$ & $-0.03 \pm 0.02$ \\
\bottomrule
\end{tabular}
\end{table}

\subsection{Comparison with AdaMaG}
\label{app:adamag_linear}

AdaMaG~\citep[Algorithm~2]{esmati2026probability} guides a flow-matching model with $\tilde{\bm{v}} = \bm{v}_u + \beta\Delta\bm{v}_\parallel + \omega(t)\Delta\bm{v}_\perp$, where $\Delta\bm{v} = \bm{v}_c - \bm{v}_u$ is split along the conditional noise-endpoint estimate $\hat{\bm{x}}_{\mathrm{noise}}^c$ (Appendix~\ref{app:flow_matching}), and $\omega(t) = \max\{\omega_{\min}, (w + 1)(1 - t)^{\gamma}\}$ decays toward the data end ($t = 1$). Since $\Delta\bm{v}$ is proportional to $\deps$ and $\hat{\bm{x}}_{\mathrm{noise}}^c$ to $\epsc$, this update is, in terms of noise predictions,
\begin{equation}
\bm{\epsilon}_{\mathrm{AdaMaG}} = \epsc + (\beta - 1)\deps_\parallel + \big(\omega(t) - 1\big)\deps_\perp,
\label{eq:adamag_eps}
\end{equation}
with $\deps_\parallel$ the component of $\deps$ along $\epsc$. By the proof of Proposition~\ref{prop:gaussian_exact}, only the term $(\beta - 1)\deps_\parallel$ forces the density. For a Gaussian conditional, AdaMaG with $\beta = 1$ is therefore density-neutral for any schedule, and with $\omega \equiv w + 1$ it coincides with $\text{D}^2$-CFG at $\gamma_2 = 0$ and $q = 0.5$ (Appendix~\ref{app:gamma_sweep}). For $\beta \neq 1$, the forcing depends on $\bm{x}_t$, so the final density depends on the whole trajectory, including $\omega(t)$. We follow Algorithm~2 of the published version; the first preprint version parameterizes $\beta$ differently.

\paragraph{Setup.} We implement Algorithm~2 literally, with the decomposition over the whole state (Appendix~\ref{app:adamag_compare}), in flow-matching coordinates ($1 - t = \sigma/(1 + \sigma)$, $\bm{x}_t = \bm{x}_\sigma/(1 + \sigma)$), with the sampler of Appendix~\ref{app:e1_details} and AdaMaG's $\gamma = 4$. Its published floor, $\omega_{\min} = 4$, exceeds $w + 1$ at our scales, so we use two floors: $\omega_{\min} = 1 + w/2$, which keeps the ratio $(\omega_{\min} - 1)/w = 1/2$ of its SD3 setting ($\omega_{\min} = 4$ at $w + 1 = 7$), and $\omega_{\min} = 1$, i.e., no floor. We use the four classes of Appendix~\ref{app:e1_details}, $500$ new initial states per class, $q = 0.5$ (no dial), and $N \in \{30, 100, 1{,}000\}$. We fixed the criteria before each run; the runs with the scaled floor, with a constant schedule, and on the initial states and settings of Fig.~\ref{fig:e1_drift} ($1{,}000$ states per class, $w \in \{1, 2.5, 5\}$, $N \in \{30, 100, 300, 1{,}000\}$) were added after the first runs, with $\omega_{\min} = 1$.

\paragraph{Results.} All criteria hold in every class (Table~\ref{tab:adamag_linear}). First, AdaMaG with $\beta = 1$ and $\omega \equiv w + 1$ matches $\text{D}^2$-CFG ($\gamma_2 = 0$) to a relative difference below $3 \times 10^{-13}$ in the final states, which checks the equivalence of Appendix~\ref{app:gamma_sweep} numerically. Second, AdaMaG with $\beta = 1$ is density-neutral with either floor: $|\Delta z| \le 0.003$ with $\omega_{\min} = 1$, and $|\Delta z| \le 0.21$ with the scaled floor, a discretization error that shrinks as $1/N$, as for $\text{D}^2$-CFG. Third, its default, $\beta = 0.1$, shifts the density at every $w$, and the shift does not shrink as $N$ grows, so it is not discretization error. Its size depends on the schedule, through the trajectory: at $N = 1{,}000$, $\Delta z = +25$, $+4$, $-28$, and $+12$ in the four classes with $\omega_{\min} = 1$; $+3$ to $+37$ with the scaled floor; and $+18$ to $+40$ with a constant schedule. On the initial states of Fig.~\ref{fig:e1_drift}, the shifts are the same, up to $+40$ at $w = 5$. Two further observations follow. With $\omega_{\min} = 1$, the schedule leaves guidance active only at high noise ($\sigma \gtrsim 2.7$ at $w = 2.5$), where it barely changes the class specificity; with the scaled floor, guidance stays active throughout sampling. At a fixed schedule, the score-parallel term, whose direct effect is a density forcing, also lowers the class specificity: with the scaled floor, AdaMaG retains $44$--$57\%$ of the specificity gain of $\text{D}^2$-CFG ($\gamma_2 = 0$) with $\beta = 1$, but only $16$--$17\%$ with $\beta = 0.1$. Finally, $\gamma_2$, which AdaMaG does not have, controls the amplitude without changing the density or the specificity: from $\gamma_2 = 0$ to $1$, the RMS of the final state drops from $0.91$ to $0.53$ (unguided: $0.55$), and the fraction of pixel values outside $[-1, 1]$ from $26\%$ to $6.5\%$, while $\Delta z$ and $\Delta\ell$ barely change.

\begin{table}[H]
\centering
\caption{{\textbf{AdaMaG in the linear diffusion model} ($w = 2.5$, $N = 1{,}000$, $q = 0.5$, $500$ samples per class). $\Delta z$: range over the four classes of the mean change of the standardized log-density relative to $w = 0$; $\Delta\ell$: mean change of the implicit classifier, in $10^3$ nats; RMS and fraction of pixel values outside $[-1, 1]$ of the final state (unguided: $0.55$ and $7.3\%$). $\beta = 0.1$ is AdaMaG's default; $\omega_{\min} = 1 + w/2$ scales its published floor to our guidance scales. $^\dagger$Added after the first runs (criteria also fixed in advance).}}
\label{tab:adamag_linear}
\begin{tabular}{@{}lcccc@{}}
\toprule
\textbf{Method} & $\Delta z$ & $\Delta\ell$ & \textbf{RMS} & $|x| > 1$ \\
\midrule
Standard CFG & $-5.2 \times 10^4$ to $-2.6 \times 10^3$ & $6.3 \times 10^4$ & $0.99$ & $30.0\%$ \\
$\text{D}^2$-CFG ($\gamma_2 = 0$) $=$ AdaMaG ($\beta = 1$, $\omega \equiv w + 1$) & $-0.55$ to $-0.41$ & $33.9$ & $0.91$ & $26.2\%$ \\
$\text{D}^2$-CFG ($\gamma_2 = 0.4$) & $-0.54$ to $-0.41$ & $34.1$ & $0.75$ & $17.5\%$ \\
$\text{D}^2$-CFG ($\gamma_2 = 1$) & $-0.54$ to $-0.42$ & $34.9$ & $0.53$ & $6.5\%$ \\
AdaMaG ($\beta = 1$, $\omega_{\min} = 1$) & $-3 \times 10^{-4}$ to $-5 \times 10^{-5}$ & $0.03$ & $0.63$ & $11.7\%$ \\
AdaMaG ($\beta = 1$, $\omega_{\min} = 1 + w/2$)$^\dagger$ & $-0.21$ to $-0.15$ & $19.4$ & $0.68$ & $14.8\%$ \\
AdaMaG ($\beta = 0.1$, $\omega_{\min} = 1$) & $-28.3$ to $+25.3$ & $-1.1$ & $0.63$ & $11.7\%$ \\
AdaMaG ($\beta = 0.1$, $\omega_{\min} = 1 + w/2$)$^\dagger$ & $+22.1$ to $+36.5$ & $5.4$ & $0.68$ & $14.6\%$ \\
AdaMaG ($\beta = 0.1$, $\omega \equiv w + 1$)$^\dagger$ & $+31.8$ to $+39.8$ & $7.9$ & $0.90$ & $25.6\%$ \\
\bottomrule
\end{tabular}
\end{table}

\section{Flow Matching Formulation of \texorpdfstring{$\text{D}^2$}{D2}-CFG}
\label{app:flow_matching}

In this section, we give the continuous-time formulation and the algorithm of $\text{D}^2$-CFG for flow matching~\citep{lipmanflow, albergo2023stochastic}, as used in models such as Stable Diffusion 3.5. Throughout, we use the flow-matching time convention, with $t = 0$ at noise and $t = 1$ at data, and write $\bm{x}_{\mathrm{noise}}$ and $\bm{x}_{\mathrm{data}}$ for the two endpoints, so that their estimates $\hat{\bm{x}}_{\mathrm{noise}}$ and $\hat{\bm{x}}_{\mathrm{data}}$ do not clash with the clean estimate $\hat{\bm{x}}_0^c$ of the main text.

\subsection{Background and Dual Endpoint Decomposition}
Flow matching and stochastic interpolants define a family of continuous-time processes that interpolate between a source distribution $p_0 = \mathcal{N}(\bm{0}, \bm{I})$ and the data distribution $p_1 = p_{\text{data}}$,
\begin{equation}
\bm{x}_t \;=\; \alpha_t\,\bm{x}_{\mathrm{noise}} \;+\; \beta_t\,\bm{x}_{\mathrm{data}}, \qquad t \in [0, 1],
\label{eq:stochastic_interpolant}
\end{equation}
with boundary conditions $\alpha_0 = 1, \alpha_1 = 0$ and $\beta_0 = 0, \beta_1 = 1$. A common choice is the linear interpolant $\alpha_t = 1 - t$ and $\beta_t = t$,
\begin{equation}
\bm{x}_t \;=\; (1 - t)\,\bm{x}_{\mathrm{noise}} \;+\; t\,\bm{x}_{\mathrm{data}},
\label{eq:linear_interpolant}
\end{equation}
under which a neural network $\bm{v}_\theta(\bm{x}_t, \bm{c}, t)$ is trained to predict the conditional velocity field $\bm{v}_c(\bm{x}_t, t) \approx \mathbb{E}[\bm{x}_{\mathrm{data}} - \bm{x}_{\mathrm{noise}} \mid \bm{x}_t, \bm{c}]$, which defines the deterministic probability-flow ODE $\dot{\bm{x}}_t = \bm{v}_c(\bm{x}_t, t)$. Inverting~\eqref{eq:linear_interpolant} yields exact instantaneous estimates of the data endpoint $\hat{\bm{x}}_{\mathrm{data}}^c$ and the noise endpoint $\hat{\bm{x}}_{\mathrm{noise}}^c$:
\begin{equation}
\hat{\bm{x}}_{\mathrm{data}}^c(\bm{x}_t, t) \;=\; \bm{x}_t \;+\; (1 - t)\,\bm{v}_c(\bm{x}_t, t), \qquad
\hat{\bm{x}}_{\mathrm{noise}}^c(\bm{x}_t, t) \;=\; \bm{x}_t \;-\; t\,\bm{v}_c(\bm{x}_t, t).
\label{eq:fm_dual_endpoints}
\end{equation}
Given the unconditional velocity $\bm{v}_u(\bm{x}_t, t) = \bm{v}_\theta(\bm{x}_t, \emptyset, t)$, the guidance difference $\Delta\bm{v} = \bm{v}_c - \bm{v}_u$ perturbs both endpoints linearly, via $\Delta\hat{\bm{x}}_{\mathrm{data}} = (1 - t)\Delta\bm{v}$ and $\Delta\hat{\bm{x}}_{\mathrm{noise}} = -t\Delta\bm{v}$.

\subsection{Joint 2-Plane Orthonormal Projection}
As in Section~\ref{sec:method}, we build an orthonormal basis $\{\hat{\bm{e}}_1, \hat{\bm{e}}_2\}$ of the plane $\mathcal{V}_2 = \operatorname{span}\{\hat{\bm{x}}_{\mathrm{noise}}^c, \hat{\bm{x}}_{\mathrm{data}}^c\}$ via Gram--Schmidt, orthogonalizing first the noise endpoint $\hat{\bm{x}}_{\mathrm{noise}}^c$ (the analogue of $\epsc$) and then the data endpoint $\hat{\bm{x}}_{\mathrm{data}}^c$ (the analogue of the clean estimate):
\begin{equation}
\hat{\bm{e}}_1 \;=\; \frac{\hat{\bm{x}}_{\mathrm{noise}}^c}{\|\hat{\bm{x}}_{\mathrm{noise}}^c\|}, \qquad
\tilde{\bm{e}}_2 \;=\; \hat{\bm{x}}_{\mathrm{data}}^c \;-\; \langle \hat{\bm{x}}_{\mathrm{data}}^c,\, \hat{\bm{e}}_1\rangle\,\hat{\bm{e}}_1, \qquad
\hat{\bm{e}}_2 \;=\; \frac{\tilde{\bm{e}}_2}{\|\tilde{\bm{e}}_2\|}.
\end{equation}
Projecting the velocity guidance difference $\Delta\bm{v}$ onto $\mathcal{V}_2^\perp$ then yields
\begin{equation}
\Delta\bm{v}_\perp \;=\; \Delta\bm{v} \;-\;\langle \Delta\bm{v},\, \hat{\bm{e}}_1\rangle\,\hat{\bm{e}}_1 \;-\; \gamma_2\,\langle \Delta\bm{v},\, \hat{\bm{e}}_2\rangle\,\hat{\bm{e}}_2,
\label{eq:fm_dperp}
\end{equation}
where removing the component along $\hat{\bm{e}}_1$ eliminates the density forcing in noise space, while $\gamma_2 \in [0, 1]$ controls the amplitude reduction along $\hat{\bm{e}}_2$.

\subsection{Dual Endpoint Guidance and Velocity Synthesis}
In standard CFG and DGSCFG, the coupled velocity $\bm{v}_{\text{CFG}} = \bm{v}_c + w\Delta\bm{v}$ perturbs $\hat{\bm{x}}_{\mathrm{data}}$ and $\hat{\bm{x}}_{\mathrm{noise}}$ together, so any global scalar rescaling also dampens the conditional field $\bm{v}_c$. In contrast, perturbing the velocity orthogonally, via $w\Delta\bm{v}_\perp \in \mathcal{V}_2^\perp$, shifts each endpoint separately: $\hat{\bm{x}}_{\mathrm{data}}^{\text{raw}} = \hat{\bm{x}}_{\mathrm{data}}^c + (1 - t)w\Delta\bm{v}_\perp$ and $\hat{\bm{x}}_{\mathrm{noise}}^{\text{raw}} = \hat{\bm{x}}_{\mathrm{noise}}^c - tw\Delta\bm{v}_\perp$. Since $\Delta\bm{v}_\perp$ is orthogonal to $\hat{\bm{x}}_{\mathrm{noise}}^c$ by construction, and to $\hat{\bm{x}}_{\mathrm{data}}^c$ when $\gamma_2 = 1$, each endpoint norm grows by Pythagoras, the flow-matching analogue of~\eqref{eq:norm_growth} with $(\sigma_t/\alpha_t)^2$ replaced by $(1-t)^2$ and $t^2$ (for $\gamma_2 < 1$ the first identity holds up to a residual cross term $2(1-t)w\langle \hat{\bm{x}}_{\mathrm{data}}^c, \Delta\bm{v}_\perp\rangle$ that vanishes as $\gamma_2 \to 1$):
\begin{equation}
\|\hat{\bm{x}}_{\mathrm{data}}^{\text{raw}}\|^2 \;=\; \|\hat{\bm{x}}_{\mathrm{data}}^c\|^2 + (1 - t)^2 w^2\|\Delta\bm{v}_\perp\|^2, \qquad
\|\hat{\bm{x}}_{\mathrm{noise}}^{\text{raw}}\|^2 \;=\; \|\hat{\bm{x}}_{\mathrm{noise}}^c\|^2 + t^2 w^2\|\Delta\bm{v}_\perp\|^2 .
\label{eq:pythagoras_endpoints}
\end{equation}
$\text{D}^2$-CFG therefore regulates the two endpoints separately before synthesizing the guided velocity:
\begin{enumerate}
    \item \textbf{Clean data energy normalization (spherical retraction):} Retracting $\hat{\bm{x}}_{\mathrm{data}}^{\text{raw}}$ onto the sphere of radius $\|\hat{\bm{x}}_{\mathrm{data}}^c\|$ removes the $(1 - t)^2 w^2\|\Delta\bm{v}_\perp\|^2$ norm growth, which otherwise leads to color clipping after decoding:
    \begin{equation}
    \hat{\bm{x}}_{\mathrm{data}}^{\text{guided}} \;=\; \hat{\bm{x}}_{\mathrm{data}}^{\text{raw}} \cdot \frac{\|\hat{\bm{x}}_{\mathrm{data}}^c\|}{\|\hat{\bm{x}}_{\mathrm{data}}^{\text{raw}}\|}.
    \label{eq:fm_x1_guided}
    \end{equation}
    This is the metric-projection retraction onto the sphere of radius $\|\hat{\bm{x}}_{\mathrm{data}}^c\|$~\citep{absil2008optimization}: for $\gamma_2 = 1$, the update is tangent to the sphere at $\hat{\bm{x}}_{\mathrm{data}}^c$, and~\eqref{eq:retraction_inplane} is its second-order expansion.
    \item \textbf{Source noise density regulation:} Rescaling $\hat{\bm{x}}_{\mathrm{noise}}^{\text{raw}}$ to the target density radius $\eta_t(q)\|\hat{\bm{x}}_{\mathrm{noise}}^c\|$, with $\eta_t(q)$ from~\eqref{eq:calibrated_eta} active during the structural phase $\operatorname{logSNR}(t) \le 1$ and equal to $1$ otherwise (as in the diffusion case), regulates the trajectory density according to the quantile $q \in (0, 1)$:
    \begin{equation}
    \hat{\bm{x}}_{\mathrm{noise}}^{\text{guided}} \;=\; \hat{\bm{x}}_{\mathrm{noise}}^{\text{raw}} \cdot \frac{\eta_t(q)\,\|\hat{\bm{x}}_{\mathrm{noise}}^c\|}{\|\hat{\bm{x}}_{\mathrm{noise}}^{\text{raw}}\|}.
    \label{eq:fm_x0_guided}
    \end{equation}
\end{enumerate}
The guided velocity integrated by the ODE solver is then synthesized directly from the regulated endpoints:
\begin{equation}
\boxed{\;
\bm{v}_{\text{D}^2}(\bm{x}_t, t) \;=\; \hat{\bm{x}}_{\mathrm{data}}^{\text{guided}}(\bm{x}_t, t) \;-\; \hat{\bm{x}}_{\mathrm{noise}}^{\text{guided}}(\bm{x}_t, t)
\;}
\label{eq:fm_final_vd2}
\end{equation}
Algorithm~\ref{alg:d2cfg_fm} summarizes the resulting sampler; it mirrors Algorithm~\ref{alg:d2cfg}, with the two endpoint retractions added. Unlike CFG-Rescale~\citep{lin2024common}, which matches the standard deviation of the guided noise prediction to that of the conditional one and blends the result with the unrescaled prediction, the retraction resets the norms of both endpoints to targets that include $\eta_t(q)$, removes exactly the quadratic term in~\eqref{eq:pythagoras_endpoints}, and uses no blending.

\paragraph{Which ingredient does what on SD3.5.}
Table~\ref{tab:sd35_retraction_ladder} separates the retraction from the projection on Pick-a-Pic ($q = 0.30$). Without retraction, every variant saturates at $w = 15$ (saturation $\ge 56\%$, ImageReward $\le 0.66$), regardless of whether the score or amplitude projections are active, as predicted by the quadratic term in~\eqref{eq:norm_growth}, which does not depend on the basis. The retraction alone lifts standard CFG to $\text{ImageReward} = 1.12$; adding the density factor, the amplitude projection ($\gamma_2 = 0.6$), and the score projection then improves ImageReward at every step, and the full method is best on all four metrics at both scales with baselines ($w = 10$ and $15$; single seed). 

\begin{table}[H]
\centering
\caption{{\textbf{Retraction and projection ablation on SD3.5 (Pick-a-Pic 5k, $q = 0.30$).} ``Flat'' denotes Euler steps without spherical retraction; baseline rows are reported at $w = 10$ and $15$. Without retraction, all variants saturate at high guidance; with it, each added ingredient improves ImageReward, and the full method is best on all four metrics (single seed). \textbf{Best} per guidance scale. Guidance scales follow $w = \tilde{w} - 1$ (Section~\ref{sec:cfg}). IR: ImageReward.}}
\label{tab:sd35_retraction_ladder}
\begin{tabular}{clccc|cccc}
\toprule
$\bm{w}$ & \textbf{Variant} & $\gamma_2$ & \textbf{Proj.} & \textbf{Retr.} & \textbf{IR} $\uparrow$ & \textbf{CLIP} $\uparrow$ & \textbf{IQA} $\uparrow$ & \textbf{Sat.\ \%} $\downarrow$ \\
\midrule
\multirow{2}{*}{$4.5$}
 & $\text{D}^2\text{-CFG}$ (Flat) & $0.6$ & \cmark & \xmark & $1.01$ & $28.39$ & $89.01$ & $44.9$ \\
 & $\text{D}^2\text{-CFG}$ (Ours) & $0.6$ & \cmark & \cmark & $\mathbf{1.04}$ & $\mathbf{28.40}$ & $\mathbf{89.07}$ & $\mathbf{41.7}$ \\
\midrule
\multirow{2}{*}{$7.5$}
 & $\text{D}^2\text{-CFG}$ (Flat) & $0.6$ & \cmark & \xmark & $1.05$ & $28.36$ & $89.92$ & $50.4$ \\
 & $\text{D}^2\text{-CFG}$ (Ours) & $0.6$ & \cmark & \cmark & $\mathbf{1.15}$ & $\mathbf{28.64}$ & $\mathbf{91.00}$ & $\mathbf{42.9}$ \\
\midrule
\multirow{7}{*}{$10.0$}
 & Standard CFG (Flat) & $0$ & \xmark & \xmark & $0.96$ & $28.12$ & $88.41$ & $53.4$ \\
 & DGSAPG (Flat) & $0.6$ & \xmark & \xmark & $1.02$ & $28.38$ & $89.52$ & $51.8$ \\
 & $\text{D}^2\text{-CFG}$ (Flat) & $0.6$ & \cmark & \xmark & $1.01$ & $28.21$ & $88.99$ & $55.1$ \\
 \cmidrule(lr){2-9}
 & Standard CFG + Retraction & $0$ & \xmark & \cmark & $1.13$ & $28.66$ & $91.11$ & $44.1$ \\
 & DGSCFG + Retraction & $0$ & \xmark & \cmark & $1.14$ & $28.65$ & $91.14$ & $44.3$ \\
 & DGSAPG + Retraction & $0.6$ & \xmark & \cmark & $1.16$ & $28.65$ & $91.16$ & $43.7$ \\
 & $\text{D}^2\text{-CFG}$ (Ours) & $0.6$ & \cmark & \cmark & $\mathbf{1.18}$ & $\mathbf{28.67}$ & $\mathbf{91.30}$ & $\mathbf{43.5}$ \\
\midrule
\multirow{7}{*}{$15.0$}
 & Standard CFG (Flat) & $0$ & \xmark & \xmark & $0.51$ & $26.97$ & $80.61$ & $56.4$ \\
 & DGSAPG (Flat) & $0.6$ & \xmark & \xmark & $0.66$ & $27.28$ & $82.25$ & $59.7$ \\
 & $\text{D}^2\text{-CFG}$ (Flat) & $0.6$ & \cmark & \xmark & $0.66$ & $27.19$ & $81.97$ & $59.6$ \\
 \cmidrule(lr){2-9}
 & Standard CFG + Retraction & $0$ & \xmark & \cmark & $1.12$ & $28.47$ & $90.84$ & $45.9$ \\
 & DGSCFG + Retraction & $0$ & \xmark & \cmark & $1.13$ & $28.52$ & $90.88$ & $46.2$ \\
 & DGSAPG + Retraction & $0.6$ & \xmark & \cmark & $1.16$ & $28.65$ & $90.65$ & $45.7$ \\
 & $\text{D}^2\text{-CFG}$ (Ours) & $0.6$ & \cmark & \cmark & $\mathbf{1.17}$ & $\mathbf{28.68}$ & $\mathbf{91.38}$ & $\mathbf{44.4}$ \\
\bottomrule
\end{tabular}%

\end{table}

\begin{algorithm}[H]
\caption{$\text{D}^2$-CFG Sampling for Flow Matching (Euler ODE; $t$ runs from noise $t=0$ to data $t=1$)}
\label{alg:d2cfg_fm}
\begin{algorithmic}[1]
\REQUIRE Conditional and unconditional velocity networks $\bm{v}_\theta(\cdot, t, c)$, $\bm{v}_\theta(\cdot, t, \varnothing)$; time grid $0 = t_0 < \dots < t_K = 1$; guidance scale $w \ge 0$; density quantile $q \in (0, 1)$; effective dimension $\tilde{D}$ ($1{,}024$ for SD3.5); amplitude-projection weight $\gamma_2 \in [0, 1]$.
\STATE Initialize $\bm{x}_{t_0} \sim \mathcal{N}(\bm{0}, \bm{I})$.
\FOR{$k = 0$ \textbf{to} $K-1$}
    \STATE $\bm{v}_c \leftarrow \bm{v}_\theta(\bm{x}_{t_k}, t_k, c), \quad \bm{v}_u \leftarrow \bm{v}_\theta(\bm{x}_{t_k}, t_k, \varnothing), \quad \Delta\bm{v} \leftarrow \bm{v}_c - \bm{v}_u$
    \STATE Endpoints: $\hat{\bm{x}}_{\mathrm{data}}^c \leftarrow \bm{x}_{t_k} + (1 - t_k)\bm{v}_c, \quad \hat{\bm{x}}_{\mathrm{noise}}^c \leftarrow \bm{x}_{t_k} - t_k\bm{v}_c$
    \STATE Gram--Schmidt (noise endpoint first): $\hat{\bm{e}}_1 \leftarrow \frac{\hat{\bm{x}}_{\mathrm{noise}}^c}{\|\hat{\bm{x}}_{\mathrm{noise}}^c\|}, \quad \tilde{\bm{e}}_2 \leftarrow \hat{\bm{x}}_{\mathrm{data}}^c - \langle \hat{\bm{x}}_{\mathrm{data}}^c, \hat{\bm{e}}_1\rangle\hat{\bm{e}}_1, \quad \hat{\bm{e}}_2 \leftarrow \frac{\tilde{\bm{e}}_2}{\|\tilde{\bm{e}}_2\|}$
    \STATE Project: $\Delta\bm{v}_\perp \leftarrow \Delta\bm{v} - \langle \Delta\bm{v}, \hat{\bm{e}}_1\rangle\hat{\bm{e}}_1 - \gamma_2\langle \Delta\bm{v}, \hat{\bm{e}}_2\rangle\hat{\bm{e}}_2$
    \STATE Guided endpoints: $\hat{\bm{x}}_{\mathrm{data}}^{\text{raw}} \leftarrow \hat{\bm{x}}_{\mathrm{data}}^c + (1 - t_k)w\Delta\bm{v}_\perp, \quad \hat{\bm{x}}_{\mathrm{noise}}^{\text{raw}} \leftarrow \hat{\bm{x}}_{\mathrm{noise}}^c - t_k w\Delta\bm{v}_\perp$
    \STATE Density factor: $\eta \leftarrow 1 + \frac{D\sqrt{2/\tilde{D}}\,\Phi^{-1}(q)}{\|\hat{\bm{x}}_{\mathrm{noise}}^c\|^2}$ if $\operatorname{logSNR}(t_k) \le 1$, else $\eta \leftarrow 1$
    \STATE Retract: $\hat{\bm{x}}_{\mathrm{data}}^{\text{g}} \leftarrow \hat{\bm{x}}_{\mathrm{data}}^{\text{raw}}\frac{\|\hat{\bm{x}}_{\mathrm{data}}^c\|}{\|\hat{\bm{x}}_{\mathrm{data}}^{\text{raw}}\|}, \quad \hat{\bm{x}}_{\mathrm{noise}}^{\text{g}} \leftarrow \hat{\bm{x}}_{\mathrm{noise}}^{\text{raw}}\frac{\eta\,\|\hat{\bm{x}}_{\mathrm{noise}}^c\|}{\|\hat{\bm{x}}_{\mathrm{noise}}^{\text{raw}}\|}$
    \STATE Step: $\bm{v}_{\mathrm{D}^2} \leftarrow \hat{\bm{x}}_{\mathrm{data}}^{\text{g}} - \hat{\bm{x}}_{\mathrm{noise}}^{\text{g}}, \quad \bm{x}_{t_{k+1}} \leftarrow \bm{x}_{t_k} + (t_{k+1} - t_k)\,\bm{v}_{\mathrm{D}^2}$
\ENDFOR
\STATE \textbf{return} $\bm{x}_{t_K}$.
\end{algorithmic}
\end{algorithm}

\subsection{Norm Growth on SD3.5 versus SDXL}
Empirically, the quadratic norm growth of~\eqref{eq:norm_growth} and~\eqref{eq:pythagoras_endpoints} matters far more on SD3.5 than on SDXL: on SDXL the projection alone suffices (Section~\ref{sec:sd}), whereas on SD3.5 every variant without norm control saturates at $w = 15$ (Table~\ref{tab:sd35_retraction_ladder}). This is not a structural difference between the two model classes: the linear interpolant~\eqref{eq:linear_interpolant} is a diffusion with data coefficient $t$ and noise coefficient $1 - t$, and its Euler step coincides with a DDIM step. We attribute the difference to the guidance scales, time-schedule shift, and latent dimension of the two models, without isolating the cause. Finally, for $\gamma_2 < 1$ the clean-estimate identity in~\eqref{eq:norm_growth} holds up to a cross term ($-2\frac{\sigma_t}{\alpha_t}w\langle \hat{\bm{x}}_0^c, \Delta\bm{\epsilon}_\perp\rangle$ in diffusion) that vanishes as $\gamma_2 \to 1$, whereas the noise identity is exact for any $\gamma_2$, since the score component is fully removed; this cross term is the first-order effect of the retraction discussed in Appendix~\ref{app:why_plane}.

\section{Why the 2-Plane: Constraints, Uniqueness, and Relaxation}
\label{app:why_plane}

This section expands on the construction of Section~\ref{sec:method}. Specifically, we show three things: $(i)$ the projection onto $\mathcal{V}_2^\perp$ is the unique solution of~\eqref{eq:two_constraints}; $(ii)$ the plane $\mathcal{V}_2$ does not depend on the basis one writes down, since it is the plane of the sampler step driven by $\epsc$ (Proposition~\ref{prop:sampler_span}); and $(iii)$ relaxing to $\gamma_2 < 1$ sets the amplitude gain to a prescribed value instead of zero.

\begin{proposition}[Minimum-norm solution and its relaxation]
\label{prop:minnorm}
Let $\{\hat{\bm{e}}_1, \hat{\bm{e}}_2\}$ be the Gram--Schmidt basis~\eqref{eq:gram_schmidt} of $\mathcal{V}_2 = \operatorname{span}\{\epsc, \hat{\bm{x}}_0^c\}$ with $\epsc$ ordered first, and write $\hat{\bm{x}}_0^c = p\,\hat{\bm{e}}_1 + r\,\hat{\bm{e}}_2$ with $r \neq 0$. For any $\gamma_2 \in [0, 1]$, the vector $\Delta\bm{\epsilon}_\perp^{\text{joint}}$ in~\eqref{eq:joint_proj} is the unique solution of
\begin{equation}
\min_{\bm{g}} \ \tfrac{1}{2}\|\bm{g} - \deps\|^2
\quad \text{s.t.} \quad
\langle \bm{g}, \epsc\rangle = 0,
\qquad
\langle \bm{g}, \hat{\bm{x}}_0^c\rangle = (1-\gamma_2)\, r\, \langle \deps, \hat{\bm{e}}_2\rangle .
\label{eq:minnorm_relaxed}
\end{equation}
In particular, $\gamma_2 = 1$ recovers the doubly-constrained problem~\eqref{eq:two_constraints}, whose solution is the orthogonal projection $\bm{g}^\star = \bm{P}_{\mathcal{V}_2^\perp}\deps$.
\end{proposition}
\begin{proof}
The Lagrangian is $\tfrac{1}{2}\|\bm{g} - \deps\|^2 + \lambda_1 \langle \bm{g}, \epsc\rangle + \lambda_2 \langle \bm{g}, \hat{\bm{x}}_0^c\rangle$; setting its gradient in $\bm{g}$ to zero gives $\bm{g} = \deps - \lambda_1 \epsc - \lambda_2 \hat{\bm{x}}_0^c$, so $\bm{g} \in \deps + \mathcal{V}_2$ and the components of $\bm{g}$ outside $\mathcal{V}_2$ coincide with those of $\deps$. It remains to match the two in-plane coordinates. Since $\epsc = \|\epsc\|\hat{\bm{e}}_1$, the first constraint forces $\langle \bm{g}, \hat{\bm{e}}_1\rangle = 0$. Then $\langle \bm{g}, \hat{\bm{x}}_0^c\rangle = r\,\langle \bm{g}, \hat{\bm{e}}_2\rangle$, and the second constraint forces $\langle \bm{g}, \hat{\bm{e}}_2\rangle = (1-\gamma_2)\langle \deps, \hat{\bm{e}}_2\rangle$. Both in-plane coordinates are uniquely determined, which yields~\eqref{eq:joint_proj}; uniqueness follows from strict convexity of the objective under affine constraints.
\end{proof}

\paragraph{The plane does not depend on the basis.}
Since $\bm{x}_t = \alpha_t \hat{\bm{x}}_0^c + \sigma_t \epsc$ with $\alpha_t, \sigma_t > 0$, the pairs $\{\bm{x}_t, \epsc\}$ and $\{\bm{x}_t, \hat{\bm{x}}_0^c\}$ are images of $\{\hat{\bm{x}}_0^c, \epsc\}$ under invertible $2 \times 2$ linear maps (with determinants $\pm\alpha_t$ and $\pm\sigma_t$), and hence span the same plane whenever $\epsc$ and $\hat{\bm{x}}_0^c$ are linearly independent. The same holds for the score $-\epsc/\sigma_t$ and, for schedules with strictly monotone SNR, for the velocity $\dot{\alpha}_t \hat{\bm{x}}_0^c + \dot{\sigma}_t \epsc$. The projection $\bm{P}_{\mathcal{V}_2^\perp}$ is therefore independent of the basis; we use $\{\epsc, \hat{\bm{x}}_0^c\}$ because $R$ and $\rho_t$ are precisely the components of the update along these two vectors. In contrast, planes built from $\epsu$ do not remove both $R$ and $\rho_t$ and, since $\deps \in \operatorname{span}\{\epsc, \epsu\}$, projecting $\deps$ out of such a plane would remove the guidance entirely.

\begin{proposition}[In-plane guidance only rescales the coefficients of the sampler step]
\label{prop:sampler_span}
Consider a DDIM / probability-flow step driven by a guided prediction $\epsc + \bm{g}$,
\begin{equation}
\bm{x}_{t-1} \;=\; \frac{\alpha_{t-1}}{\alpha_t}\,\bm{x}_t \;-\; (c_1 - c_2)\big(\epsc + \bm{g}\big),
\qquad c_1 \coloneqq \tfrac{\alpha_{t-1}}{\alpha_t}\sigma_t, \quad c_2 \coloneqq \sigma_{t-1}.
\end{equation}
$(i)$ If $\bm{g} \in \mathcal{V}_2$, i.e., $\bm{g} = a\,\bm{x}_t + b\,\epsc$, the step equals the step with $\bm{g} = \bm{0}$, with modified coefficients,
\begin{equation}
\bm{x}_{t-1} \;=\; \Big[\tfrac{\alpha_{t-1}}{\alpha_t} - (c_1 - c_2)\,a\Big]\bm{x}_t \;-\; (c_1 - c_2)(1 + b)\,\epsc ,
\end{equation}
so the two in-plane degrees of freedom only rescale the two coefficients of the step with $\bm{g} = \bm{0}$ (state amplitude and effective score). Because $\epsc$ and $\hat{\bm{x}}_0^c$ are non-collinear, the map $(a, b) \mapsto (\langle \bm{g}, \hat{\bm{x}}_0^c\rangle, \langle \bm{g}, \epsc\rangle)$ is an invertible linear map, so these two coefficients are in one-to-one correspondence with the pair $(\rho_t, R)$. $(ii)$ Conversely, for $\bm{g} = \bm{0}$, the step lies in $\mathcal{V}_2$ for any schedule.
\end{proposition}
\begin{proof}
For $(i)$, substitute $\bm{g} = a\bm{x}_t + b\epsc$ and collect the $\bm{x}_t$ and $\epsc$ terms. For $(ii)$, the update with $\bm{g} = \bm{0}$, $\bm{x}_{t-1} = \alpha_{t-1}\hat{\bm{x}}_0^c + \sigma_{t-1}\epsc$ with $\hat{\bm{x}}_0^c = (\bm{x}_t - \sigma_t \epsc)/\alpha_t$ is a linear combination of $\bm{x}_t$ and $\epsc$.
\end{proof}

Proposition~\ref{prop:sampler_span} is what makes the two constraints in~\eqref{eq:two_constraints} exhaustive: $\mathcal{V}_2$ is exactly the set of directions that the step with $\bm{g} = \bm{0}$ already produces at $\bm{x}_t$ and, since $\dim \mathcal{V}_2 = 2$, there are exactly two in-plane effects, namely the amplitude and density distortions of Proposition~\ref{prop:linear_dual_bias}. $\text{D}^2$-CFG keeps the component of $\deps$ that is new relative to the step with $\bm{g} = \bm{0}$ ($\mathcal{V}_2^\perp$), and removes the component that is an uncalibrated, $w$-coupled rescaling of the sampler itself. Note that the DGS factor $\eta_t(q)$ acts on the $\epsc$ coordinate of the in-plane component, and APG's projection on the $\hat{\bm{x}}_0^c$ coordinate: $\text{D}^2$-CFG does not delete the two in-plane degrees of freedom, but reassigns each to an explicit dial ($\eta_t(q)$ and $\gamma_2$) instead of leaving them under the control of $w$.

\paragraph{The retraction to leading order.} The same proposition also explains the spherical retraction of Section~\ref{sec:retraction}. Specifically, write $\hat{\bm{x}}_0^{\text{raw}} = \hat{\bm{x}}_0^c + \kappa\,\bm{g}$ with $\bm{g} \perp \hat{\bm{x}}_0^c$ and $\kappa = \sigma_t/\alpha_t$ (diffusion), or $\kappa = 1 - t$ for the data endpoint in the flow-matching convention of Appendix~\ref{app:flow_matching}. Rescaling to the original norm gives, to second order in $\kappa\|\bm{g}\|/\|\hat{\bm{x}}_0^c\|$,
\begin{equation}
\hat{\bm{x}}_0^{\text{raw}}\,\frac{\|\hat{\bm{x}}_0^c\|}{\|\hat{\bm{x}}_0^{\text{raw}}\|} - \hat{\bm{x}}_0^{\text{raw}}
\;=\; -\,\frac{\kappa^2\|\bm{g}\|^2}{2\,\|\hat{\bm{x}}_0^c\|^2}\,\hat{\bm{x}}_0^c \;+\; \mathcal{O}\!\big(\kappa^3\big),
\label{eq:retraction_inplane}
\end{equation}
a correction along $\hat{\bm{x}}_0^c$, and the analogous rescaling of the noise estimate gives a correction along $\epsc$. Both lie in $\mathcal{V}_2$, so by Proposition~\ref{prop:sampler_span} the retraction only adjusts, to leading order, the two coefficients of the sampler step; it sets the in-plane coordinates so that the norm constraints of~\eqref{eq:norm_growth} hold exactly rather than to first order. This expansion assumes $\bm{g} \perp \hat{\bm{x}}_0^c$ ($\gamma_2 = 1$) and $r \coloneqq \kappa\|\bm{g}\|/\|\hat{\bm{x}}_0^c\| \ll 1$. The exact rescaling is $(1 + r^2)^{-1/2}(\hat{\bm{x}}_0^c + \kappa\bm{g})$, so it also scales the orthogonal component $\kappa\bm{g}$ by $(1 + r^2)^{-1/2}$; at high $w$, where $r$ is not small, the retraction therefore also attenuates the guidance. When $\gamma_2 < 1$, $\bm{g}$ keeps a component along $\hat{\bm{x}}_0^c$, so the norm changes at first order in $w$, and since the clean estimate is not orthogonal to the score direction, the rescaling injects a first-order density forcing. The proposition itself carries over to the flow-matching Euler step, since $\bm{x}_{t \pm \Delta t} = \bm{x}_t \pm \Delta t\,\bm{v}_c \in \operatorname{span}\{\bm{x}_t, \bm{v}_c\} = \mathcal{V}_2$.

\paragraph{Uniqueness of the relaxation.}
Gram--Schmidt is order-dependent in general, and here the order matters: only with $\epsc$ orthogonalized first does removing a single basis coordinate enforce $\langle \bm{g}, \epsc\rangle = 0$. Given that hard constraint, however, the residual in-plane freedom is the line $\mathcal{V}_2 \cap \epsc^{\perp} = \operatorname{span}\{\hat{\bm{e}}_2\}$, which is one-dimensional because $\dim \mathcal{V}_2 = 2$ and $\epsc \in \mathcal{V}_2$. Hence $\hat{\bm{e}}_2$ is determined up to sign by the constraint alone, the family indexed by $\gamma_2 \in [0, 1]$ is unique, and $\rho_t = 0$ if and only if $\gamma_2 = 1$.

\section{Additional Ablations and Parameter Sweeps}
\label{app:ablation}

\subsection{Analysis of the Joint Projection}
\label{app:collinearity_sweep}

\begin{figure}[H]
\centering
\includegraphics[width=0.72\linewidth,height=0.30\textheight,keepaspectratio]{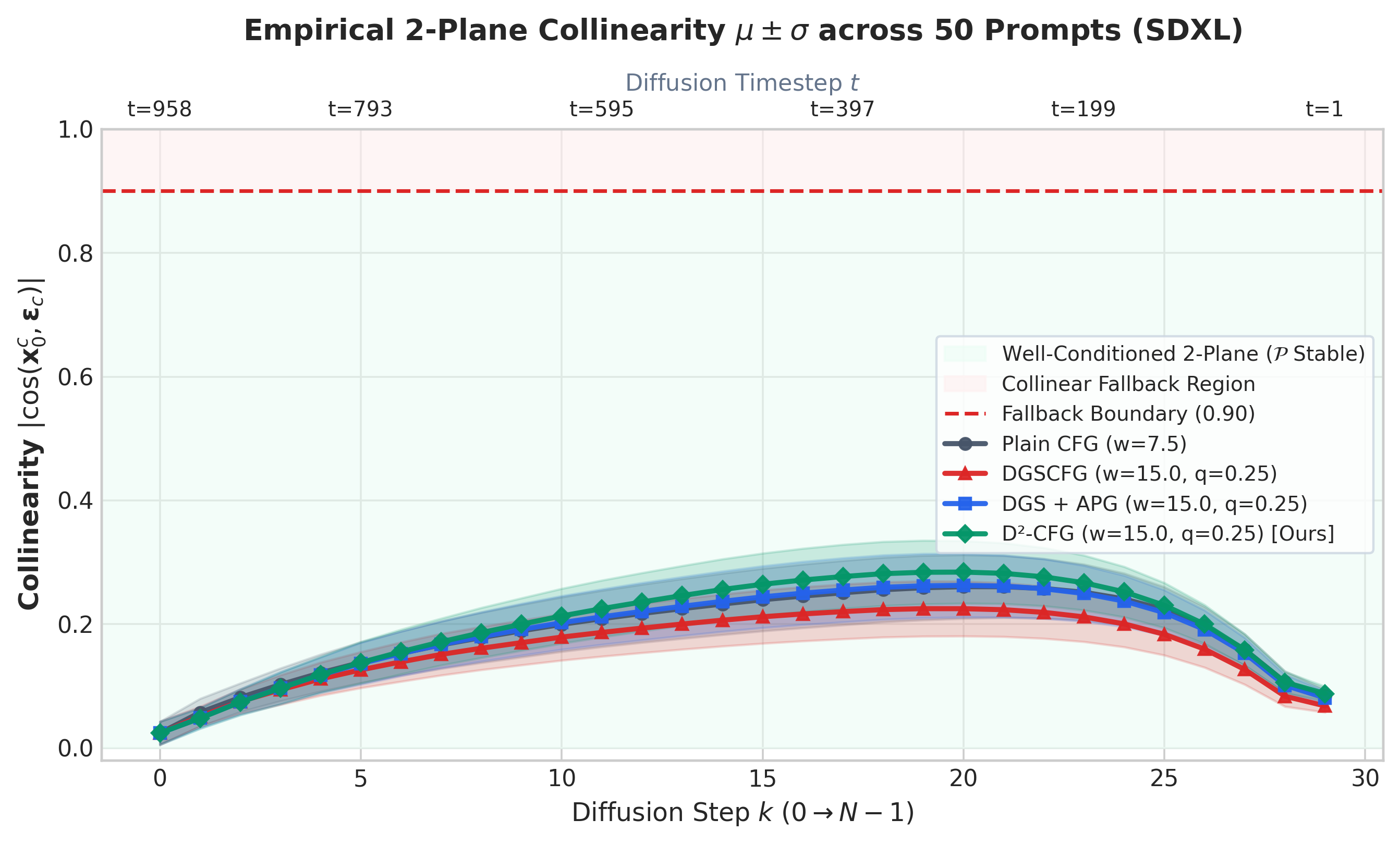}
\caption{{\textbf{Empirical 2-Plane Conditioning across 50 SDXL Prompts.} 
Mean collinearity $|\cos(\hat{\mathbf{x}}_0^c, \bm{\epsilon}_c)| \pm 1\sigma$ across 50 MS-COCO prompts (30 DDIM steps, $q = 0.25$). 
Alignment peaks at $|\cos \theta| \approx 0.28$ during structural timesteps ($t \approx 300\text{--}500$) and stays far from collinearity (angle $\ge 70^\circ$), showing that $\mathcal{V}_2 = \operatorname{span}\{\hat{\mathbf{x}}_0^c, \bm{\epsilon}_c\}$ remains non-degenerate throughout generation. The dashed line at $0.9$ marks a diagnostic threshold that is never reached; the method uses no fallback.}}
\label{fig:collinearity_sweep}
\end{figure}

To verify that the Gram--Schmidt basis of $\mathcal{V}_2$ does not degenerate ($|\cos \theta| \to 1.0$), we measure the collinearity $|\cos(\hat{\mathbf{x}}_0^c, \bm{\epsilon}_c)|$ over 50 randomly sampled MS-COCO prompts along the 30-step DDIM trajectory (Fig.~\ref{fig:collinearity_sweep}). 
Across all guidance configurations, the alignment starts near exact orthogonality at high noise ($t \approx 1000$), peaks at $|\cos \theta| \approx 0.28 \pm 0.05$ ($\theta \ge 70^\circ$) during the intermediate layout phase ($t \approx 300\text{--}500$), and relaxes as $t \to 0$. 
Hence, $\mathcal{V}_2 = \operatorname{span}\{\hat{\mathbf{x}}_0^c, \bm{\epsilon}_c\}$ is well conditioned throughout (the Gram--Schmidt step never approaches degeneracy), while $\hat{\mathbf{x}}_0^c$ and $\bm{\epsilon}_c$ are clearly non-orthogonal during synthesis.

\subsection{Sweeping the Parameters \texorpdfstring{$\gamma_1, \gamma_2$}{gamma1, gamma2}}
\label{app:gamma_sweep}
To verify the necessity of enforcing the score constraint exactly, we generalize~\eqref{eq:joint_proj} with an ablation weight $\gamma_1 \in [0, 1]$ on the $\hat{\bm{e}}_1$ term, $\Delta\bm{\epsilon} - \gamma_1\langle\Delta\bm{\epsilon}, \hat{\bm{e}}_1\rangle\hat{\bm{e}}_1 - \gamma_2\langle\Delta\bm{\epsilon}, \hat{\bm{e}}_2\rangle\hat{\bm{e}}_2$, where $\text{D}^2$-CFG corresponds to $\gamma_1 = 1$. With $\gamma_1 = 1$, $\gamma_2 = 0$, $q = 0.5$, and no retraction, this update coincides with the update of AdaMaG~\citep[Algorithm~2]{esmati2026probability} with $\beta = 1$ and a constant schedule $\omega(t) \equiv w + 1$, which does not extrapolate the score-parallel component of the guidance; in the linear diffusion model, the two implementations agree to a relative difference below $3 \times 10^{-13}$ (Appendix~\ref{app:adamag_linear}). Appendix~\ref{app:adamag_compare} compares the two methods in detail.

\begin{figure}[H]
    \centering
    \begin{subfigure}[b]{0.95\linewidth}
        \centering
        \includegraphics[width=0.78\linewidth,height=0.36\textheight,keepaspectratio]{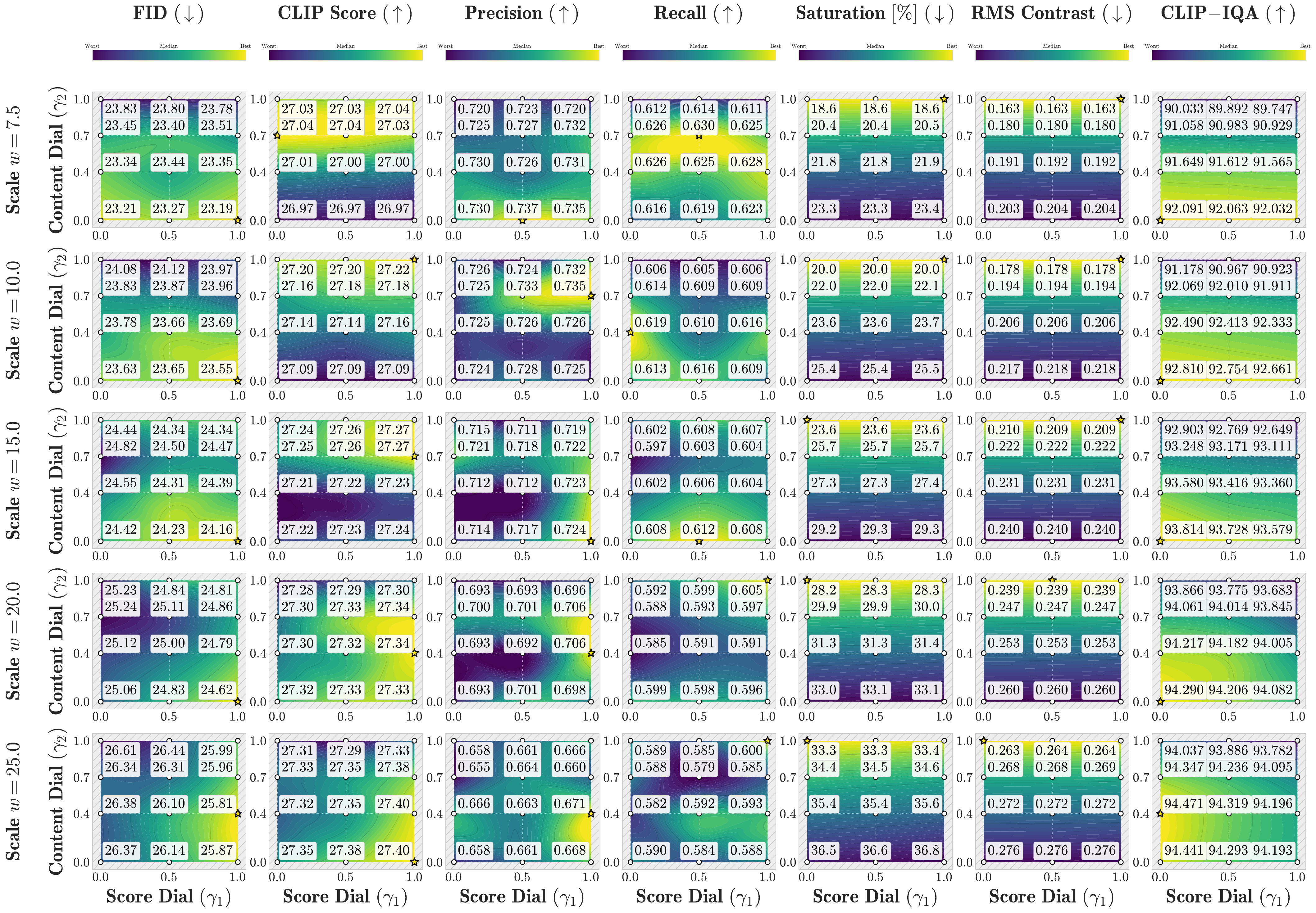}
        \caption{Canonical density regime ($q = 0.30$).}
        \label{fig:sdxl_gamma_sweep_q030}
    \end{subfigure}
    \vspace{0.15cm}
    \begin{subfigure}[b]{0.95\linewidth}
        \centering
        \includegraphics[width=0.78\linewidth,height=0.36\textheight,keepaspectratio]{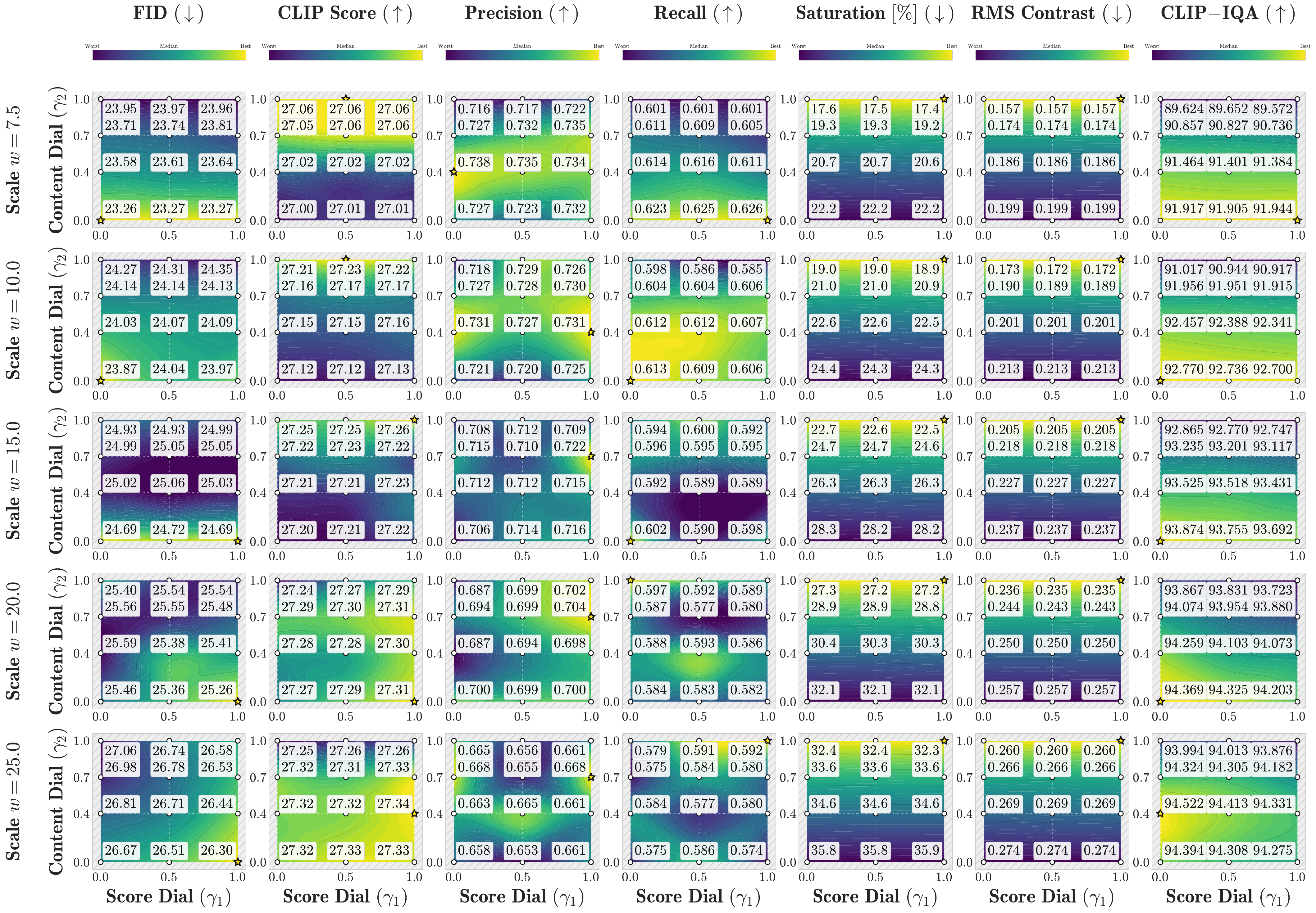}
        \caption{Higher-density regime ($q = 0.70$).}
        \label{fig:sdxl_gamma_sweep_1}
    \end{subfigure}
    \caption{{\textbf{Parameter sweep of $(\gamma_1, \gamma_2)$ across guidance scales in SDXL.} Across both $q = 0.30$ and $q = 0.70$, score orthogonality ($\gamma_1 \to 1.0$) improves fidelity (FID) and text alignment (CLIP) at high guidance, most clearly at $w \ge 20$, which motivates fixing $\gamma_1 = 1$. Meanwhile, $\gamma_2$ governs saturation and contrast (horizontal contours), both of which decrease as $\gamma_2$ increases.}}
    \label{fig:sdxl_gamma_sweep}
\end{figure}

\begin{figure}[H]
    \centering
    \begin{subfigure}[b]{0.95\linewidth}
        \centering
        \includegraphics[width=\linewidth,height=0.40\textheight,keepaspectratio]{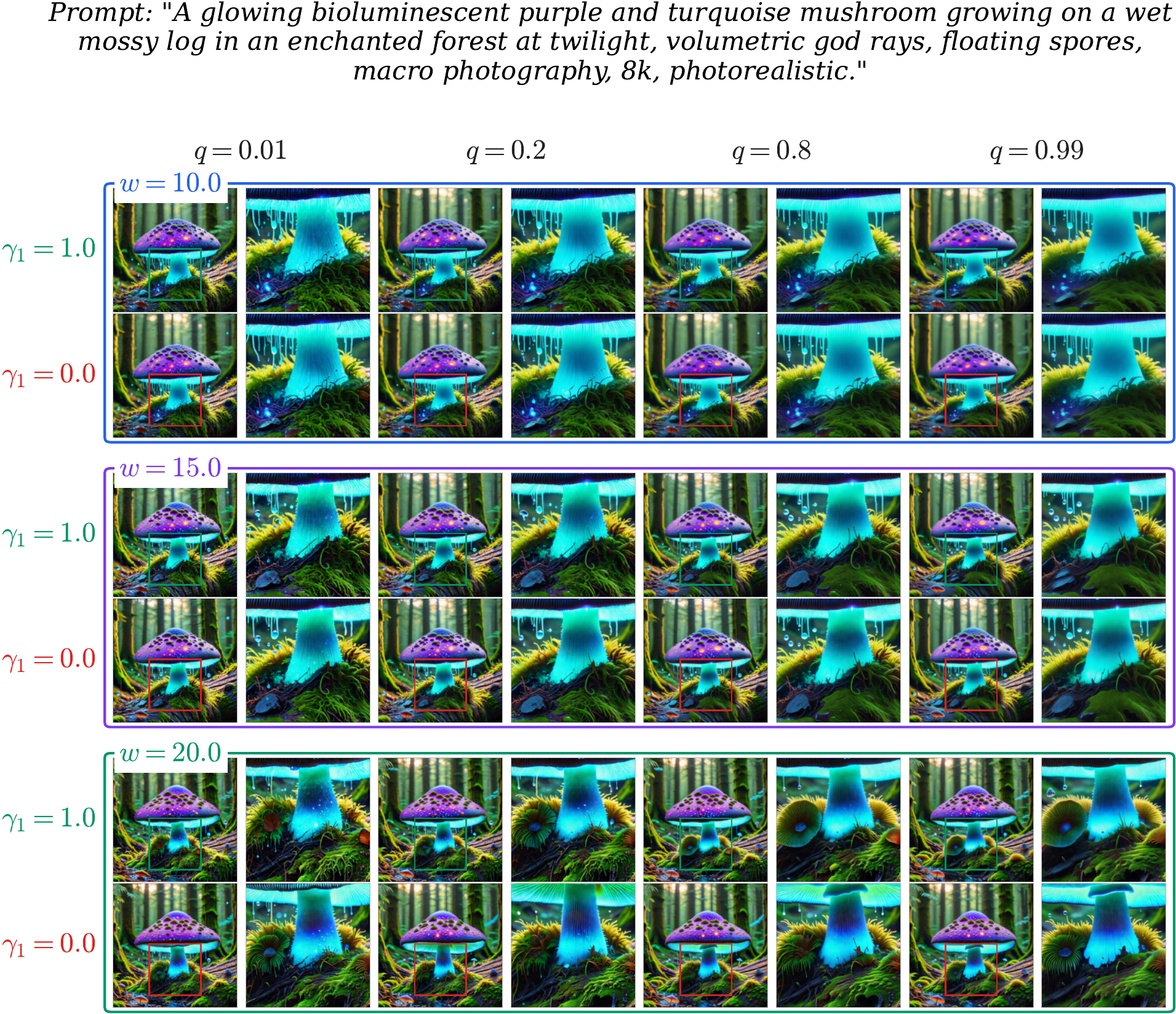}
        \caption{MS-COCO prompt.}
        \label{fig:gamma1_ablation_sd35_sub}
    \end{subfigure}
    \vspace{0.15cm}
    \begin{subfigure}[b]{0.95\linewidth}
        \centering
        \includegraphics[width=\linewidth,height=0.40\textheight,keepaspectratio]{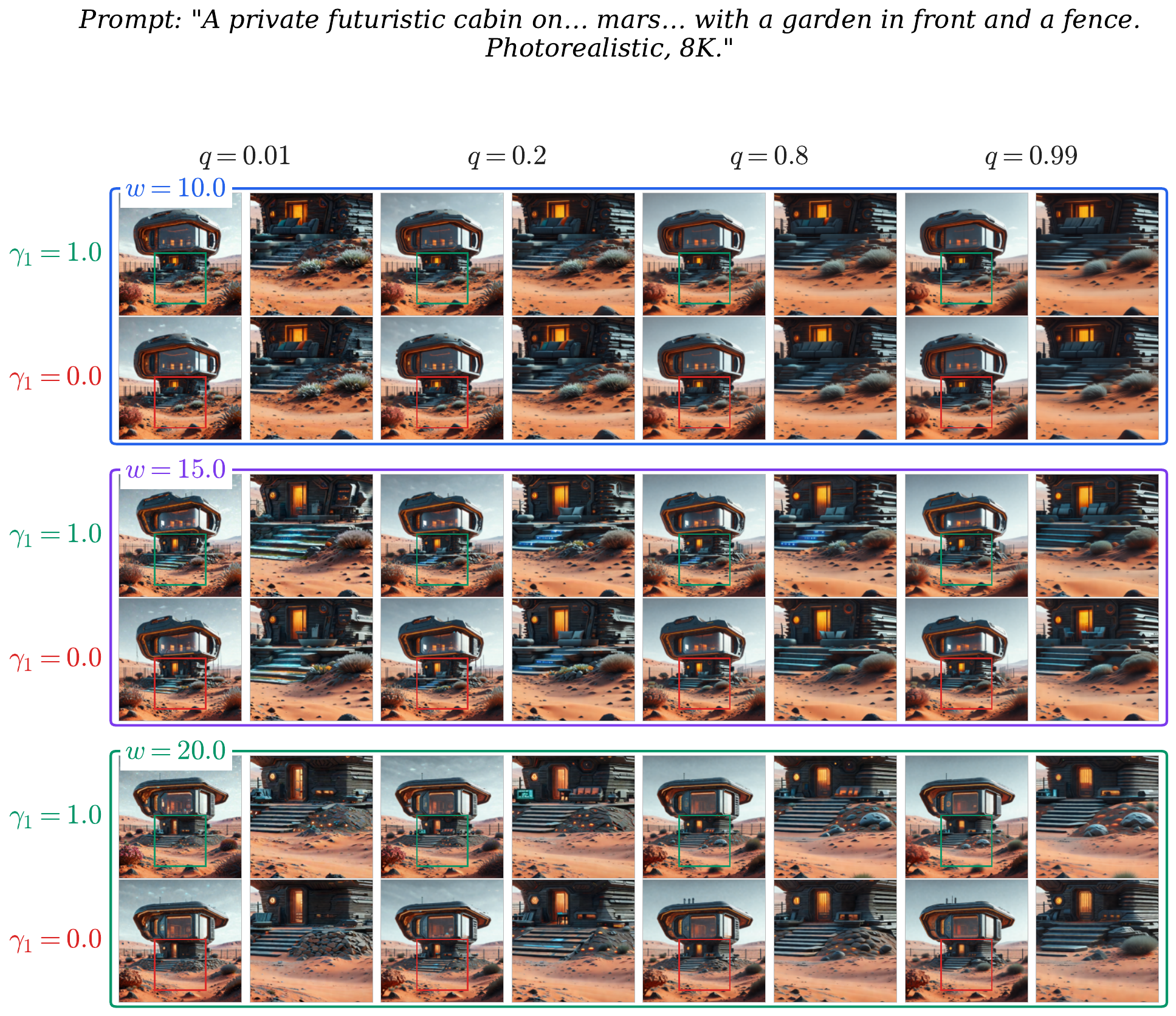}
        \caption{Pick-a-Pic prompt.}
        \label{fig:gamma1_ablation_pickapic}
    \end{subfigure}
    \caption{{\textbf{Ablation of score projection $\gamma_1$ across guidance scales in SD3.5.} Comparing strict orthogonal projection ($\gamma_1 = 1.0$, Ours) against unconstrained score leakage ($\gamma_1 = 0.0$, an APG-like amplitude projection) across $w \in \{10, 15, 20\}$ and quantiles $q \in [0.01, 0.99]$. Fixing $\gamma_1 = 1.0$ preserves density control even at $w = 20$.}}
    \label{fig:gamma1_ablation_sd35}
\end{figure}

\begin{figure}[H]
    \centering
    \includegraphics[width=0.96\linewidth,height=0.86\textheight,keepaspectratio]{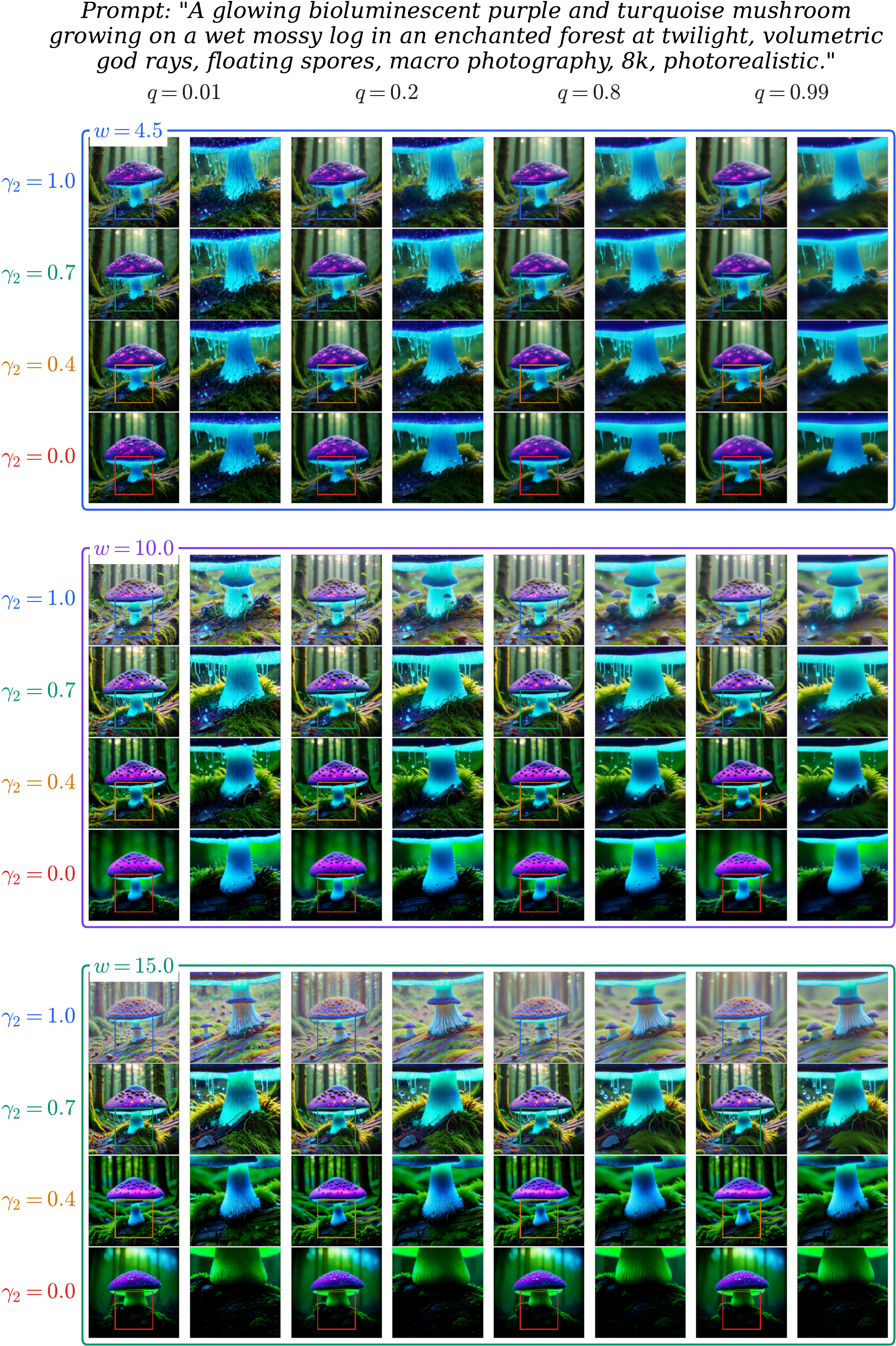}
    \caption{{\textbf{Ablation of the amplitude projection $\gamma_2$ across guidance scales in SD3.5.} Setting $\gamma_2 = 0.7$ avoids chromatic washout and saturation drift at $w = 15$, retaining sharp details and bioluminescent dynamic range, whereas $\gamma_2 = 1.0$ fades contrast and $\gamma_2 = 0.0$ crushes background shadows.}}
    \label{fig:gamma2_ablation_sd35}
\end{figure}

\begin{itemize}
    \item \textbf{Quantitative behavior on SDXL (Fig.~\ref{fig:sdxl_gamma_sweep}):} Enforcing score orthogonality ($\gamma_1 \to 1.0$) removes the density forcing and improves FID most clearly at $w \ge 20$, with little change at $w \le 15$, while precision and recall remain stable. In addition, $\gamma_2$ monotonically lowers saturation and RMS contrast: at $q = 0.30$, saturation drops by $3$--$6$ percentage points from $\gamma_2 = 0$ to $\gamma_2 = 1$ at every $w$, and intermediate values ($\gamma_2 \in [0.4, 0.7]$) keep part of the contrast while removing part of the saturation.
        
    \item \textbf{Qualitative behavior on SD3.5 (Figs.~\ref{fig:gamma1_ablation_sd35} and~\ref{fig:gamma2_ablation_sd35}):} Setting $\gamma_1 = 1.0$ avoids the severe saturation and blowout observed at $\gamma_1 = 0.0$ under extreme guidance ($w = 20.0$), preserving fine textures and keeping $q$ an effective dial. In addition, $\gamma_2 \in [0.4, 0.7]$ balances the chromatic fading of the full projection ($\gamma_2 = 1.0$) against the crushed shadows of unprojected guidance ($\gamma_2 = 0.0$).
\end{itemize}

\subsection{Sweeping the Parameter \texorpdfstring{$q$}{q}}

\begin{figure}[H]
    \centering
    \includegraphics[width=0.96\linewidth,height=0.42\textheight,keepaspectratio]{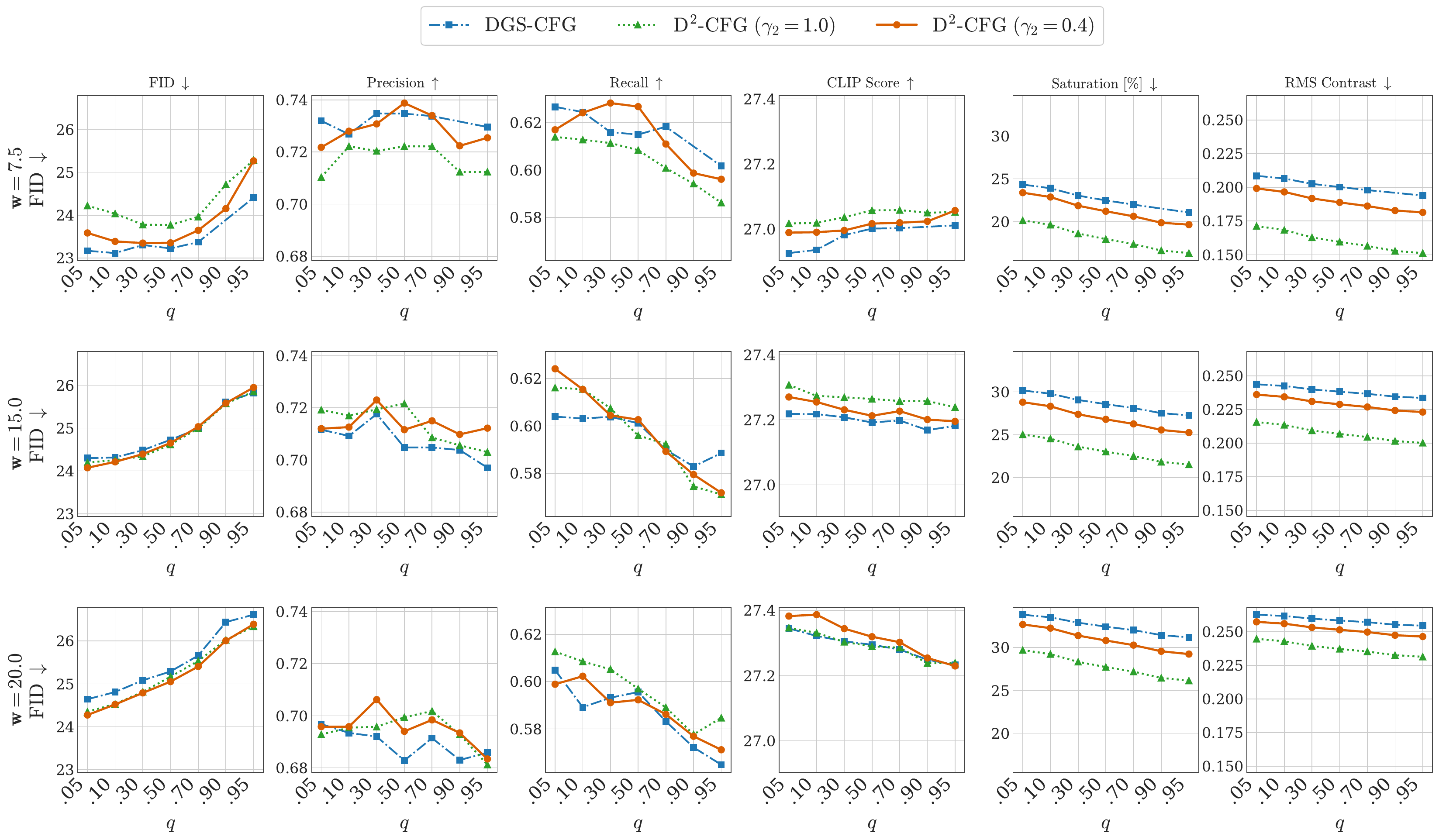}
    \caption{{\textbf{Quantitative sweeps across density quantile $q \in [0.05, 0.95]$} at guidance scales $w \in \{7.5, 15.0, 20.0\}$ on SDXL (MS-COCO 5k). In the legend, DGS-CFG denotes DGSCFG.}}
    \label{fig:q_dial_sdxl}
\end{figure}

\begin{figure}[H]
    \centering
    \begin{subfigure}[b]{0.96\linewidth}
        \centering
        \includegraphics[width=\linewidth,height=0.40\textheight,keepaspectratio]{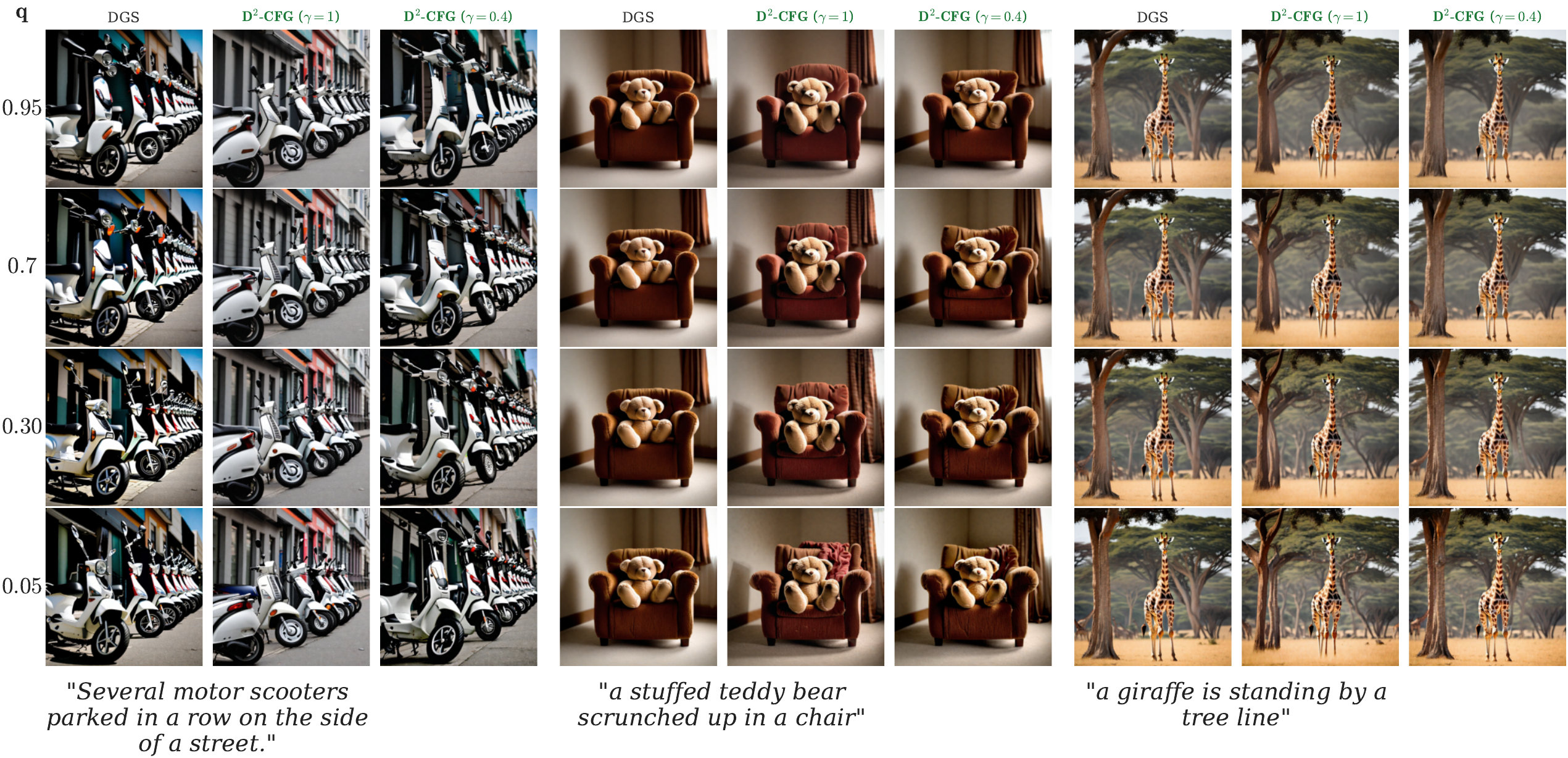}
        \caption{Prompt set 1 at $w = 20.0$.}
        \label{fig:q_qual_20}
    \end{subfigure}
    \vspace{0.15cm}
    \begin{subfigure}[b]{0.96\linewidth}
        \centering
        \includegraphics[width=\linewidth,height=0.40\textheight,keepaspectratio]{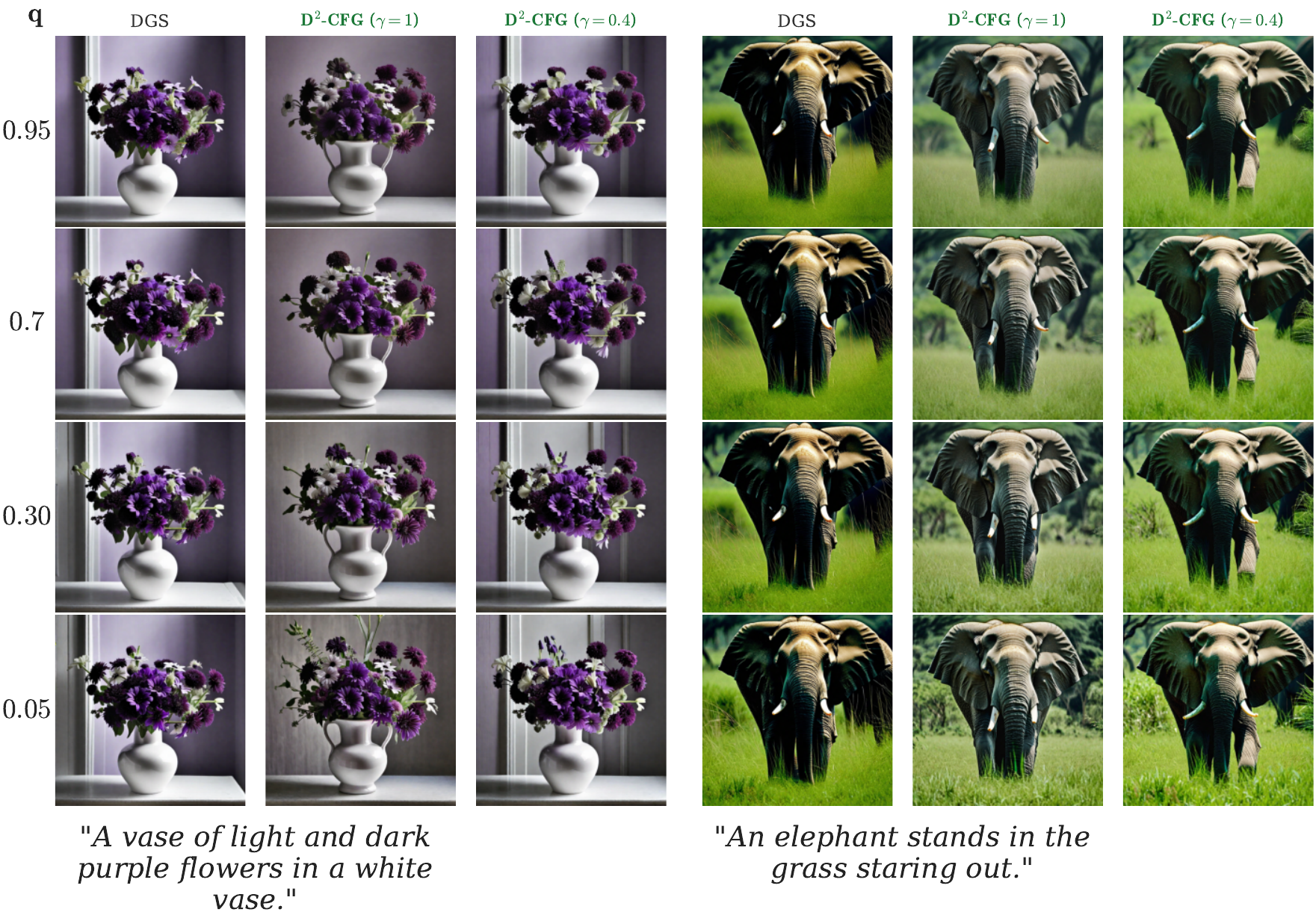}
        \caption{Prompt set 2 at $w = 20.0$.}
        \label{fig:q_qual_20_2}
    \end{subfigure}
    \caption{{\textbf{Qualitative comparison across density quantiles $q \in \{0.95, 0.70, 0.30, 0.05\}$ at extreme guidance $w = 20.0$ (SDXL).} Even at $w = 20.0$, $\text{D}^2\text{-CFG}$ maintains density control and natural contrast where DGSCFG saturates.}}
    \label{fig:q_qual_20_main}
\end{figure}

Figure~\ref{fig:q_dial_sdxl} reports quantitative sweeps across density quantiles $q \in [0.05, 0.95]$ on SDXL (MS-COCO 5k) at $w \in \{7.5, 15.0, 20.0\}$, while Fig.~\ref{fig:q_qual_20_main} shows the corresponding visual transitions at $w = 20.0$ (Fig.~\ref{fig:q_images} in the main text shows $w = 15$). Since $\text{D}^2\text{-CFG}$ removes the score-parallel forcing, $q$ acts as a complexity dial, moving from canonical compositions at high $q$ to rich background and fine texture at low $q$; at high $q$, however, the reduced detail comes with a higher FID (Fig.~\ref{fig:sdxl_q_sweeps_w}).

\section{\texorpdfstring{$\text{D}^2$}{D2}-CFG++}
\label{app:d2-cfgpp}

In this section, we extend $\text{D}^2$-CFG to CFG++~\citep{chung2025cfg++}.

\subsection{Unintended Density Leakage in CFG++}
\label{app:two_noise_ddim_leakage}

In CFG++, a reverse step from $t$ to $t-1$ uses two different noise predictions: a guided one to form Tweedie's clean estimate $\hat{\bm{x}}_0$, and the unconditional one to renoise:
\begin{equation}
\label{eq:cfgpp_step}
\hat{\bm{x}}_0(\bm{x}_t) = \frac{\bm{x}_t - \sigma_t \bm{\epsilon}_{\mathrm{denoise}}(\bm{x}_t)}{\alpha_t}, \qquad 
\bm{x}_{t-1} = \alpha_{t-1} \hat{\bm{x}}_0(\bm{x}_t) + \sigma_{t-1} \bm{\epsilon}_{\mathrm{renoise}}(\bm{x}_t),
\end{equation}
with $\bm{\epsilon}_{\mathrm{denoise}} = \bm{\epsilon}_u + \lambda \Delta\bm{\epsilon}$ for $\lambda \in [0, 1]$ and $\bm{\epsilon}_{\mathrm{renoise}} = \bm{\epsilon}_u$.

\begin{proposition}[Effective single-noise DDIM and parallel leakage]
\label{prop:effective_leakage}
Let $c_1 \coloneqq \frac{\alpha_{t-1}}{\alpha_t}\sigma_t$ and $c_2 \coloneqq \sigma_{t-1}$. The two-noise step~\eqref{eq:cfgpp_step} equals the standard DDIM step $\bm{x}_{t-1} = \frac{\alpha_{t-1}}{\alpha_t} \bm{x}_t - (c_1 - c_2)\, \bm{\epsilon}_{\mathrm{eff}}(\bm{x}_t)$ driven by
\begin{equation}
\label{eq:eps_eff_general}
\bm{\epsilon}_{\mathrm{eff}} = \bm{\epsilon}_{\mathrm{renoise}} + \kappa_t \big(\bm{\epsilon}_{\mathrm{denoise}} - \bm{\epsilon}_{\mathrm{renoise}}\big), \qquad \kappa_t \coloneqq \frac{c_1}{c_1 - c_2} > 1.
\end{equation}
For CFG++ this gives
\begin{equation}
\label{eq:cfgpp_eff}
\bm{\epsilon}_{\mathrm{eff}}^{\mathrm{CFG++}} = \bm{\epsilon}_u + \kappa_t \lambda\, \Delta\bm{\epsilon} = \bm{\epsilon}_c + w_{\mathrm{eff}}\, \Delta\bm{\epsilon}, \qquad w_{\mathrm{eff}} \coloneqq \kappa_t \lambda - 1,
\end{equation}
i.e., standard CFG with the step-dependent weight $w_{\mathrm{eff}}$, so by~\eqref{eq:R-derivation} the step injects the density forcing
\begin{equation}
\label{eq:cfgpp_forcing}
R(\bm{x}_t, t; w_{\mathrm{eff}}) = -\frac{\beta(t)\, w_{\mathrm{eff}}}{2\sigma_t^2} \langle \bm{\epsilon}_c, \Delta\bm{\epsilon} \rangle \neq 0.
\end{equation}
\end{proposition}

\begin{proof}
Substituting $\hat{\bm{x}}_0$ from~\eqref{eq:cfgpp_step} into $\bm{x}_{t-1}$ gives $\bm{x}_{t-1} = \frac{\alpha_{t-1}}{\alpha_t}\bm{x}_t - c_1 \bm{\epsilon}_{\mathrm{denoise}} + c_2 \bm{\epsilon}_{\mathrm{renoise}}$; matching with the standard step and dividing by $c_1 - c_2$ gives~\eqref{eq:eps_eff_general}. Along the reverse trajectory $\sigma_{t-1} < \sigma_t$ and $\alpha_{t-1} > \alpha_t$, so $c_1 > c_2 > 0$ and $\kappa_t > 1$. Substituting the CFG++ predictions and $\bm{\epsilon}_u = \bm{\epsilon}_c - \Delta\bm{\epsilon}$ gives~\eqref{eq:cfgpp_eff}, and~\eqref{eq:cfgpp_forcing} is~\eqref{eq:R-derivation} with $w$ replaced by $w_{\mathrm{eff}}$. Since $\langle \bm{\epsilon}_c, \Delta\bm{\epsilon} \rangle \neq 0$ in general, CFG++ thus leaks an uncalibrated score-parallel drift; in the linear diffusion model, its expected sign is set by the class and population covariances and changes with the class and the step (Appendix~\ref{sec:linear_model}).
\end{proof}

\paragraph{Naive density guidance fails on CFG++ (DGS-CFG++).}
Rescaling~\eqref{eq:cfgpp_eff} by $\eta_t(q)$ gives $\bm{\epsilon}_{\mathrm{eff}} = \eta_t(q)\bm{\epsilon}_c + \eta_t(q)\, w_{\mathrm{eff}}\, \Delta\bm{\epsilon}$ and, by~\eqref{eq:interference-div}, the density rate splits into $R_{\mathrm{target}}(\eta_t(q)) + \eta_t(q)\, R(\bm{x}_t, t; w_{\mathrm{eff}})$: the prompt-dependent second term corrupts the dial and, since $\kappa_t \gg 1$, the leak exceeds that of standard CFG at the same $\lambda$. Note that this analysis is per DDIM step: $\kappa_t$ grows as the step size shrinks, so $w_{\mathrm{eff}}$ is tied to the number of sampling steps rather than to a continuous-time limit, and the density rates above are per-step quantities.

\subsection{The \texorpdfstring{$\text{D}^2$}{D2}-CFG++ Update and Per-Step Cancellation}
\label{app:d2_cfgpp_formulation}

$\text{D}^2$-CFG++ applies the projected update to the clean estimate only, and uses the density-rescaled score $\eta_t(q)\bm{\epsilon}_c$ both as the base prediction and for renoising:
\begin{equation}
\label{eq:d2_cfgpp_components}
\bm{\epsilon}_{\mathrm{denoise}} = \eta_t(q)\bm{\epsilon}_c + \lambda\, \Delta\bm{\epsilon}_\perp^{\text{joint}}, \qquad 
\bm{\epsilon}_{\mathrm{renoise}} = \eta_t(q)\bm{\epsilon}_c.
\end{equation}

\begin{proposition}[Per-step cancellation of the leak in $\text{D}^2$-CFG++]
\label{thm:exact_d2_cfgpp}
Under~\eqref{eq:d2_cfgpp_components}, the effective prediction of a step is
\begin{equation}
\label{eq:d2_cfgpp_eff}
\bm{\epsilon}_{\mathrm{eff}}^{\mathrm{D}^2\text{-CFG++}} = \eta_t(q)\bm{\epsilon}_c + \kappa_t \lambda\, \Delta\bm{\epsilon}_\perp^{\text{joint}},
\end{equation}
i.e., $\text{D}^2$-CFG with the step-dependent weight $w_t = \kappa_t \lambda$. By~\eqref{eq:joint_proj}, $\langle \bm{\epsilon}_c, \Delta\bm{\epsilon}_\perp^{\text{joint}} \rangle = 0$, so the score-parallel leak of a single DDIM step vanishes and only the intended dial $R_{\mathrm{target}}(\eta_t(q))$ remains in that step. As for CFG++ itself, this is a per-step statement: $w_t$ depends on the step size, and we make no claim about a continuous-time limit.
\end{proposition}

\begin{proof}
Substituting~\eqref{eq:d2_cfgpp_components} into~\eqref{eq:eps_eff_general} gives $\bm{\epsilon}_{\mathrm{eff}} = \eta_t(q)\bm{\epsilon}_c + \kappa_t\big[(\eta_t(q)\bm{\epsilon}_c + \lambda \Delta\bm{\epsilon}_\perp^{\text{joint}}) - \eta_t(q)\bm{\epsilon}_c\big]$, which is~\eqref{eq:d2_cfgpp_eff}. The forcing of this step is $-\frac{\beta(t)\kappa_t \lambda}{2\sigma_t^2}\langle \bm{\epsilon}_c, \Delta\bm{\epsilon}_\perp^{\text{joint}} \rangle$, and the inner product vanishes because $\hat{\bm{e}}_1 \propto \bm{\epsilon}_c$ and $\hat{\bm{e}}_2 \perp \bm{\epsilon}_c$ in~\eqref{eq:gram_schmidt}--\eqref{eq:joint_proj}.
\end{proof}

\subsection{Experimental Results}
\label{app:d2_cfgpp_results}

\begin{figure}[H]
    \centering
    \includegraphics[width=0.95\linewidth,height=0.6\textheight,keepaspectratio]{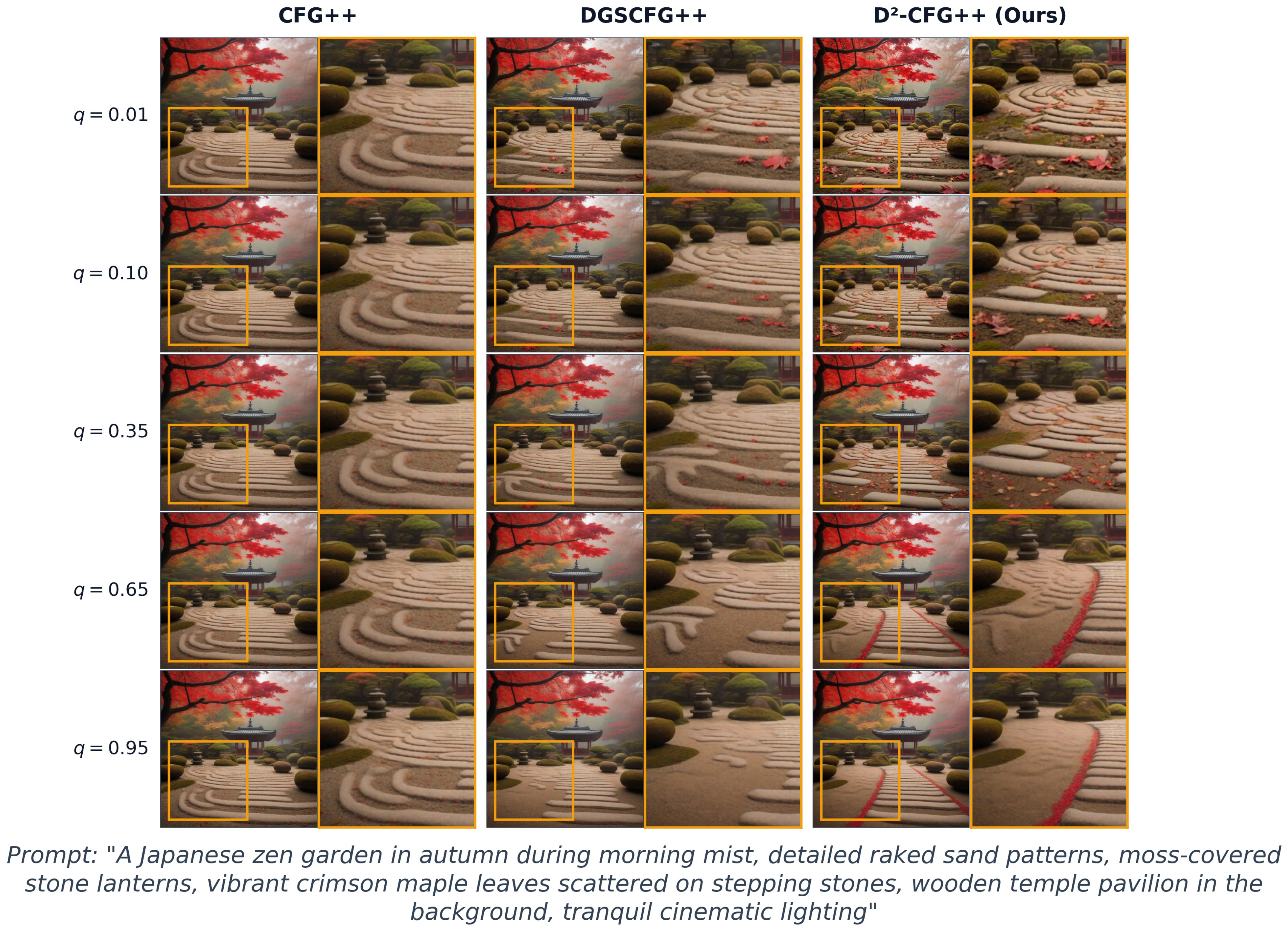}
    \caption{{\textbf{Qualitative comparison of CFG++, DGS-CFG++, and $\text{D}^2\text{-CFG++}$ across density quantiles $q \in [0.01, 0.95]$ on SDXL ($\lambda = 0.8$; prompt: Japanese zen garden).} Because $\kappa_t > 1$ amplifies the score-parallel leakage ($R(\bm{x}_t, t; w_{\mathrm{eff}}) \neq 0$), naive DGS-CFG++ washes out the raked sand and stepping stones at $q \ge 0.65$. By removing the score-parallel forcing ($R \equiv 0$ at each step), $\text{D}^2\text{-CFG++}$ preserves the structure in this example and modulates fine-grained scene detail across $q$.}}
    \label{fig:cfgpp_qualitative}
\end{figure}

We illustrate Propositions~\ref{prop:effective_leakage} and~\ref{thm:exact_d2_cfgpp} on SDXL with a 30-step DDIM sampler at guidance scale $\lambda = 0.8$, comparing standard CFG++~\citep{chung2025cfg++}, naive DGS-CFG++, and $\text{D}^2\text{-CFG++}$ ($\gamma_2 = 0.4$) across density quantiles $q \in \{0.01, 0.10, 0.35, 0.65, 0.95\}$ (Fig.~\ref{fig:cfgpp_qualitative}). In this example, standard CFG++ has no density dial and omits prompt details (the scattered maple leaves), and DGS-CFG++ inherits the amplified score-parallel forcing $\eta_t(q)\, R(\bm{x}_t, t; w_{\mathrm{eff}})$ of~\eqref{eq:cfgpp_forcing}, so the leaves stay suppressed and the raked sand flattens at $q \ge 0.65$. In contrast, $\text{D}^2\text{-CFG++}$ cancels this forcing and moves from fine gravel and abundant leaves at low $q$ to regular, smooth geometry at high $q$.

\section{Extended Related Work}
\label{app:related_work}

\paragraph{CFG Variants.}
Several works modify the extrapolation in~\eqref{eq:cfg} through dynamic schedules or intervals~\citep{sadat2024cads, zheng2023characteristic, kynkaanniemi2024applying, malarz2025classifier, wang2026cfg}, learned weights~\citep{galashov2025learn, pokle2026adversarial}, or alternative conditioning signals in place of the unconditional prediction~\citep{karras2024autoguidance, koulischer2025dynamic, sadat2025no}; still, standard guidance couples prompt alignment with unintended effects at high scales~\citep{li2026towards}. In particular, interval guidance~\citep{kynkaanniemi2024applying} is complementary to our method: it sets the noise levels at which guidance is active, whereas $\text{D}^2$-CFG sets which component of the update is applied.
Notably, \citet{xie2026guidance} showed that this coupling also distorts evaluation: a larger effective guidance scale raises preference metrics even as saturation and distribution quality degrade.

\paragraph{Geometric Projections and Manifold Corrections.}
A second line of work modifies the geometry of the guidance update. APG~\citep{sadat2024apg} removes the component of the guidance update along the clean estimate $\hat{\bm{x}}_0^c$; CFG++~\citep{chung2025cfg++} constrains the update to the data manifold, although it still injects density forcing (Proposition~\ref{prop:effective_leakage}, Appendix~\ref{app:d2-cfgpp}); and FDG~\citep{sadat2025guidance} scales the low- and high-frequency bands of the update separately, targeting low guidance scales. TCFG~\citep{kwon2025tcfg} damps tangential components of the update estimated by an SVD, and TAG~\citep{cho2026tag} splits the sampler step into a radial part along $\bm{x}_t$ and a tangential part, amplifying the latter. Since $\bm{x}_t \in \mathcal{V}_2$, TAG's radial direction is one direction of our plane $\mathcal{V}_2 = \operatorname{span}\{\epsc, \hat{\bm{x}}_0^c\} = \operatorname{span}\{\epsc, \bm{x}_t\}$; in contrast, $\text{D}^2$-CFG removes the whole plane, including the score direction that carries the density forcing. AdaMaG~\citep{esmati2026probability} attenuates the score-parallel component of the guidance update, which drives density changes in its continuity-equation analysis, and adds a decaying guidance schedule; with a constant schedule and without extrapolating the score-parallel component, it coincides with our score projection (Appendix~\ref{app:gamma_sweep}). As detailed in Appendix~\ref{app:adamag_compare}, $\text{D}^2$-CFG differs in removing this component jointly with the clean-estimate direction, assigning the freed direction to an explicit density dial, and characterizing the remaining drift exactly. For adversarial classifier guidance, DPAC~\citep{lee2025dpac} shows that, among directions with the same classification gain, the component orthogonal to the score minimizes the path-space KL divergence to the unguided process, whereas the score-parallel component directly increases distributional drift, and projects the guidance accordingly. MOG~\citep{jia2026manifold} casts guidance as local optimal control, with a closed-form Riemannian update. MPGD~\citep{he2024manifold} keeps guided updates on the data manifold, but targets loss-guided sampling rather than CFG.

\paragraph{Norm Control.}
Other methods bound the norm of the guided prediction directly: CFG-Rescale~\citep{lin2024common} matches the standard deviation of the guided noise prediction to that of the conditional one and blends the result with the unrescaled prediction, while ADG~\citep{jin2025angle} replaces extrapolation with a rotation of $\hat{\bm{x}}_0^c$ away from $\hat{\bm{x}}_0^\varnothing$ by a capped angle, bounding the norm of the guided clean estimate. EP-CFG~\citep{zhang2024epcfg} rescales the guided prediction to the norm of the conditional one, and two variants of ADG rescale the guided clean estimate to the conditional norm, after its rotation or after a plain CFG step~\citep[Algorithms~7 and~8]{jin2025angle}; our spherical retraction (Section~\ref{sec:retraction}) applies the same norm-preserving idea after the projection to both the clean and the noise estimates, with the noise target set by the density factor $\eta_t(q)$ (Appendix~\ref{app:retraction_epcfg} details the differences). Overall, to the best of our knowledge, none of these methods removes the score-parallel density forcing jointly with the amplitude component via a closed-form projection onto $\mathcal{V}_2^\perp$ while assigning density to an explicit dial.

\paragraph{Likelihood Control and Density-Guided Sampling.} 
Finally, a complementary line of work controls the likelihood region in which generated samples land under~\eqref{eq:pf_ode}, which ultimately determines the characteristics of the generated images~\citep{karczewski2025diffusion, guth2025learning, zilberstein2026learning}. For instance, Density-Guided Sampling (DGS; \citealp{karczewski2025dgs}) uses continuous-time likelihood tracking along the probability-flow ODE to enforce target density rates in unguided models, exploiting the fact that, in high dimensions, probability mass concentrates on a thin shell, the typical set, rather than near the mode~\citep{vershynin2019high}.
Closely related to DGS, temporal score rescaling (TSR; \citealp{xu2025temporal}) rescales the score to traverse the density landscape and generate diverse image types; in contrast to DGS, its analysis is based on variance rescaling. However, when these density controls are applied directly to CFG in~\eqref{eq:cfg}, the guidance term (associated with prompt alignment) adds its own density forcing, which grows with the guidance weight and shifts the realized density away from the target (Section~\ref{sec:conflation}).

\subsection{Technical Comparison with AdaMaG}
\label{app:adamag_compare}

AdaMaG~\citep{esmati2026probability} is the method closest to ours: both act on the component of the guidance update along the conditional score. Table~\ref{tab:adamag_compare} summarizes the differences. The first two below concern what each method controls; the others are design choices.

\begin{table}[H]
\centering
\caption{\textbf{AdaMaG and $\text{D}^2$-CFG.} Weights are relative to the conditional prediction $\epsc$, as in~\eqref{eq:adamag_eps}.}
\label{tab:adamag_compare}
\begin{tabular}{p{0.21\linewidth}p{0.35\linewidth}p{0.35\linewidth}}
\toprule
 & \textbf{AdaMaG} & \textbf{$\text{D}^2$-CFG} \\
\midrule
Controlled quantity & marginal $p_t$ (continuity equation), relaxed to score orthogonality & log-density of each sample along its path~\eqref{eq:density-continuity} \\
Directions acted on & score & score and clean estimate, jointly ($\mathcal{V}_2$) \\
Score-parallel weight & $\beta - 1$ (default $-0.9$) & $0$ \\
Density control & none & quantile dial $q$, through $\eta_t(q)$ \\
Amplitude control & none & $\gamma_2$ \\
Guidance weight & decays toward the data end, with floor $\omega_{\min}$ & constant $w$ \\
Norm control & none & spherical retraction (flow matching) \\
Update rule & $\bm{v}_u + \beta\Delta\bm{v}_\parallel + \omega(t)\Delta\bm{v}_\perp$ & projected endpoints~\eqref{eq:d2_rule}, then retraction (Algorithm~\ref{alg:d2cfg_fm}) \\
Score direction & conditional noise estimate $\hat{\bm{x}}_{\mathrm{noise}}^c$ & $\epsc$, the same direction \\
Decomposition & whole state (paper); each latent position (code) & whole state \\
Cost per step & one inner product (one per position in the code) & two inner products; two norms on flow matching \\
Models & flow matching (SD3, SD3.5, FLUX) & diffusion (SDXL), flow matching (SD3.5) \\
Analysis & conservation condition; late-time divergence growth & exact decoupling for Gaussian data, dial law, general-data drift (Propositions~\ref{prop:gaussian_exact}, \ref{prop:dial_law}, and~\ref{prop:general_drift}) \\
\bottomrule
\end{tabular}
\end{table}

\paragraph{Marginal conservation versus per-sample density.}
AdaMaG starts from probability conservation: adding a field $\bm{g}_t$ to a velocity that transports $p_t$ keeps $p_t$ as the solution of the continuity equation if and only if $\nabla \cdot \bm{g}_t + \langle \bm{g}_t, \nabla \log p_t \rangle = 0$~\citep{esmati2026probability}. Since the divergence cannot be computed during sampling, AdaMaG relaxes this condition to $\langle \bm{g}_t, \nabla \log p_t \rangle \approx 0$ and attenuates guidance late in sampling, where it finds the divergence to grow. We track instead the log-density of each sample along its own trajectory~\eqref{eq:density-continuity}, to which the divergence of the guidance field does not contribute: the score-parallel component is the only direct forcing, so removing it is exact for this quantity rather than a relaxation. The two quantities also differ in what they leave to guidance. Exact conservation would keep the marginals of the flow to which guidance is added, so guidance would no longer change the sampled distribution. Removing only the score-parallel component removes the direct forcing on each sample's log-density, and for Gaussian data leaves its final value independent of $w$ (Proposition~\ref{prop:gaussian_exact}), but lets guidance move samples along level sets, which is how $\text{D}^2$-CFG raises class specificity at fixed density (Appendix~\ref{app:e2_specificity}).

\paragraph{One direction or two.}
AdaMaG views APG's attenuation along $\hat{\bm{x}}_0^c$ as a parameterization-specific instance of its score-parallel attenuation~\citep{esmati2026probability}. Within a given parameterization, however, the two directions differ: by~\eqref{eq:tweedie}, $\epsc = (\bm{x}_t - \alpha_t \hat{\bm{x}}_0^c)/\sigma_t$, which is parallel to $\hat{\bm{x}}_0^c$ only if $\bm{x}_t$ is; on SDXL, $|\cos(\epsc, \hat{\bm{x}}_0^c)|$ peaks at about $0.28$ along the trajectory (Appendix~\ref{app:collinearity_sweep}). The two directions span $\mathcal{V}_2$ and act differently: the component along $\epsc$ forces the density~\eqref{eq:R-derivation}, and the component along $\hat{\bm{x}}_0^c$ increases the amplitude~\eqref{eq:cfgx0}. The linear diffusion model separates the two effects (Table~\ref{tab:adamag_linear}): at $w = 2.5$, removing only the score-parallel component ($\text{D}^2$-CFG with $\gamma_2 = 0$, i.e., AdaMaG with $\beta = 1$ and a constant schedule) leaves the RMS of the final state at $0.91$, against $0.55$ without guidance, whereas also removing the clean-estimate component ($\gamma_2 = 1$) brings it to $0.53$, while barely changing the density or the class specificity. Since the two directions are not orthogonal, a clean-estimate projection added to AdaMaG would reintroduce a score component~\eqref{eq:apg_leak}, unless it is orthogonalized against the score as in~\eqref{eq:gram_schmidt}.

\paragraph{Attenuation versus removal.}
In terms of noise predictions~\eqref{eq:adamag_eps}, AdaMaG's score-parallel component enters with the coefficient $\beta - 1$ relative to $\epsc$. Its default, $\beta = 0.1$, is therefore itself a density forcing, whose effect depends on the trajectory and thus on the schedule: in the linear diffusion model, it shifts the density by up to $40$ standard units, with a size, and in one class a sign, that depend on the schedule (Appendix~\ref{app:adamag_linear}). $\text{D}^2$-CFG sets this coefficient to zero and changes the density only through $\eta_t(q)$, whose total effect is known in closed form for Gaussian data (Proposition~\ref{prop:dial_law}). With $\beta = 1$ and a constant schedule, the two methods coincide (Appendix~\ref{app:gamma_sweep}).

\paragraph{Design choices.}
AdaMaG decays the guidance weight toward the data end, $\omega(t) = \max\{\omega_{\min}, (w + 1)(1 - t)^{\gamma}\}$, with $\omega_{\min} = 4$ and $\gamma = 4$ on SD3, to suppress the late-time growth of the divergence; we keep $w$ constant, and such a schedule could be combined with our projection. AdaMaG has no explicit norm control, but its schedule partly provides one: with $w + 1 = 15$, the weight reaches the floor once $(1 - t)^4 < 4/15$, i.e., for $1 - t < 0.72$, so the late steps run at $\omega = 4$, and since the norm growth~\eqref{eq:norm_growth} is quadratic in the guidance weight, the decay also limits it there. It does so by weakening guidance, however, and the FID and saturation that AdaMaG reports on SD3.5 at $\omega = 15$ remain well above those at its best guidance scale, as for our projection without retraction (Table~\ref{tab:sd35_retraction_ladder}); we instead keep $w$ and restore the norms with the spherical retraction (Section~\ref{sec:retraction}; Appendix~\ref{app:retraction_epcfg}). Finally, AdaMaG's released code decomposes the update at each latent position, across channels, rather than over the whole state as in its paper. The orthogonal part is then still orthogonal to the score as a whole, so with $\beta = 1$ it exerts no direct density forcing either, but the parallel part spans one direction per position and therefore also removes guidance that does not change the density. Our equivalence (Appendix~\ref{app:gamma_sweep}) and our experiments (Appendix~\ref{app:adamag_linear}) use the decomposition of the paper.

\subsection{Spherical Retraction and EP-CFG}
\label{app:retraction_epcfg}

EP-CFG~\citep{zhang2024epcfg} rescales the standard CFG prediction to the energy (squared norm) of the conditional prediction, $\bm{x}_{\mathrm{cfg}}' = \bm{x}_{\mathrm{cfg}}\sqrt{E_c/E_{\mathrm{cfg}}}$, without blending; our spherical retraction (Section~\ref{sec:retraction}; Appendix~\ref{app:flow_matching}) shares this norm-preserving idea. The two differ in four implementation choices.
\begin{enumerate}[leftmargin=1.5em, itemsep=2pt]
\item \textbf{Input.} EP-CFG rescales the standard CFG update, $\bm{x}_c + (\lambda - 1)(\bm{x}_c - \bm{x}_u)$. We rescale after the joint projection~\eqref{eq:joint_proj}, so the update that is rescaled no longer contains the score and amplitude components.
\item \textbf{What is rescaled.} EP-CFG rescales a single vector, the prediction in the parameterization of the model (e.g., the velocity of a flow-matching model). We rescale the two endpoint estimates separately, the clean estimate $\hat{\bm{x}}_{\mathrm{data}}$ and the noise estimate $\hat{\bm{x}}_{\mathrm{noise}}$, and form the velocity from them~\eqref{eq:fm_final_vd2}. A single factor cannot restore both endpoints, since guidance increases their squared norms by different amounts, $(1 - t)^2 w^2\|\Delta\bm{v}_\perp\|^2$ and $t^2 w^2\|\Delta\bm{v}_\perp\|^2$~\eqref{eq:pythagoras_endpoints}.
\item \textbf{Targets.} EP-CFG's target is the energy of the conditional prediction. Ours are $\|\hat{\bm{x}}_{\mathrm{data}}^c\|$ for the clean endpoint and $\eta_t(q)\|\hat{\bm{x}}_{\mathrm{noise}}^c\|$ for the noise endpoint, so that on flow matching the density dial acts through the retraction.
\item \textbf{Norm estimate.} EP-CFG estimates the energy robustly, from the entries whose squared values lie between their $45$th and $55$th percentiles, to suppress artifacts in flat image regions. We use the Euclidean norm of the whole latent.
\end{enumerate}
The retraction-only baseline of Tables~\ref{tab:sd35_ret_main} and~\ref{tab:sd35_retraction_ladder} (``Standard CFG + Retraction'') applies our retraction to the standard CFG update, with $\eta_t = 1$. It thus shares EP-CFG's input (item 1) and its conditional targets (item 3), and differs in items 2 and 4; among our baselines, it is the closest to EP-CFG. Rescaling only the clean endpoint after a plain CFG step corresponds to the simplified ADG variant~\citep[Algorithm~8]{jin2025angle}.

\end{document}